\documentclass{article} 
\pdfoutput=1 
\usepackage{iclr2027_conference}

\newif\ifDraftMode
\newif\ifAnonymousMode
\newif\ifPreprintMode

\DraftModefalse
\AnonymousModefalse
\PreprintModetrue

\usepackage{times}
\usepackage[hidelinks]{hyperref}
\usepackage{url}

\usepackage{microtype}
\usepackage{inconsolata}

\usepackage{amsfonts}
\usepackage{amsmath}
\usepackage{amssymb}
\usepackage{amsthm}
\usepackage{bbm}
\usepackage{bm}
\usepackage{booktabs}
\usepackage[thicklines]{cancel}
\usepackage[inline]{enumitem}
\usepackage[T1]{fontenc}    
\usepackage[utf8]{inputenc}
\usepackage{mathrsfs}
\usepackage{mathtools}
\usepackage{multirow}
\usepackage{pgfplots}
\pgfplotsset{compat=1.18}
\usepgfplotslibrary{fillbetween}
\usepackage{scalerel}
\usepackage{siunitx}
\usepackage{subcaption}
\usepackage{tabularx}
\usepackage{tikz}

\usepackage[capitalize,noabbrev]{cleveref}

\definecolor{ETHPetrol}{RGB}{0,120,148}	
\colorlet{MacroColor}{ETHPetrol}
\colorlet{MACROCOLOR}{MacroColor}

\crefformat{section}{\S#2#1#3}
\Crefformat{section}{\S#2#1#3}
\crefrangeformat{section}{\S\S#3#1#4--#5#2#6}
\Crefrangeformat{section}{\S\S#3#1#4--#5#2#6}
\crefmultiformat{section}{\S\S#2#1#3}{ and~#2#1#3}{, #2#1#3}{ and~#2#1#3}
\Crefmultiformat{section}{\S\S#2#1#3}{ and~#2#1#3}{, #2#1#3}{ and~#2#1#3}
\crefname{table}{Tab.}{Tabs.}
\crefname{figure}{Fig.}{Figs.}
\crefname{algorithm}{Alg.}{Algs.}
\crefname{equation}{Eq.}{Eqs.}
\crefname{appendix}{App.}{Apps.}
\crefname{line}{Line}{Lines}
\crefname{definition}{Def.}{Defs.}
\crefname{lemma}{Lemma}{Lemmas}
\crefname{proposition}{Prop.}{Props.}

\newtheorem{definition}{Definition}

\usepackage{algorithm}
\usepackage[noend]{algpseudocode}  
\algrenewcommand\algorithmicindent{1.0em}%
\renewcommand\algorithmicdo{:}

\newcommand{\rightcomment}[1]{{\color{gray} \(\triangleright\){\footnotesize\textit{#1}}}}
\algrenewcommand{\algorithmiccomment}[1]{\hfill \rightcomment{#1}}  
\algnewcommand{\LinesComment}[1]{\State {\color{black!50!green}\rightcomment{\parbox[t]{.95\linewidth-\leftmargin-\widthof{\(\triangleright\) }}{#1}}}}
\algnewcommand{\LineComment}[1]{\State {\color{black!50!green}\smaller \(\triangleright\) \parbox[t]{\linewidth-\leftmargin-\widthof{\(\triangleright\) }}{\it #1}\smallskip}} 
\algnewcommand{\InlineComment}[1]{\hfill {\color{black!50!green}\(\triangleright\) {\scriptsize \it #1}}}
\algrenewcommand\algorithmicindent{1.0em}%
\renewcommand\algorithmicdo{:}

\algrenewcommand\alglinenumber[1]{{\tiny\color{black!50}#1.}\hspace{-2pt}}
\newcommand{\algorithmicfunc}[1]{\textbf{def} {#1}:}
\algdef{SE}[FUNC]{Func}{EndFunc}[1]{\algorithmicfunc{#1}}{}
\makeatletter
\ifthenelse{\equal{\ALG@noend}{t}}%
{\algtext*{EndFunc}}
{}%
\makeatother

\algnewcommand\algorithmicswitch{\textbf{switch}}
\algnewcommand\algorithmiccase{\textbf{case}}
\algdef{SE}[SWITCH]{Switch}{EndSwitch}[1]{\algorithmicswitch\ #1\ \algorithmicdo}{\algorithmicend\ \algorithmicswitch}%
\algdef{SE}[CASE]{Case}{EndCase}[1]{\algorithmiccase\ #1:}{\algorithmicend\ \algorithmiccase}%
\algtext*{EndSwitch}%
\algtext*{EndCase}%

\newcommand{\doi}[1]{\href{https://doi.org/#1}{{doi: \urlstyle{rm}\nolinkurl{#1}}}}

\definecolor{sigmaStar}{RGB}{168, 214, 255}
\definecolor{finite}{RGB}{168, 214, 255}
\definecolor{podfa}{RGB}{197, 255, 168}
\definecolor{sf}{RGB}{255, 254, 168}
\definecolor{r}{RGB}{255, 216, 168}
\definecolor{cf}{RGB}{255, 177, 168}
\newcommand{\classLabel}[1]{#1}
\def\borderRadius{0.2}
\def\classPadding{0.1}
\def\labelHeight{0.45}
\def\labelTopOffset{0.01}
\def\labelBottomSpace{0}
\def\verticalGutter{0.1}
\def\languageRadius{0.075}
\def\languageGutter{0.15}

\ifDraftMode
    \newcommand{\macro}[1]{\textcolor{ETHPetrol}{#1}}
\else
    \newcommand{\macro}[1]{#1}
\fi

\newcommand{\newterm}[1]{\textbf{#1}}
\newcommand{\defn}[1]{\textbf{#1}}

\newcommand{\citeposs}[1]{\citeauthor{#1}'s (\citeyear{#1})}
\newcommand{\Citeposs}[1]{\Citeauthor{#1}'s (\citeyear{#1})}

\newcommand{\varPart}[1]{\ensuremath{_{\pm#1}}}
\newcommand{\meanAndVar}[2]{#1 & \varPart{#2}}
\newcommand{\meanAndVarBold}[2]{\bfseries #1 & \varPart{#2}}

\newcommand{\rTrivial}{\macro{$\mathscr{R}$-trivial}}

\newcommand{\numLanguagesPerClass}{30}
\newcommand{\numTrials}{10}

\newcommand{\podfaLabel}{$\mathscr{R}$-Trivial}
\newcommand{\starFreeLabel}{Star-Free}
\newcommand{\regularLabel}{Regular}
\newcommand{\contextFreeLabel}{Context-Free}

\newcommand{\transformerLabel}{Transformer (SinPE)}
\newcommand{\transformerNopeLabel}{Transformer (NoPE)}
\newcommand{\rnnLabel}{Simple RNN}
\newcommand{\lstmLabel}{LSTM}

\newcommand{\defeq}{\mathrel{\stackrel{\textnormal{\tiny def}}{=}}}
\newcommand{\realSet}{\macro{\mathbb{R}}}

\newcommand{\nonNegativeSet}{{\macro{\realSet_{\geq 0}}}}

\newcommand{\booleanSet}{\macro{\mathbb{B}}}
\newcommand{\bigO}[1]{{\macro{O}(#1)}}
\newcommand{\vecVar}[1]{\bm{#1}}

\newcommand{\indicator}[1]{{\mathbbm{1}\!\left[#1\right]}}

\newcommand{\sampleFrom}{\sim}
\newcommand{\stringVar}[1]{\bm{#1}}
\newcommand{\true}{\macro{\top}}
\newcommand{\false}{\macro{\bot}}
\newcommand{\powerSet}[1]{\macro{2}^{#1}}
\newcommand{\permutationsOf}[1]{\macro{\mathrm{Perm}}(#1)}
\DeclareMathOperator*{\E}{\mathbb{E}}
\DeclareMathOperator*{\Prob}{\macro{\mathbb{P}}}
\newcommand{\complementOf}[1]{\overline{#1}}
\newcommand{\uniformDist}[1]{\macro{\mathcal{U}}(#1)}
\newcommand{\bernoulliDist}[1]{\macro{\mathrm{Ber}}(#1)}
\newcommand{\negativeBinomialDist}[2]{\macro{\mathrm{NB}}(#1, #2)}

\newcommand{\emptyString}{\macro{\varepsilon}}

\newcommand{\sym}[1]{\texttt{#1}}
\newcommand{\kleene}[1]{#1^{\macro{\ast}}}

\newcommand{\concatOp}{\mathbin{\macro{\circ}}}
\newcommand{\stringLength}[1]{|#1|}

\newcommand{\nullTransition}{\macro{\emptyset}}
\newcommand{\faTransition}[3]{#1 \xrightarrow{#2} #3}
\newcommand{\wfaTransition}[4]{#1 \xrightarrow{#2 / #3} #4}
\newcommand{\dfaPathSetState}[2]{\macro{\Pi}_{#2}(#1)}
\newcommand{\dfaPathSetStateString}[3]{\macro{\Pi}_{#2, #3}(#1)}
\newcommand{\dfaPathSetStateLength}[3]{\macro{\Pi}_{#2, #3}(#1)}
\newcommand{\wdfaDist}[1]{\macro{p}_{#1}}
\newcommand{\wdfaDistState}[2]{\macro{p}_{#1, #2}}
\newcommand{\wdfaDistLength}[2]{\macro{p}_{#1, #2}}
\newcommand{\wdfaDistStateLength}[3]{\macro{p}_{#1, #2, #3}}
\newcommand{\wdfaPathDistState}[2]{\macro{\bar{p}}_{#1, #2}}
\newcommand{\wdfaPathDistStateLength}[3]{\macro{\bar{p}}_{#1, #2, #3}}

\newcommand{\cfgRule}[2]{{\macro{#1 \rightarrow #2}}}
\newcommand{\wcfgRule}[3]{{\macro{\cfgRule{#1}{#3} / #2}}}
\newcommand{\cfgDerivationSetFrom}[2]{\macro{D}_{#2}(#1)}
\newcommand{\cfgDerivationSetFromTo}[3]{\macro{D}_{#2, #3}(#1)}
\newcommand{\cfgDerivationSetVariable}[2]{\cfgDerivationSetFrom{#1}{#2}}
\newcommand{\cfgDerivationSetVariableString}[3]{\cfgDerivationSetFromTo{#1}{#2}{#3}}
\newcommand{\cfgDerivationSetVariableLength}[3]{\macro{D}_{#2, #3}(#1)}
\newcommand{\wcfgDist}[1]{\macro{p}_{#1}}
\newcommand{\wcfgDistVariable}[2]{\macro{p}_{#1, #2}}
\newcommand{\wcfgDistLength}[2]{\macro{p}_{#1, #2}}
\newcommand{\wcfgDistVariableLength}[3]{\macro{p}_{#1, #2, #3}}
\newcommand{\wcfgDerivationDistVariable}[2]{\macro{\bar{p}_{#1, #2}}}
\newcommand{\wcfgDerivationDistVariableLength}[3]{\macro{\bar{p}_{#1, #2, #3}}}
\newcommand{\maxRuleDegree}[1]{|#1|_\mathrm{max}}

\newcommand{\bos}{\macro{\textsc{bos}}}

\newcommand{\theLanguage}{\macro{L}}
\newcommand{\theAlphabet}{\macro{\Sigma}}
\newcommand{\theNumSymbols}{\macro{|\theAlphabet|}}
\newcommand{\theString}{\macro{\stringVar{w}}}
\newcommand{\theSymbol}{\macro{a}}

\newcommand{\theSymbolI}[1]{\macro{w}_{#1}}
\newcommand{\theLength}{\macro{n}}
\newcommand{\theOtherLength}{\macro{i}}
\newcommand{\theWeight}{\macro{w}}
\newcommand{\theProbability}{\macro{p}}
\newcommand{\theStringRandomVar}{\macro{\textnormal{W}}}

\newcommand{\theMinLength}{\macro{n_{\mathrm{min}}}}
\newcommand{\theMaxLength}{\macro{n_{\mathrm{max}}}}
\newcommand{\theLengthRange}{\macro{[\theMinLength, \theMaxLength]}}
\newcommand{\theValidLengthSet}[1]{\macro{N_{#1}}}

\newcommand{\theNumParameters}{\macro{n_\mathrm{params}}}

\newcommand{\theDFA}{\macro{\mathcal{A}}}
\newcommand{\theDFATuple}{\macro{(\theStateSet, \theAlphabet, \theTransitionFunc, \theStartState, \theAcceptStateSet)}}
\newcommand{\theWDFA}{\macro{\mathcal{A}}}
\newcommand{\theWDFATuple}{\macro{(\theStateSet, \theAlphabet, \theTransitionFunc, \theStartState, \theAcceptStateSet, \theTransitionWeightFunc, \theAcceptWeightFunc)}}
\newcommand{\thePDFA}{\macro{\mathcal{A}}}
\newcommand{\thePDFATuple}{\macro{\theWDFATuple}}
\newcommand{\theStateIndex}{\macro{i}}
\newcommand{\theState}{\macro{q}}
\newcommand{\theStateFrom}{\macro{\theState}}
\newcommand{\theStateTo}{\macro{r}}
\newcommand{\theStateSet}{\macro{Q}}
\newcommand{\theNumStates}{\macro{|\theStateSet|}}
\newcommand{\theTransitionFunc}{\macro{\delta}}
\newcommand{\theNumTransitions}{\macro{|\theTransitionFunc|}}
\newcommand{\theStartState}{{\macro{q_0}}}
\newcommand{\theAcceptStateSet}{\macro{F}}
\newcommand{\theTransitionWeightFunc}{\macro{\psi}}
\newcommand{\theAcceptWeightFunc}{\macro{\rho}}
\newcommand{\thePath}{\macro{\bm{\pi}}}
\newcommand{\thePathSet}{\macro{\Pi}}
\newcommand{\theMaxTransitionOutDegree}{\macro{|\theTransitionFunc|_\mathrm{out}}}

\newcommand{\theCFG}{{\macro{\mathcal{G}}}}
\newcommand{\theCFGTuple}{{\macro{(\theVariableSet, \theAlphabet, \theRuleSet, \theStartVariable)}}}
\newcommand{\theVariableSet}{{\macro{V}}}
\newcommand{\theNumVariables}{\macro{|\theVariableSet|}}
\newcommand{\theRuleSet}{{\macro{R}}}
\newcommand{\theNumRules}{\macro{|\theRuleSet|}}
\newcommand{\theStartVariable}{{\macro{S}}}
\newcommand{\theRuleWeightFunction}{{\macro{\psi}}}
\newcommand{\theVariable}{\macro{A}}
\newcommand{\theOtherVariable}{\macro{B}}
\newcommand{\theOtherOtherVariable}{\macro{C}}
\newcommand{\theLeftVariable}{\theVariable}
\newcommand{\theCNFLeftVariable}{\theOtherVariable}
\newcommand{\theCNFRightVariable}{\theOtherOtherVariable}
\newcommand{\theSententialForm}{{\macro{\stringVar{\alpha}}}}
\newcommand{\theSententialFormFrom}{\macro{\stringVar{\alpha}}}
\newcommand{\theSententialFormTo}{\macro{\stringVar{\beta}}}
\newcommand{\theWCFG}{\macro{\mathcal{G}}}
\newcommand{\theWCFGTuple}{{\macro{(\theVariableSet, \theAlphabet, \theRuleSet, \theStartVariable, \theRuleWeightFunction)}}}
\newcommand{\thePCFG}{\macro{\theCFG}}
\newcommand{\thePCFGTuple}{\macro{\theWCFGTuple}}
\newcommand{\theRightSide}{\macro{\stringVar{\alpha}}}
\newcommand{\theOtherRightSide}{\macro{\stringVar{\beta}}}
\newcommand{\theDerivation}{\macro{\vecVar{d}}}
\newcommand{\theDerivationSet}{\macro{D}}
\newcommand{\theTerminalRuleSet}{\macro{\theRuleSet_\mathrm{t}}}
\newcommand{\theBinaryRuleSet}{\macro{\theRuleSet_\mathrm{b}}}
\newcommand{\theNumTerminalRules}{\macro{|\theTerminalRuleSet|}}
\newcommand{\theNumBinaryRules}{\macro{|\theBinaryRuleSet|}}

\newcommand{\theProposition}{\macro{\phi}}
\newcommand{\theMinSampledInteger}{\macro{n}}
\newcommand{\theMeanSampledInteger}{\macro{\mu}}
\newcommand{\theMaxDensity}{\macro{\rho_\mathrm{max}}}
\newcommand{\theMeanNumStates}{\macro{\mu_{\theStateSet}}}
\newcommand{\theMeanNumSymbols}{\macro{\mu_{\theAlphabet}}}
\newcommand{\theIncludeTransitionProb}{\macro{p_{\theTransitionFunc}}}
\newcommand{\theIncludeAcceptStateProb}{\macro{p_{\theAcceptStateSet}}}
\newcommand{\theExpressionType}{\macro{t}}
\newcommand{\expressionTypeWeight}[1]{\macro{r}_{#1}}
\newcommand{\theExpressionDepth}{\macro{d}}
\newcommand{\expressionArity}[1]{\macro{k}_{#1}}
\newcommand{\theExpressionWeightVector}{\macro{\vecVar{r}}}
\newcommand{\theEmptySetWeight}{\macro{\expressionTypeWeight{{\emptyset}}}}
\newcommand{\theEmptyStringWeight}{\macro{\expressionTypeWeight{\emptyString}}}
\newcommand{\theSymbolWeight}{\macro{\expressionTypeWeight{a}}}
\newcommand{\theConcatenationWeight}{\macro{\expressionTypeWeight{\concatOp}}}
\newcommand{\theUnionWeight}{\macro{\expressionTypeWeight{\cup}}}
\newcommand{\theComplementWeight}{\macro{\expressionTypeWeight{\complementOf{\cdot}}}}
\newcommand{\theExpressionSharpness}{\macro{s}}
\newcommand{\theMeanNumVariables}{\macro{\mu_{\theVariableSet}}}
\newcommand{\theMeanNumBinaryRules}{\macro{\mu_\mathrm{b}}}
\newcommand{\theMeanNumTerminalRules}{\macro{\mu_\mathrm{t}}}
\newcommand{\theEmptyRuleProb}{\macro{p_{\emptyString}}}
\newcommand{\theNumSelfEmbeddingChains}{\macro{n_\mathrm{r}}}
\newcommand{\theMeanNumSelfEmbeddingChains}{\macro{\mu_\mathrm{r}}}
\newcommand{\theSelfEmbeddingChainLength}{\macro{n_\mathrm{c}}}
\newcommand{\theMeanSelfEmbeddingChainLength}{\macro{\mu_\mathrm{c}}}
\newcommand{\theLeftDerivNumber}{{\macro{k_L}}}

\newcommand{\languageDensity}[3]{\macro{\rho}(#1, #2, #3)}
\newcommand{\estimatedLanguageDensity}[3]{\macro{\hat{\rho}}(#1, #2, #3)}

\newcommand{\stringReplacePosition}[3]{#1_{#2 \rightarrow #3}}
\newcommand{\theStringPosition}{\macro{i}}
\newcommand{\sensitivity}[3]{\macro{s}(#1, #2, #3)}
\newcommand{\sensitivityString}[2]{\macro{s}(#1, #2)}
\newcommand{\estimatedSensitivity}[3]{\macro{\hat{s}}(#1, #2, #3)}

\newcommand{\theTransformation}{\macro{f}}
\newcommand{\theSyntacticMonoidSize}{\macro{M}}

\newcommand{\algorithmName}[1]{\textsc{#1}}
\DeclareMathOperator*{\softmax}{\mathrm{softmax}}
\DeclareMathOperator*{\cumsum}{\mathrm{cumsum}}
\DeclareMathOperator*{\logsumexp}{\mathrm{logsumexp}}
\newcommand{\theNumDensitySamples}{\macro{n_\mathrm{samples}}}

\newcommand{\theEdges}{\macro{E}}

\newcommand{\theUniformDFA}{\macro{\theDFA'}}
\newcommand{\theUniformDFADist}{\macro{p_{\theUniformDFA}}}

\newcommand{\thePathRandomVar}{\macro{\textnormal{P}}}
\newcommand{\theDFATransitionProbTable}{\macro{\tilde{T}_{\theTransitionFunc}}}
\newcommand{\theDFATotalProbTable}{\macro{\tilde{T}}}
\newcommand{\theDFATransitionLogProbTable}{\macro{T_{\theTransitionFunc}}}
\newcommand{\theDFATotalLogProbTable}{\macro{T}}
\newcommand{\thePrevDFATotalLogProbTable}{\macro{T_\mathrm{prev}}}
\newcommand{\theDFATransitionCumSumTable}{\macro{P_{\theTransitionFunc}}}
\newcommand{\timeComplexityLiftDFAWeights}{$\bigO{\theNumTransitions}$}
\newcommand{\timeComplexityPreprocessDFA}{$\bigO{(\theNumStates + \theNumTransitions) \theMaxLength + \theNumStates}$}
\newcommand{\timeComplexitySampleFromDFA}{$\bigO{\theLength \log \theMaxTransitionOutDegree}$, where $\theMaxTransitionOutDegree$ is the maximum number of outgoing transitions from one state}

\newcommand{\theUniformCFG}{\macro{\theCFG'}}
\newcommand{\theUniformCFGDist}{\macro{\wcfgDist{\theUniformCFG}}}
\newcommand{\theUniformLogCFG}{\macro{\theUniformCFG_{\log}}}
\newcommand{\theDerivationRandomVar}{\macro{\textnormal{D}}}
\newcommand{\theTerminalProbTable}{\macro{\tilde{T}_\mathrm{t}}}
\newcommand{\theBinaryProbTable}{\macro{\tilde{T}_\mathrm{b}}}
\newcommand{\theCFGTotalProbTable}{\macro{\tilde{T}}}
\newcommand{\theTerminalLogProbTable}{\macro{T_\mathrm{t}}}
\newcommand{\theBinaryLogProbTable}{\macro{T_\mathrm{b}}}
\newcommand{\theCFGTotalLogProbTable}{\macro{T}}
\newcommand{\theTerminalCumSumTable}{\macro{P_\mathrm{t}}}
\newcommand{\theBinaryCumSumTable}{\macro{P_\mathrm{b}}}
\newcommand{\theNumFixedPointIters}{\macro{n_\mathrm{iters}}}
\newcommand{\timeComplexityLiftCFGWeights}{$\bigO{\theNumRules}$}
\newcommand{\timeComplexityPreprocessCFG}{$\bigO{\theNumBinaryRules \theMaxLength^2 + \theNumVariables \theMaxLength + \theNumRules}$, where $\theBinaryRuleSet$ is the set of binary rules}
\newcommand{\timeComplexitySampleFromCFG}{$\bigO{\theLength (\log \maxRuleDegree{\theTerminalRuleSet} + \log \maxRuleDegree{\theBinaryRuleSet} + \log \theLength)}$, where $\maxRuleDegree{\theTerminalRuleSet}$ is the maximum number of terminal rules with the same left side, and $\maxRuleDegree{\theBinaryRuleSet}$ is the maximum number of binary rules with the same left side}

\title{Benchmarking Neural Networks on Formal Language Classes}

\newcommand{\ttic}{1}
\newcommand{\ethz}{2}
\newcommand{\independent}{3}
\newcommand{\utokyo}{4}
\author{Brian DuSell$^{\ttic}$\thanks{Work partly done while at ETH Z{\"u}rich.} \quad
    Alexandra Butoi$^{\ethz}$ \quad
    Selim Jerad$^{\ttic\ast}$ \quad
    Nicola Lorenzon$^{\independent\ast}$ \\
    \textbf{Taiga Someya}$^{\utokyo}$ \quad
    \textbf{Anej Svete}$^{\ethz}$ \quad
    \textbf{Ryan Cotterell}$^{\ethz}$ \\
    $^{\ttic}$Toyota Technological Institute at Chicago \quad
    $^{\ethz}$ETH Z{\"u}rich \quad
    $^{\independent}$Independent Researcher \\
    $^{\utokyo}$The University of Tokyo \\
    \texttt{\{\href{mailto:bdusell@ttic.edu}{bdusell},\href{mailto:sjerad@ttic.edu}{sjerad}\}@ttic.edu} \quad
    \texttt{\{\href{mailto:abutoi@ethz.ch}{abutoi},\href{mailto:asvete@ethz.ch}{asvete},\href{mailto:rcotterell@ethz.ch}{rcotterell}\}@ethz.ch} \\
    \texttt{\href{mailto:nicolalorenzon99@gmail.com}{nicolalorenzon99@gmail.com}} \quad
    \texttt{\href{mailto:taiga98-0809@g.ecc.u-tokyo.ac.jp}{taiga98-0809@g.ecc.u-tokyo.ac.jp}}
}

\ifAnonymousMode
\else
    \iclrfinalcopy 
\fi
\begin{document}

\maketitle

\begin{abstract}
Understanding the computational abilities of neural networks is key to predicting their performance on real-world tasks, and formal language theory offers a mature, rigorous framework for characterizing what kinds of problems they can solve. A large body of theoretical work has sought to pin down which formal language classes they can express, but this work relies on various simplifications (e.g., hard attention) that differ from practice. Empirical studies that use unsimplified architectures therefore provide an important supplement to this work, but they typically evaluate models on small sets of hand-picked languages, leaving the rest of a class drastically underexplored. To remedy this, we evaluate transformers, simple RNNs, and LSTMs on formal languages sampled randomly from a hierarchy of pertinent classes: \rTrivial{}, star-free, regular, and context-free languages. We sample from distributions with full support over each class, so expanding the coverage of a class is simply a matter of scale. Our experiments on a benchmark of \numLanguagesPerClass{} languages per class, which we call SoL (Sets of Languages), reveal that transformers recognize some \rTrivial{} and star-free languages but no non-star-free regular languages. All models learn to approximate context-free languages well but struggle to recognize them perfectly. We have publicly released our code.\footnote{\ifAnonymousMode{}See the anonymous supplementary material.\else{}\url{https://github.com/rycolab/sets-of-languages}\fi}
\end{abstract}

\section{Introduction}

\begin{figure}[t]
    \newcommand{\myCell}[2]{\begin{tikzpicture}\input{figures/bubble-diagrams/#1/#2}\end{tikzpicture}}
    \newcommand{\myRow}[1]{\begin{tikzpicture}\input{figures/bubble-diagrams/#1/transformer}\end{tikzpicture}&\begin{tikzpicture}\input{figures/bubble-diagrams/#1/transformer-nope}\end{tikzpicture}&\begin{tikzpicture}\input{figures/bubble-diagrams/#1/rnn}\end{tikzpicture}&\begin{tikzpicture}\input{figures/bubble-diagrams/#1/lstm}\end{tikzpicture}}
    \newcommand{\colSpace}{\hskip 0.05in}
    \centering
    \scalebox{0.8}{
    \begin{tabular}{@{}c@{\colSpace}c@{\colSpace}c@{\colSpace}c@{\colSpace}c@{}}
        \multirow{3}{1.3in}{
            \begin{tikzpicture}\input{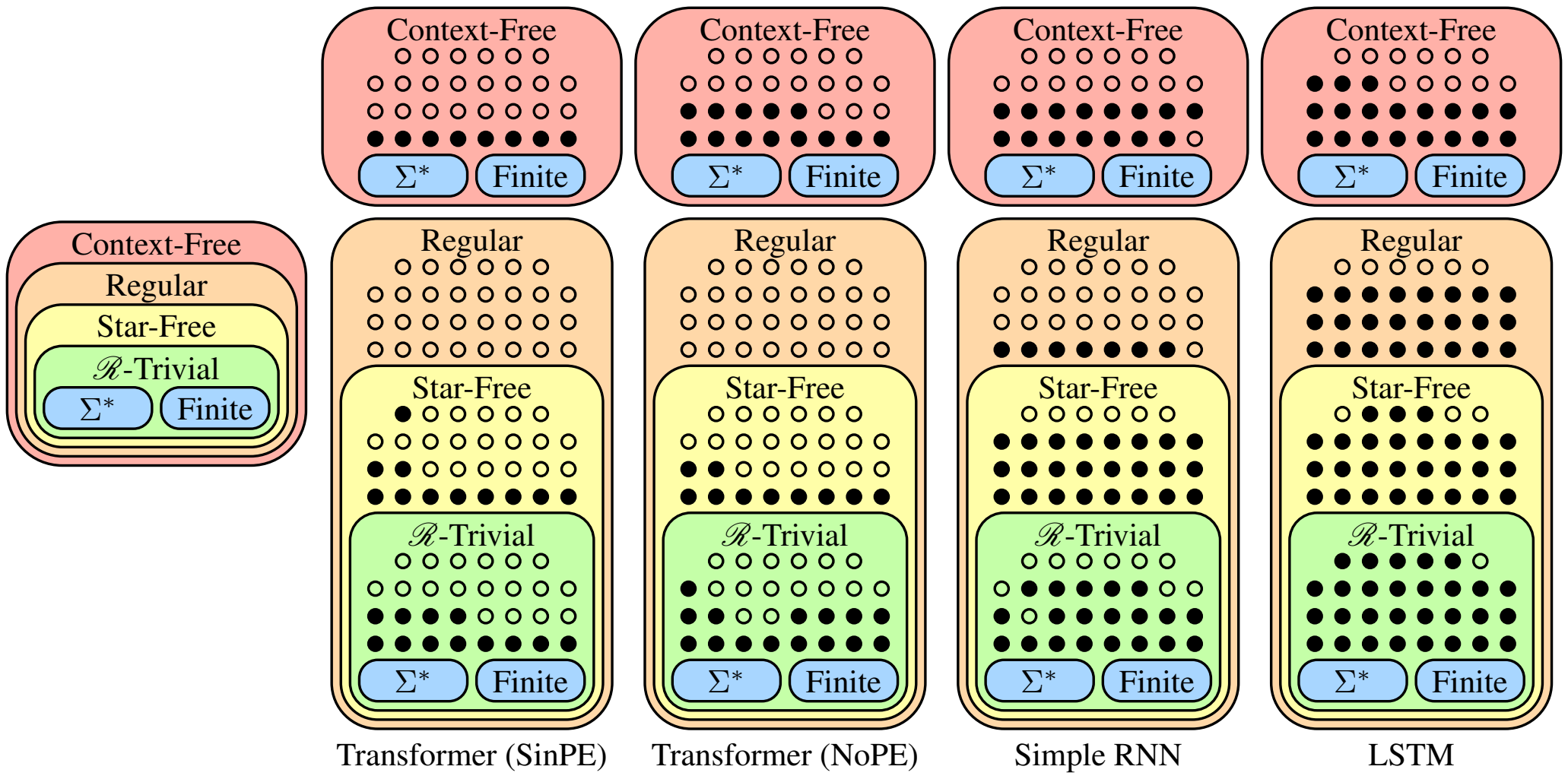}\end{tikzpicture}
        } & \myRow{context-free} \\
        & \myRow{regular} \\
        & \transformerLabel{} & \transformerNopeLabel{} & \rnnLabel{} & \lstmLabel{}
    \end{tabular}
    }
    \caption{Left: Venn diagram showing the hierarchy of language classes we study (\cref{sec:background}), where $\kleene{\theAlphabet}$ denotes the class $\{ \kleene{\theAlphabet} \mid \theAlphabet\text{ is an alphabet} \}$ and Finite denotes the class of finite languages.
    Right: Venn diagrams summarizing our results. Circles represent languages, and a filled circle means that the neural network architecture listed beneath learned to recognize the language perfectly. ``SinPE'' = sinusoidal positional encodings; ``NoPE'' = no positional encodings. The placement of languages accurately reflects inclusion and non-inclusion in the corresponding classes, and the ordering of languages is consistent across architectures. The transformer can recognize some non-\rTrivial{} languages, but not any non-star-free languages. The simple RNN and LSTM recognize almost a proper superset of the languages the transformer recognizes.}
    \label{fig:bubble-diagrams}
\end{figure}

Transformer-based language models have infiltrated almost every aspect of daily life. They increasingly serve not only as instruments for processing natural language, but as general-purpose solvers of computational problems. However, we still lack a precise understanding of their computational abilities. Formal language theory provides a mature framework for elucidating this, and a growing body of recent work has sought to characterize the abilities of transformers (and other neural network architectures) within it (see \citet{strobl-etal-2024-formal} for a survey).

The theory of formal languages and neural networks is of great practical interest. Suppose, for instance, that one uses a transformer language model as a code completion tool for C (without chain-of-thought). In order to merely determine whether the prompt ends inside or outside of a string literal, the language model must determine whether the number of unescaped \texttt{"} characters is even or odd. This closely resembles the well-known PARITY problem: determining whether a binary string contains an odd number of \sym{1}'s. \Citet{hahn-rofin-2024-why} and \citet{kover-etal-2026-understanding} proved that it is nearly impossible for transformers to learn this function, and \citet{yang-etal-2024-masked} and \citet{li-cotterell-2025-characterizing} proved that transformers cannot even express it. Thus, the theoretical literature predicts a failure mode in this case.

However, these theoretical results often hinge upon simplifications of the transformer architecture that differ significantly from practice. Moreover, different sets of simplifications lead to widely different results. For example, \citet{yang-etal-2024-masked} showed that transformers with rightmost unique hard attention and strict future masking express a set of problems known as the star-free languages. On the other hand, \citet{li-cotterell-2025-characterizing} showed that transformers with softmax attention, fixed precision, and strict future masking express a smaller subset of problems known as the \rTrivial{} languages. In either case, the prediction only serves as an upper bound of what transformers can learn in practice, as training is not guaranteed to find optimal parameter settings, and the transformer may generalize differently from a finite training set.

Empirical studies, therefore, play an invaluable role in understanding the computational abilities of neural networks \citep[][\textit{inter alia}]{deletang-etal-2023-neural,van-der-poel-2024-mlregtest,butoi-etal-2025-training}, as they allow us to study unsimplified architectures and training algorithms. Much of this work aims to characterize the performance of an architecture on an entire, infinite class of problems while in reality only evaluating models on a finite set of hand-picked problems, leaving the class severely underexplored. We remedy this by proposing algorithms that randomly sample problems with full support over the entire class. This way, expanding coverage of a class is simply a matter of scale; we can always sample new languages with non-zero probability. Although some prior work has tried randomly sampling problems from certain classes \citep{valvoda-etal-2022-benchmarking,finlayson-etal-2022-makes,khalighinejad-etal-2023-approximating,borenstein-etal-2024-what,akyurek-etal-2024-in-context,petty-etal-2026-relic,snaebjarnarson-etal-2026-causally}, it has not done so with full support.

We run experiments with transformers, simple RNNs, and LSTMs on a hierarchy of well-known classes: \rTrivial{}, star-free, regular, and context-free languages (see \cref{fig:bubble-diagrams}). We use the dataset generation and training methodology of \citet{butoi-etal-2025-training}, and we provide efficient algorithms for sampling strings of a desired length from weighted deterministic finite automata and weighted context-free grammars. We generate a benchmark with \numLanguagesPerClass{} languages per class, which we call \newterm{SoL} (\newterm{S}ets \newterm{o}f \newterm{L}anguages). We show that transformers learn some (but not all) \rTrivial{} languages, some (but not all) non-\rTrivial{} star-free languages, and no non-star-free regular languages. These results conform with the star-free expressivity upper bound of \citet{yang-etal-2024-masked}, but not the \rTrivial{} expressivity upper bound of \citet{li-cotterell-2025-characterizing}. All architectures learn strong approximations of context-free languages but struggle to learn them perfectly. Simple RNNs and LSTMs generally outperform transformers. We also experimentally affirm \citeposs{hahn-rofin-2024-why} finding that transformers fail to learn high-sensitivity languages. Our methodology provides valuable insight into existing theories of neural network expressivity and an important benchmark for new neural architectures.

\section{Background}
\label{sec:background}

We first review some essential definitions. An \newterm{alphabet} $\theAlphabet$ is a finite, non-empty set of elements called \newterm{symbols}. A \newterm{string} $\theString$ over $\theAlphabet$ is a finite sequence of symbols in $\theAlphabet$. We denote the length of $\theString$ as $\stringLength{\theString}$, the concatenation of strings $\stringVar{u}$ and $\stringVar{v}$ as $\stringVar{u} \stringVar{v}$ or $\stringVar{u} \concatOp \stringVar{v}$, and the empty string as $\emptyString$. A \newterm{language} (or \newterm{formal language}) $\theLanguage$ over $\theAlphabet$ is a set of strings over $\theAlphabet$. For any language (or alphabet) $\theLanguage$, $\theLanguage^{\theLength}$ is the set of strings that can be formed by concatenating $\theLength$ elements in $\theLanguage$, and $\kleene{\theLanguage} \defeq \bigcup_{\theLength = 0}^{\infty} \theLanguage^{\theLength}$. We can also use any of the familiar set operations on languages, such as union ($\cup$) and complement ($\complementOf{\theLanguage} \defeq \kleene{\theAlphabet} \setminus \theLanguage$). The concatenation of languages $L_1$ and $L_2$, denoted $L_1 \concatOp L_2$, is $\{ \stringVar{u} \stringVar{v} \mid \stringVar{u} \in L_1, \stringVar{v} \in L_2 \}$. A \newterm{language class} is a set of formal languages.

\begin{definition}
    \label{def:dfa}
    A \defn{deterministic finite automaton (DFA)}\footnote{What we call a DFA is sometimes called a \emph{partial} DFA, as the transition function may be incomplete.} is a tuple $\theDFA = \theDFATuple$, where
    \begin{enumerate*}[label=(\arabic*)]
        \item $\theStateSet$ is a finite set of \defn{states};
        \item $\theAlphabet$ is an alphabet;
        \item $\theTransitionFunc \colon \theStateSet \times \theAlphabet  \rightarrow \theStateSet \cup\{\emptyset\}$ is the \defn{transition function}, where $\emptyset$ indicates the absence of a transition;
        \item $\theStartState \in \theStateSet$ is the \defn{start state}; and
        \item $\theAcceptStateSet \subseteq \theStateSet$ is the set of \defn{accept states}.
    \end{enumerate*}
    If $\theTransitionFunc(\theStateFrom, \theSymbol) = \theStateTo \neq \nullTransition$, we say that $\theDFA$ has a transition from $\theStateFrom$ to $\theStateTo$ that scans $\theSymbol$, and we denote the transition as $\faTransition{\theStateFrom}{\theSymbol}{\theStateTo}$. With some abuse of notation, we sometimes treat $\theTransitionFunc$ as the set $\theTransitionFunc \defeq \{ \faTransition{\theStateFrom}{\theSymbol}{\theStateTo} \mid \theStateFrom, \theStateTo \in \theStateSet, \theSymbol \in \theAlphabet, \theTransitionFunc(\theStateFrom, \theSymbol) = \theStateTo \}$.
\end{definition}

A \newterm{path} of a DFA $\theDFA$ is a sequence of connecting states and transitions. A path that has at least one transition and starts and ends in the same state is a \newterm{cycle}. If a path's transitions scan the symbols $\theSymbolI{1}, \ldots, \theSymbolI{\theLength}$, we say that it \newterm{scans} the string $\theSymbolI{1} \cdots \theSymbolI{\theLength}$. We say that $\theDFA$ \newterm{accepts} the string $\theString$ if it has a path from $\theStartState$ to an accept state that scans $\theString$ and that it \newterm{rejects} $\theString$ otherwise. A DFA $\theDFA$ \newterm{recognizes} the language $\{\theString \in \kleene{\theAlphabet} \mid \theDFA \text{ accepts } \theString\}$. A language is \newterm{regular} if some DFA recognizes it; such languages comprise the class of \newterm{regular languages}. A DFA is \newterm{minimal} if there is no DFA with fewer states that recognizes the same language. Every regular language has a unique minimal DFA, modulo the naming of states \citep{hopcroft-2006-introduction}. A DFA is \newterm{trim} if every state occurs in some accepting path or it consists of a single non-accept state (see \cref{alg:trim-dfa}).

A \newterm{partially-ordered DFA (PODFA)} is a DFA whose only cycles are self-loops, i.e., the reflexive transitive closure of $\theTransitionFunc$ is a partial ordering of the states. PODFAs recognize the class of \newterm{\rTrivial{} languages}\footnote{The name \rTrivial{} comes from an algebraic characterization of PODFAs \citep{brzozowski-fich-1980-languages}. The class also has an equivalent logical characterization called \textbf{LTL}[\textbf{P}] \citep{li-cotterell-2025-characterizing}.} \citep{brzozowski-fich-1980-languages}, a proper subset of the regular languages. \Citet{li-cotterell-2025-characterizing} proved that transformers with softmax attention, strict future masking, fixed precision, and no positional encodings express exactly the \rTrivial{} languages.

\begin{definition}
    A \defn{regular expression} over alphabet $\theAlphabet$ is one of (1) $\emptyString$; (2) $\emptyset$; (3) $\theSymbol$ for some $\theSymbol \in \theAlphabet$; (4) $(R_1 \concatOp R_2)$ for some regular expressions $R_1, R_2$; (5) $(R_1 \cup R_2)$ for some regular expressions $R_1, R_2$; or (6) $\kleene{(R)}$ for some regular expression $R$. Items (1), (2), (3) represent the languages $\{\emptyString\}$, $\emptyset$, $\{\theSymbol\}$, respectively. Items (4)--(6) represent the languages obtained by applying their respective operations.
\end{definition}
Regular expressions describe exactly the regular languages \citep{kleene-1956-representation}. A \newterm{star-free regular expression} is defined as above, except that it may include the complement operation ($\complementOf{\cdot}$) but \emph{not} the Kleene star ($\kleene{\cdot}$). Star-free regular expressions describe exactly the class of \newterm{star-free languages} \citep{schutzenberger-1965-finite}, a proper subset of the regular languages and a proper superset of the \rTrivial{} languages. \Citet{yang-etal-2024-masked} proved that transformers with rightmost unique hard attention, strict future masking, and no positional encodings express exactly the star-free languages.

\begin{definition}
    A \defn{context-free grammar (CFG)} is a tuple $\theCFG = \theCFGTuple$ where
    \begin{enumerate*}[label=(\arabic*)]
        \item $\theVariableSet$ is a finite set called the \defn{variables};
        \item $\theAlphabet$ is a finite set, disjoint from $\theVariableSet$, called the \defn{terminals};
        \item $\theRuleSet$ is a finite set of \defn{rules} of the form $\cfgRule{\theVariable}{\theSententialForm}$, where $\theVariable \in \theVariableSet$ and $\theSententialForm \in \kleene{(\theVariableSet \cup \theAlphabet)}$; and
        \item $\theStartVariable \in \theVariableSet$ is the \defn{start variable}.
    \end{enumerate*}
\end{definition}
Let $\theSententialFormFrom \in \kleene{(\theVariableSet \cup \theAlphabet)}$. If $\theLeftVariable$ is the leftmost variable in $\theSententialFormFrom$ and $\cfgRule{\theLeftVariable}{\theOtherRightSide} \in \theRuleSet$, we can replace that $\theLeftVariable$ in $\theSententialFormFrom$ with $\theOtherRightSide$ to produce a new string in $\kleene{(\theVariableSet \cup \theAlphabet)}$.\footnote{Allowing only leftmost replacements eliminates spurious ambiguity due to differences in replacement order.} A \newterm{derivation} is a finite sequence of such replacements. We denote the set of derivations in CFG $\theCFG$ from $\theSententialFormFrom$ to $\theSententialFormTo$ as $\cfgDerivationSetFromTo{\theCFG}{\theSententialFormFrom}{\theSententialFormTo}$ and the set of derivations from $\theSententialFormFrom$ to any string of terminals as $\cfgDerivationSetFrom{\theCFG}{\theSententialFormFrom}$. A CFG $\theCFG$ \newterm{generates} the string $\theString$ if $\cfgDerivationSetFromTo{\theCFG}{\theStartVariable}{\theString} \neq \emptyset$, and it \newterm{generates} the language $\{\theString \in \kleene{\theAlphabet} \mid \theCFG \text{ generates } \theString \}$. A language is \newterm{context-free} if some CFG generates it, and such languages form the class of \newterm{context-free languages}. Context-free languages are a proper superset of regular languages. A CFG is \newterm{trim} if all of its variables and rules occur in at least one derivation in $\cfgDerivationSetFrom{\theCFG}{\theStartVariable}$ (see \cref{alg:trim-cfg}).
\begin{definition}
    \label{def:cfg}
    A CFG $\theCFG = \theCFGTuple$ is in \defn{Chomsky normal form (CNF)} if $\theRuleSet$ only contains rules of the form
    \begin{enumerate*}[label=(\arabic*)]
        \item $\cfgRule{\theStartVariable}{\varepsilon}$;
        \item $\cfgRule{\theLeftVariable}{\theCNFLeftVariable \theCNFRightVariable}$, where $\theCNFLeftVariable, \theCNFRightVariable \in \theVariableSet \setminus \{\theStartVariable\}$, which we call \defn{binary rules}; or
        \item $\cfgRule{\theLeftVariable}{\theSymbol}$, where $\theSymbol \in \theAlphabet$, which we call \defn{terminal rules}.
    \end{enumerate*}
\end{definition}
Every context-free language has a CFG in CNF that generates it \citep{hopcroft-2006-introduction}. CNF often admits more efficient algorithms than general CFGs.

Finally, let $\uniformDist{A}$ denote the uniform distribution over set $A$, and let $\negativeBinomialDist{r}{p}$ denote a negative binomial distribution with $r$ successes and a success rate of $p$. At several points in this paper, we wish to sample an integer with a minimum value of $\theMinSampledInteger$ and a mean value of $\theMeanSampledInteger > \theMinSampledInteger$ with full support over $\{\theMinSampledInteger, \theMinSampledInteger\!+\!1, \ldots\}$; we do this by sampling from $\negativeBinomialDist{\theMeanSampledInteger - \theMinSampledInteger}{0.5} + \theMinSampledInteger$.

\section{Method}
\label{sec:method}

The goal of our experiments is to investigate how well sequential neural network architectures align with certain formal language classes in terms of the languages they can learn to recognize. We do this for the four classes introduced above: \rTrivial{} languages, star-free languages, regular languages, and context-free languages. As \cref{fig:bubble-diagrams} shows, these classes form a hierarchy. In order to test a wide variety of languages within each class, we propose four algorithms that randomly generate languages from each of these classes (\cref{sec:sampling-podfa,sec:sampling-star-free,sec:sampling-regular,sec:sampling-context-free}). We design our algorithms according to two important desiderata: (1) they avoid sampling languages from smaller classes, and (2) they generate every remaining language in the class with non-zero probability. This way, accurately measuring how well a neural network architecture aligns with a language class is only a matter of scale; one can simply sample more languages to make the experiments more comprehensive. Our approach improves upon similar empirical studies, which either use hand-picked languages \citep{bhattamishra-etal-2020-ability,deletang-etal-2023-neural,van-der-poel-2024-mlregtest,butoi-etal-2025-training,li-cotterell-2025-characterizing} or randomly sample languages without full support over the target class \citep{valvoda-etal-2022-benchmarking,khalighinejad-etal-2023-approximating,van-der-poel-2024-mlregtest,borenstein-etal-2024-what,petty-etal-2026-relic,gupta-etal-2025-randomly}.

We generate a benchmark of \numLanguagesPerClass{} random languages per class. We call this benchmark \newterm{SoL} (\newterm{S}ets \newterm{o}f \newterm{L}anguages).\footnote{SoL is, in a sense, a generalization of the earlier FLaRe benchmark \citep{butoi-etal-2025-training}, which used hand-picked languages.} For each language, we use \citeposs{butoi-etal-2025-training} method to randomly generate balanced datasets of positive and negative strings (i.e., members and non-members of the language). This method generates strings restricted to a desired length range. It generates negative strings both by randomly sampling symbols uniformly and by applying edits to positive strings, using a membership testing algorithm to discard strings that are actually positive. Therefore, all datasets contain a challenging variety of positive and negative strings, including negative strings that closely resemble positive strings. We describe our string sampling and membership testing algorithms in \cref{sec:sampling-strings}. Following \citet{butoi-etal-2025-training}, we generate a training set of 10k strings\footnote{As we show in \cref{sec:more-training-data}, increasing the training data to 100k strings has little effect on accuracy, indicating that 10k is a reasonable choice.} with length range $[0, 40]$, a validation set of 1k strings with length range $[0, 80]$, and a test set of 5,010 strings with length range $[0, 500]$. This way, we test the ability of models to generalize to strings much longer than those seen in training, demonstrating that they have learned the underlying algorithm \citep[cf.][]{deletang-etal-2023-neural,butoi-etal-2025-training}. After generating the datasets, we use them to train neural networks and evaluate each network's ability to read a string and predict whether it is positive or negative (\cref{sec:training}).

\subsection{Sampling \rTrivial{} languages}
\label{sec:sampling-podfa}

To sample an \rTrivial{} language, we randomly build a DFA that is partially-ordered by construction. First, using negative binomial distributions as described in \cref{sec:background}, we randomly sample a number of states $\theNumStates \geq 1$ with mean $\theMeanNumStates$ and an alphabet size $\theNumSymbols \geq 1$ with mean $\theMeanNumSymbols$, where $\theMeanNumStates$ and $\theMeanNumSymbols$ are parameters of the sampling algorithm. We let $\theAlphabet = \{ \theSymbol_0, \ldots, \theSymbol_{\theNumSymbols\!-\!1} \}$ and $\theStateSet = \{ \theStartState, \ldots, \theState_{\theNumStates\!-\!1} \}$, where $\theStartState$ is the start state, and $\theState_0, \ldots, \theState_{\theNumStates\!-\!1}$ serves as an ordering of the states. For each $\theStateFrom_{\theStateIndex} \in \theStateSet$ and $\theSymbol \in \theAlphabet$, with probability $\theIncludeTransitionProb$, we sample a state $\theStateTo \sampleFrom \uniformDist{\{ \theStateFrom_{\theStateIndex}, \ldots, \theState_{\theNumStates\!-\!1} \}}$ and add the transition $\faTransition{\theStateFrom}{\theSymbol}{\theStateTo}$. For each $\theState \in \theStateSet$, with probability $\theIncludeAcceptStateProb$, we make $\theState$ an accept state. In this way, we can sample every possible DFA that conforms to a partial ordering of $\theStateSet$. Then we trim the DFA.

We reject PODFAs that encode $\kleene{\theAlphabet}$ or finite languages using simple checks; doing so ensures that we can always sample both positive and negative strings for our datasets. Since \citeposs{butoi-etal-2025-training} method relies on rejection sampling to generate negative strings, we avoid languages that have small complements so that dataset generation runs reasonably fast. To this end, we define a notion of the \newterm{density} $\languageDensity{\theLanguage}{\theMinLength}{\theMaxLength}$ of a language $\theLanguage$ over alphabet $\theAlphabet$ over a length range $[\theMinLength, \theMaxLength]$.
\begin{equation}
    \languageDensity{\theLanguage}{\theMinLength}{\theMaxLength} \defeq \E_{\theLength \sampleFrom \uniformDist{\{\theMinLength, \ldots, \theMaxLength\}}} \E_{\theString \sampleFrom \uniformDist{\theAlphabet^{\theLength}}} \indicator{\theString \in \theLanguage}
\end{equation}
We can repeatedly sample $\theLength$ and $\theString$ and use a membership testing algorithm to obtain an estimate $\estimatedLanguageDensity{\theLanguage}{\theMinLength}{\theMaxLength}$. Using 50 samples, we reject any PODFA whose language $\theLanguage$ has $\estimatedLanguageDensity{\theLanguage}{0}{500} > 0.8$ (see \cref{alg:has-max-density}). Note that this decreases the probability of high-density languages but does not exclude them outright, since estimating the density is still a matter of chance. We re-sample a PODFA until it satisfies all the requirements. Finally, we minimize the PODFA using Hopcroft's algorithm \citep{hopcroft-1971-algorithm} in order to make subsequent steps as efficient as possible. See \cref{sec:sampling-podfa-details} for details.

\subsection{Sampling star-free languages}
\label{sec:sampling-star-free}

To sample a star-free language, we randomly construct a star-free regular expression and convert it to the equivalent minimal DFA. We first sample an alphabet size $\theNumSymbols \geq 1$ with mean $\theMeanNumSymbols$ as in \cref{sec:sampling-podfa}. We then sample one of six different types of expression: (1) $\emptyString$; (2) $\emptyset$; (3) a symbol $\theSymbol \sampleFrom \uniformDist{\theAlphabet}$; (4) $R_1 \concatOp R_2$ for some expressions $R_1, R_2$; (5) $R_1 \cup R_2$ for some expressions $R_1, R_2$; or (6) $\complementOf{R}$ for some expression $R$. We associate each expression type $\theExpressionType$ with a parameter $\expressionTypeWeight{\theExpressionType} > 0$ that controls the probability of sampling it. For expressions of type (4)--(6), we sample the sub-expressions recursively. In order to prevent expressions from blowing up in size, we cause the probability of expression types that contain sub-expressions to decay with recursion depth. Afterwards, in order to decrease the size of the expression for subsequent steps, we recursively simplify the expression using the following identities: $R \concatOp \emptyset = \emptyset \concatOp R = \emptyset$, $R \concatOp \emptyString = \emptyString \concatOp R = R$, $R \cup \emptyset = \emptyset \cup R = R$, and $\complementOf{\complementOf{R}} = R$. Then, we recursively convert the expression to the equivalent minimal DFA, keeping the DFAs minimal at each step to avoid a blowup in size. We ensure that this minimal DFA's language is not \rTrivial{} by checking that it contains at least one cycle, ignoring self-loops \citep{brzozowski-fich-1980-languages}. We also ensure that the language's density is not too high as in \cref{sec:sampling-podfa}. We re-sample a DFA until it satisfies these requirements. See \cref{sec:sampling-star-free-details} for details.

\subsection{Sampling regular languages}
\label{sec:sampling-regular}

To sample a regular language, we randomly build a DFA. In contrast to prior methods which bound the numbers of states and symbols \citep{valvoda-etal-2022-benchmarking,borenstein-etal-2024-what,akyurek-etal-2024-in-context,gupta-etal-2025-randomly}, we sample from a distribution with full support over DFAs of any size. We sample $\theNumStates$ and $\theNumSymbols$ as in \cref{sec:sampling-podfa}. For each $\theStateFrom \in \theStateSet$ and $\theSymbol \in \theAlphabet$, with probability $\theIncludeTransitionProb$, we sample a state $\theStateTo \sampleFrom \uniformDist{\theStateSet}$ and add the transition $\faTransition{\theStateFrom}{\theSymbol}{\theStateTo}$. For each $\theState \in \theStateSet$, with probability $\theIncludeAcceptStateProb$, we make $\theState$ an accept state. Then we minimize the DFA. \Citet{van-der-poel-2024-mlregtest} tested a similar approach for sampling DFAs but advised against it, as they found that most DFAs recognized languages belonging to an extremely simple subclass called strictly local languages. We obviate this problem by rejecting DFAs that recognize star-free languages, which are a superset of strictly local languages. We check whether the DFA recognizes a star-free language using a method similar to one used by \citet{van-der-poel-2024-mlregtest}. Although this problem is PSPACE-complete \citep{cho-huynh-1991-finite}, we find that it is manageable in practice. Lastly, we check that the density of the language is not too high as in \cref{sec:sampling-podfa}. We re-sample a DFA until it satisfies all requirements. See \cref{sec:sampling-regular-details} for details.

\subsection{Sampling context-free languages}
\label{sec:sampling-context-free}

To sample a context-free language, we randomly construct a CFG in CNF. Unlike prior work \citep{clark-fijalkow-2021-consistent,khalighinejad-etal-2023-approximating,petty-etal-2026-relic}, we ensure that we can sample any context-free language with non-zero probability. We sample a number of variables $\theNumVariables \geq 1$ with mean $\theMeanNumVariables$ and an alphabet size $\theNumSymbols \geq 1$ with mean $\theMeanNumSymbols$. We designate a start variable $\theStartVariable \in \theVariableSet$ and, with probability $\theEmptyRuleProb$, add the rule $\cfgRule{\theStartVariable}{\emptyString}$. We control the number of binary rules per left-hand-side variable with a parameter $\theMeanNumBinaryRules$ and the number of terminal rules per left-hand-side variable with a parameter $\theMeanNumTerminalRules$. For every $\theLeftVariable \in \theVariableSet$ and $\theCNFLeftVariable, \theCNFRightVariable \in \theVariableSet \setminus \{\theStartVariable\}$, with probability $\min(0.9, \theMeanNumBinaryRules/(\theNumVariables\!-\!1)^2)$, we add the rule $\cfgRule{\theLeftVariable}{\theCNFLeftVariable \theCNFRightVariable}$ (if $\theNumVariables = 1$, we use a probability of $0.9$). For every $\theLeftVariable \in \theVariableSet, \theSymbol \in \theAlphabet$, with probability $\min(0.9, \theMeanNumTerminalRules/\theNumSymbols)$, we add the rule $\cfgRule{\theLeftVariable}{\theSymbol}$. Capping the probabilities at $0.9$ ensures that every rule has a chance of not being included, regardless of $\theNumVariables$ and $\theNumSymbols$. Afterwards, we trim the CFG.

The resulting CFG might generate a regular language, but checking whether an arbitrary context-free language is regular is undecidable \citep{greibach-1968-note}. Therefore, we cannot guarantee that all of our CFGs generate non-regular languages, as \cref{fig:bubble-diagrams} reflects. In order to alleviate this issue, with configurable probabilities, we add chains of \newterm{self-embedding rules}, i.e., rules that cause a variable $\theLeftVariable$ to generate at least one terminal to the left and to the right and at least one $\theLeftVariable$ in the middle. For example, the rules $\cfgRule{\theLeftVariable}{\theCNFLeftVariable \theCNFRightVariable}, \cfgRule{\theCNFLeftVariable}{\sym{0}}, \cfgRule{\theCNFRightVariable}{\theLeftVariable \theCNFLeftVariable}$ contain such a chain. The presence of self-embedding chains is a necessary (but not sufficient) condition for a CFG to generate a non-regular language \citep{chomsky-1959-certain}. If the trim CFG has more than one variable, we sample a number of self-embedding rules $\theNumSelfEmbeddingChains \geq 0$ with mean $\theMeanNumSelfEmbeddingChains$. Then, $\theNumSelfEmbeddingChains$ times, we sample a chain length $\theSelfEmbeddingChainLength \geq 2$ with mean $\theMeanSelfEmbeddingChainLength$. Using existing non-start variables, we add a random self-embedding chain of $\theSelfEmbeddingChainLength$ rules. Finally, we check that the trim CFG generates an infinite language \citep{bar-hillel-1961-formal} and that the density of the language is not too high as in \cref{sec:sampling-podfa}, using CKY as the membership testing algorithm \citep{cocke-1969-programming,kasami-1965-efficient,younger-1967-recognition}. The density check is particularly important here, as we found that some CFGs have problematically high density. It also guarantees that the CFG does not generate $\kleene{\theAlphabet}$. We re-sample a CFG until it satisfies these requirements. See \cref{sec:sampling-context-free-details} for details.

\subsection{Calibrating the language distributions}
\label{sec:calibration}

Each sampling algorithm above imposes a probability distribution over an infinite set of languages. Any distribution over an infinite language class must distribute probability unevenly, and the choice of where to concentrate probability affects the expected accuracy of models trained on languages drawn from that distribution. Therefore, we calibrate the parameters of our sampling algorithms so that their distributions have similar expected difficulty according to a baseline model. We sample 30 sets of parameter values for each distribution, then sample 30 languages using each parameter setting. For some regular languages, the star-free-ness check runs out of memory (limited to 4 GB of RAM), in which case we discard its parameter setting. For each language, we generate a training set of 10k examples with lengths in $[0, 40]$ and a test set of 1k examples with lengths in $[0, 500]$, which we use to train and evaluate a baseline model. It consists of two 3-gram language models with add-1 smoothing: one trained on positive strings, and one trained on negative strings. The baseline accepts a string if the positive language model assigns a probability greater than or equal to that of the negative one. As we will show in \cref{sec:results}, the accuracy of this baseline model does significantly correlate with the accuracy of the neural networks. We calculate the average baseline accuracy across languages for each parameter setting. We choose one parameter setting for each language class; we choose the settings that minimize the difference between the maximum and minimum mean baseline accuracies, breaking ties by preferring lower accuracies. See \cref{sec:calibration-details} for details.

\subsection{Sampling strings}
\label{sec:sampling-strings}

\Citeposs{butoi-etal-2025-training} dataset generation method requires two language-specific algorithms: (1) an algorithm for randomly sampling a positive string within a desired length range $\theLengthRange$, and (2) an algorithm for checking whether an arbitrary string is a member of the language. We describe algorithms that work for arbitrary DFAs and CFGs in CNF below.

\paragraph{DFAs.} We represent our randomly sampled \rTrivial{}, star-free, and regular languages as minimal DFAs. In this case, like \citet{butoi-etal-2025-training}, we convert each DFA $\theDFA = \theDFATuple$ to a probabilistic DFA (PDFA) $\theUniformDFA$ with uniform probabilities over possible actions at each state: taking an outgoing transition or, if the state is an accept state, accepting. The PDFA $\theUniformDFA$ induces a probability distribution $\theUniformDFADist$ over $\kleene{\theAlphabet}$. Let $\theValidLengthSet{\theUniformDFA} \defeq \{ \theLength \in \{ \theMinLength, \ldots, \theMaxLength \} \mid \exists \theString \in \theAlphabet^{\theLength} \colon \theUniformDFADist(\theString) > 0 \}$. To sample a positive string, we first sample a length $\theLength \sampleFrom \uniformDist{\theValidLengthSet{\theUniformDFA}}$, then sample from the conditional distribution $\wdfaDistLength{\theUniformDFA}{\theLength}(\theString) \defeq \Prob_{\theStringRandomVar \sampleFrom \theUniformDFADist}[\theStringRandomVar = \theString \mid \stringLength{\theStringRandomVar} = \theLength]$. This requires a preprocessing step that runs in $\bigO{(\theNumStates + \theNumTransitions) \theMaxLength + \theNumStates + \theNumTransitions}$ time. We use a dynamic programming algorithm that makes our approach much faster than \citeposs{butoi-etal-2025-training} $\bigO{(\theNumStates^3 + \theNumTransitions) \theMaxLength^2}$ and \citeposs{van-der-poel-2024-mlregtest} $\bigO{\theNumSymbols \theNumStates \theMaxLength (\theMaxLength - \theMinLength) \log(\theNumStates \theMaxLength)}$. We parallelize parts of the algorithm with PyTorch \citep{paszke-etal-2019-pytorch}. Sampling a string of length $\theLength$ takes time \timeComplexitySampleFromDFA{}. This can be reduced to $\bigO{\theLength}$ using the alias method \citep{walker-1977-efficient,vose-1991-linear}. Our algorithms work not only for PDFAs, but for arbitrary weighted deterministic finite automata with non-negative weights. For testing membership of a string of length $\theLength$, we use the obvious $\bigO{\theLength}$ time algorithm (\cref{alg:simulate-dfa}). See \cref{sec:sampling-strings-from-dfas} for details.

\paragraph{CFGs in CNF.} We represent our randomly sampled context-free languages as trim CFGs in CNF. We convert each CFG $\theCFG = \theCFGTuple$ to a probabilistic CFG (PCFG) $\theUniformCFG$ with uniform probabilities over rules that share the same left-side variable. The PCFG $\theUniformCFG$ induces a probability distribution $\theUniformCFGDist$ over $\kleene{\theAlphabet}$.\footnote{Although the PCFG might not be tight \citep{booth-thompson-1973-applying,chi-geman-1998-estimation}, this does not affect the correctness of our algorithms. See \cref{sec:sampling-strings-from-cfgs}.} Let $\theValidLengthSet{\theUniformCFG} \defeq \{ \theLength \in \{ \theMinLength, \ldots, \theMaxLength \} \mid \exists \theString \in \theAlphabet^{\theLength} \colon \theUniformCFGDist(\theString) > 0 \}$. To sample a positive string, we first sample a length $\theLength \sampleFrom \uniformDist{\theValidLengthSet{\theUniformCFG}}$, then sample from the conditional distribution $\wcfgDistLength{\theUniformCFG}{\theLength}(\theString) \defeq \Prob_{\theStringRandomVar \sampleFrom \theUniformCFGDist}[\theStringRandomVar = \theString \mid \stringLength{\theStringRandomVar} = \theLength]$. This requires a preprocessing step that runs in $\bigO{\theNumBinaryRules \theMaxLength^2 + \theNumVariables \theMaxLength + \theNumRules}$ time, where $\theBinaryRuleSet$ is the set of binary rules. We parallelize parts of the algorithm with PyTorch. The runtime can be reduced to $\bigO{\theNumBinaryRules \theMaxLength^2 + \theNumRules}$ using an approach that is less amenable to parallelization in PyTorch. Sampling a string of length $\theLength$ takes time \timeComplexitySampleFromCFG{}. This can be reduced to $\bigO{\theLength}$ using the alias method. These algorithms are a special case of Algorithms 1--2 by \citet{dusell-chiang-2020-learning} for CNF. They work for arbitrary weighted CFGs with non-negative weights. They also improve upon alternative techniques for length-constrained sampling from CFGs. \Citet{petty-etal-2026-relic} over-sampled strings from a PCFG and bucketed them by length, which is inefficient when the PCFG distributes probability over lengths unevenly. Alternatively, one could intersect a PCFG with a DFA recognizing $\theAlphabet^{\theLength}$ for each $\theLength$ \citep{bar-hillel-1961-formal,nederhof-satta-2003-probabilistic}, but this would require time $\bigO{\theNumRules \theMaxLength^4}$. For testing membership of a string of length $\theLength$, we use a PyTorch implementation of CKY that parallelizes computation across string positions. Implementing this efficiently and running it on GPUs proved crucial, as running CKY on strings in the test set was the main performance bottleneck of our dataset generation pipeline. See \cref{sec:sampling-strings-from-cfgs} for details.

\subsection{Training neural networks}
\label{sec:training}

The way we train and evaluate neural networks closely follows the expressivity experiments of \citet{butoi-etal-2025-training}, whose goal is to discover whether a neural network architecture admits any parameter setting that recognizes a given language. We test four architectures: (1) a causally-masked \newterm{transformer} encoder \citep{vaswani-etal-2017-attention} with pre-norm \citep{wang-etal-2019-learning,nguyen-salazar-2019-transformers} and \newterm{sinusoidal positional encodings (SinPE)}; (2) the same transformer architecture but with \newterm{no positional encodings (NoPE)}; (3) a multi-layer \newterm{simple RNN} \citep{elman-1990-finding} with a $\tanh$ activation function and learned initial hidden states; and (4) a multi-layer \newterm{LSTM} \citep{gers-schmidhuber-2001-lstm} with decoupled input and forget gates and learned initial hidden states. We include transformers with NoPE because they have been shown to have better length generalization than those with SinPE \citep{bhattamishra-etal-2020-ability}. Each model reads an input string symbol-by-symbol and uses a binary classification head attached to the last layer of the last position to classify whether the string belongs to a language. The models do not use additional chain-of-thought steps before making a prediction. Transformers always receive a reserved \bos{} symbol as the first input. We train all models using a binary cross-entropy loss function.\footnote{We do not use the auxiliary loss terms of \citet{butoi-etal-2025-training}, as they showed that those loss terms do not consistently improve accuracy.} The model's loss on the validation set serves as the criterion for learning rate decay and early stopping. Since the validation set contains strings that are longer than those in the training data, the model's ability to generalize to longer strings guides the training process.

We train \numTrials{} models per architecture on each language using random hyperparameters and report results for the model with the highest accuracy on the test set. We randomly sample the maximum number of tokens per batch and the initial learning rate. Unlike \citet{butoi-etal-2025-training}, we also randomly search different model shapes and sizes. For transformers, we sample the number of layers from $\uniformDist{\{1, \ldots, 16\}}$ and the number of attention heads per layer from $\uniformDist{\{1, \ldots, 16\}}$. For simple RNNs and LSTMs, we sample the number of layers from $\uniformDist{\{1, \ldots, 8\}}$. We also sample a target number of parameters $\theNumParameters \sampleFrom \uniformDist{\{10\mathrm{k}, \ldots, 100\mathrm{k}\}}$. We adjust the size of the model's hidden representations to ensure that the total number of parameters is as close as possible to $\theNumParameters$, using SymPy \citep{meurer-etal-2017-sympy} to work out the algebra automatically. For transformers, this means adjusting the model width $d_\mathrm{model}$; for simple RNNs and LSTMs, we adjust the hidden state size. In transformers, we ensure that the size of the feedforward layers is $4 d_\mathrm{model}$. All other details about our architectures and training procedure are identical to those of \citet{butoi-etal-2025-training}.

\section{Results}
\label{sec:results}

\begin{table}[t]
    \caption{Test accuracy of each architecture on each language class. Results are aggregated over \numLanguagesPerClass{} languages per class. For each language, we train \numTrials{} models with random hyperparameters and report results for the model with the best test accuracy. We show the best scores in each column in \textbf{bold}.}
    \label{tab:main-results}
    \centering
    \begin{subtable}[t]{\textwidth}
        \centering
        \small
        \caption{Mean accuracy across languages.}
        \label{tab:mean-accuracy}
        \begin{tabular}{@{}lS[table-format=1.3]@{}lS[table-format=1.3]@{}lS[table-format=1.3]@{}lS[table-format=1.3]@{}l@{}}
\toprule
Architecture & \multicolumn{2}{c}{\podfaLabel{}} & \multicolumn{2}{c}{\starFreeLabel{}} & \multicolumn{2}{c}{\regularLabel{}} & \multicolumn{2}{c}{\contextFreeLabel{}} \\
\midrule
\transformerLabel{} & \meanAndVar{0.999}{.00} & \meanAndVar{0.917}{.10} & \meanAndVar{0.774}{.08} & \meanAndVar{0.999}{.00} \\
\transformerNopeLabel{} & \meanAndVar{0.999}{.00} & \meanAndVar{0.939}{.07} & \meanAndVar{0.783}{.09} & \meanAndVar{0.999}{.00} \\
\rnnLabel{} & \meanAndVar{0.999}{.00} & \meanAndVar{0.999}{.00} & \meanAndVar{0.867}{.13} & \meanAndVar{0.999}{.00} \\
\lstmLabel{} & \meanAndVarBold{1.000}{.00} & \meanAndVarBold{1.000}{.00} & \meanAndVarBold{0.991}{.04} & \meanAndVarBold{0.999}{.00} \\
3-Gram Classifier & \meanAndVar{0.828}{.02} & \meanAndVar{0.929}{.12} & \meanAndVar{0.791}{.03} & \meanAndVar{0.851}{.03} \\
\bottomrule
\end{tabular}

    \end{subtable}
    \par\vspace*{0.5em}
    \begin{subtable}[t]{\textwidth}
        \centering
        \small
        \caption{Proportions of languages learned perfectly. See also \cref{fig:bubble-diagrams}.}
        \label{tab:perfect-rate}
        \begin{tabular}{@{}lS[table-format=1.2]S[table-format=1.2]S[table-format=1.2]S[table-format=1.2]@{}}
\toprule
Architecture & {\podfaLabel{}} & {\starFreeLabel{}} & {\regularLabel{}} & {\contextFreeLabel{}} \\
\midrule
\transformerLabel{} & 0.40 & 0.37 & 0.00 & 0.27 \\
\transformerNopeLabel{} & 0.50 & 0.33 & 0.00 & 0.43 \\
\rnnLabel{} & 0.67 & 0.80 & 0.23 & 0.50 \\
\lstmLabel{} & \bfseries 0.97 & \bfseries 0.90 & \bfseries 0.80 & \bfseries 0.63 \\
3-Gram Classifier & 0.00 & 0.20 & 0.00 & 0.00 \\
\bottomrule
\end{tabular}

    \end{subtable}
\end{table}

We show results aggregated over languages for each class and architecture in \cref{tab:main-results}. We report both the mean accuracy and the proportion of languages that each architecture learns perfectly (i.e., with 100\% accuracy on the test set). We also report results for the baseline 3-gram classifier from \cref{sec:calibration} as an indicator of general difficulty. Cases in which a model recognizes a language perfectly are particularly informative, as they give evidence that an exact solution exists, not just an approximation. \Cref{fig:bubble-diagrams} shows which languages each architecture learns perfectly.

\Citet{yang-etal-2024-masked} and \citet{li-cotterell-2025-characterizing} proved two different expressivity results for transformers based on different simplifying assumptions. The transformers in our experiments, which are based on PyTorch's out-of-the-box implementation, use softmax attention, non-strict future masking, fixed precision, and either sinusoidal positional encodings (SinPE) or no positional encodings (NoPE). \Citet{yang-etal-2024-masked} proved that transformers with \emph{rightmost unique hard} attention, \emph{strict} future masking, any kind of precision, and NoPE recognize the star-free languages, whereas \citet{li-cotterell-2025-characterizing} proved that transformers with softmax attention, strict future masking, fixed precision, and NoPE recognize the \rTrivial{} languages. \Citet{jerad-etal-2025-unique} showed that transformers with \emph{leftmost unique hard} attention, strict future masking, any kind of precision, and NoPE also recognize the \rTrivial{} languages. These expressivity results should be taken as \emph{upper bounds} of what transformers might learn in practice, as the training algorithm is not guaranteed to find optimal parameter settings, or it may generalize from the finite training set in a different way.

As \cref{fig:bubble-diagrams} shows, we find that transformers (both with SinPE and NoPE) conform to star-free languages as an upper bound, but not \rTrivial{} languages. Note that \citeposs{li-cotterell-2025-characterizing} \rTrivial{} result likely applies only to extremely long strings, and our test set of strings up to length 500 may simply not be long enough to see this effect. \Citet{huang-etal-2025-formal} conjecture that transformers length-generalize on languages expressible in C-RASP \citep{yang-chiang-2024-counting}, which corresponds to transformers with \emph{logarithmic} precision in the attention layers. Our results do not contradict this as an upper bound, as all regular languages that are expressible in C-RASP are also star-free \citep{yang-etal-2026-algebraic}. The class of C-RASP languages includes the \rTrivial{} languages but is incomparable to the other classes we study.

Transformers with SinPE and NoPE each recognize languages that the other cannot, but they overlap substantially. In terms of mean accuracy, they do not differ much; all scores are within one standard deviation. Transformers with SinPE have worse than baseline accuracy on star-free languages, and transformers with both SinPE and NoPE have worse than baseline accuracy on regular languages. The simple RNN and LSTM, which have been shown to be at least as expressive as regular languages \citep{merrill-2019-sequential,merrill-etal-2020-formal,svete-cotterell-2023-recurrent}, learn regular languages throughout the hierarchy. On every language class, in terms of both accuracy and number of languages learned perfectly, the LSTM is the best-performing architecture, whereas the transformers are the worst. In \cref{fig:bubble-diagrams}, we see that the simple RNN and LSTM recognize almost a proper superset of what the transformers do. All architectures attain very high accuracy on context-free languages, but they perfectly solve only a fraction of them.

We next test \citeposs{hahn-rofin-2024-why} finding that transformers struggle to learn Boolean functions with high \newterm{sensitivity}. For a Boolean function $f \colon \{-1, 1\}^{\theLength} \rightarrow \realSet$, the sensitivity of $f$ measures how much the output of $f$ changes when a random bit in the input is flipped. We use a generalized sensitivity metric that applies to languages over alphabets with more than two symbols and strings of variable length. For any string $\theString$, position $\theStringPosition$, and symbol $\theSymbol$, let $\stringReplacePosition{\theString}{\theStringPosition}{\theSymbol}$ denote the string $\theString$ with the symbol at position $\theStringPosition$ replaced with $\theSymbol$. Let $\theLanguage$ be a language over alphabet $\theAlphabet$ with $\theNumSymbols \geq 2$. (None of the languages we sampled have unary alphabets; languages with unary alphabets tend to have high density, so our language sampling algorithms reject them with high probability.) The sensitivity of $\theLanguage$ over length range $[\theMinLength, \theMaxLength]$ is
\begin{align}
    \sensitivity{\theLanguage}{\theMinLength}{\theMaxLength} &\defeq \E_{\theLength \sampleFrom \uniformDist{\{\theMinLength, \ldots, \theMaxLength\}}} \E_{\theString \sampleFrom \uniformDist{\theAlphabet^{\theLength}}} \sensitivityString{\theLanguage}{\theString} \\
    \sensitivityString{\theLanguage}{\theString} &\defeq \begin{cases}
        0 & \theString = \emptyString \\
        \E_{\theStringPosition \sampleFrom \uniformDist{\{1, \ldots, \stringLength{\theString}\}}} \E_{\theSymbol \sampleFrom \uniformDist{\theAlphabet \setminus \{\theString_{\theStringPosition}\}}} \indicator{\theString \in \theLanguage \oplus \stringReplacePosition{\theString}{\theStringPosition}{\theSymbol} \in \theLanguage} & \theString \neq \emptyString,
    \end{cases}
\end{align}
where $\oplus$ denotes exclusive or. We can calculate an estimate $\estimatedSensitivity{\theLanguage}{\theMinLength}{\theMaxLength}$ by repeatedly sampling $\theLength$, $\theString$, $\theStringPosition$, and $\theSymbol$ and using the membership testing algorithms mentioned in \cref{sec:sampling-strings}. For each language $\theLanguage$ in our experiments, we calculate $\estimatedSensitivity{\theLanguage}{0}{500}$ using 1k samples.

To understand how the language class, neural network architecture, and sensitivity influence the accuracy of a model, we analyze our results using a linear mixed effects model implemented with \texttt{statsmodels} \citep{seabold-perktold-2010-statsmodels}. We use only the best of the \numTrials{} models for each language and architecture, and we use test accuracy as the response variable. We treat language as a random effect to account for the fact that multiple data points correspond to the same language, and we treat language class, architecture, sensitivity, and baseline accuracy as fixed effects. We model interaction effects between class and architecture and between architecture and sensitivity. We fit the model using REML and perform Wald tests. The statistically significant ($p < 0.05$) results are as follows. As desired, the accuracy of the baseline model correlates with the accuracy of the neural networks. Non-star-free regular languages are generally more difficult than \rTrivial{} languages. Transformers perform poorly on non-star-free regular languages, whereas LSTMs perform strongly, and transformers with SinPE perform poorly on non-\rTrivial{} star-free languages (relative to simple RNNs and \rTrivial{} languages). Interestingly, we see that the transformer's accuracy does correlate negatively with the sensitivity of a language (relative to the simple RNN), affirming the result of \citet{hahn-rofin-2024-why}. See \cref{sec:linear-model-details} for details.

\section{Conclusion}

We proposed a methodology for benchmarking neural network architectures on formal languages sampled with full support over entire language classes, offering much more comprehensive results than benchmarks comprised of hand-picked languages. For transformers, our experiments are consistent with the star-free expressivity upper bound of \citet{yang-etal-2024-masked} and the sensitivity-based learnability result of \citet{hahn-rofin-2024-why}, but not the \rTrivial{} expressivity upper bound of \citet{li-cotterell-2025-characterizing}. However, our benchmark reveals many \rTrivial{} and star-free languages that transformers do not learn, which may be attributable to imperfections in the training process or idealizations in the theoretical results, such as strict future masking. LSTMs almost entirely outperform transformers on formal languages despite transformers' empirical success on natural language. Our methodology provides an important means of testing existing expressivity and learnability theories and other neural network architectures.

\subsection*{AI use statement}

We produced the vast majority of this paper's text, code, experiments, and underlying ideas without AI assistance. We occasionally used generative AI tools for help with writing, code generation, research, guidance on research methodology (e.g., the star-free-ness check mentioned in \cref{sec:sampling-regular} and the linear mixed effects model used in \cref{sec:results}), and proofreading. We have carefully checked all AI-generated content.

\subsection*{Reproducibility statement}

To facilitate reproducibility, we have publicly released all code we used to run our experiments and generate the figures and tables in this paper. In order to make it easy to replicate our software environment, we have provided a Docker container definition which we used when developing our code and running our experiments. In our README, we have documented each of the shell commands we used for each experiment, figure, and table. We use fixed random seeds for all random sampling in our experiments, so our results are reproducible deterministically. (The only exception is the dropout masks used when training neural networks, which can result in some minor variation in results.) We have thoroughly documented our algorithms and experimental settings in \cref{sec:method} and the appendix.

\ifAnonymousMode
\else

\fi

\bibliography{bibliography}

@inproceedings{abney-etal-1999-relating,
    title = "Relating Probabilistic Grammars and Automata",
    author = "Abney, Steven  and
      McAllester, David  and
      Pereira, Fernando",
    booktitle = "Proceedings of the 37th Annual Meeting of the {A}ssociation for {C}omputational {L}inguistics",
    month = jun,
    year = "1999",
    address = "College Park, Maryland, USA",
    publisher = "Association for Computational Linguistics",
    url = "https://aclanthology.org/P99-1070/",
    doi = "10.3115/1034678.1034759",
    pages = "542--549"
}

@inproceedings{akyurek-etal-2024-in-context,
    title = "In-Context Language Learning: Architectures and Algorithms",
    author = "Aky{\"u}rek, Ekin and Wang, Bailin and Kim, Yoon and Andreas, Jacob",
    booktitle = "Forty-first International Conference on Machine Learning",
    pages = "787--812",
    year = "2024",
    volume = "235",
    url = "https://proceedings.mlr.press/v235/akyurek24a.html"
}

@article{bar-hillel-1961-formal,
    title = "On formal properties of simple phrase structure grammars",
    author = "Y. Bar-Hillel and M. Perles and E. Shamir",
    year = "1961",
    volume = "14",
    pages = "143--172",
    journal = "Zeitschrift f{\"u}r Phonetik Sprachwissenschaft und Kommunikationsforschung",
    publisher = "Akademie Verlag GMBH",
}

@inproceedings{bhattamishra-etal-2020-ability,
    title = "On the Ability and Limitations of Transformers to Recognize Formal Languages",
    author = "Bhattamishra, Satwik  and
      Ahuja, Kabir  and
      Goyal, Navin",
    booktitle = "Proceedings of the 2020 Conference on Empirical Methods in Natural Language Processing (EMNLP)",
    year = "2020",
    url = "https://aclanthology.org/2020.emnlp-main.576/",
    pages = "7096--7116"
}

@article{booth-thompson-1973-applying,
    title = "Applying Probability Measures to Abstract Languages",
    author = "Taylor L. Booth and Richard A. Thompson",
    journal = "IEEE Transactions on Computers",
    year = "1973",
    volume = "C-22",
    number = "5",
    pages = "442--450",
    doi = "10.1109/T-C.1973.223746"
}

@inproceedings{borenstein-etal-2024-what,
    title = "What Languages are Easy to Language-Model? {A} Perspective from Learning Probabilistic Regular Languages",
    author = "Borenstein, Nadav  and
      Svete, Anej  and
      Chan, Robin  and
      Valvoda, Josef  and
      Nowak, Franz  and
      Augenstein, Isabelle  and
      Chodroff, Eleanor  and
      Cotterell, Ryan",
    booktitle = "Proceedings of the 62nd Annual Meeting of the Association for Computational Linguistics (Volume 1: Long Papers)",
    year = "2024",
    url = "https://aclanthology.org/2024.acl-long.807",
    pages = "15115--15134"
}

@article{brzozowski-1962-canonical,
    title = "Canonical regular expressions and minimal state graphs for definite events",
    author = "Janusz A. Brzozowski",
    year = "1962",
    journal = "Mathematical Theory of Automata",
    volume = "12",
    pages = "529--561"
}

@article{brzozowski-fich-1980-languages,
    title = "Languages of {R}-trivial monoids",
    journal = "Journal of Computer and System Sciences",
    volume = "20",
    number = "1",
    pages = "32--49",
    year = "1980",
    url = "https://www.sciencedirect.com/science/article/pii/0022000080900033",
    author = "J. A. Brzozowski and Faith E. Fich",
}

@inproceedings{butoi-etal-2025-training,
    title = "Training Neural Networks as Recognizers of Formal Languages",
    author = "Butoi, Alexandra and Khalighinejad, Ghazal and Svete, Anej and Valvoda, Josef and Cotterell, Ryan and DuSell, Brian",
    booktitle = "The Thirteenth International Conference on Learning Representations",
    year = "2025",
    month = apr,
    address = "Singapore",
    url = "https://openreview.net/forum?id=aWLQTbfFgV"
}

@article{chi-1999-statistical,
    title = "Statistical Properties of Probabilistic Context-Free Grammars",
    author = "Chi, Zhiyi",
    editor = "Hirschberg, Julia",
    journal = "Computational Linguistics",
    volume = "25",
    number = "1",
    year = "1999",
    address = "Cambridge, MA",
    publisher = "MIT Press",
    url = "https://aclanthology.org/J99-1004/",
    pages = "131--160"
}

@article{chi-geman-1998-estimation,
    title = "Estimation of Probabilistic Context-Free Grammars",
    author = "Chi, Zhiyi  and
      Geman, Stuart",
    editor = "Hirschberg, Julia",
    journal = "Computational Linguistics",
    volume = "24",
    number = "2",
    year = "1998",
    address = "Cambridge, MA",
    publisher = "MIT Press",
    url = "https://aclanthology.org/J98-2005/",
    pages = "299--305"
}

@article{cho-huynh-1991-finite,
    title = "Finite-automaton aperiodicity is {PSPACE}-complete",
    author = "Sang Cho and Dung T. Huynh",
    journal = "Theoretical Computer Science",
    volume = "88",
    number = "1",
    pages = "99--116",
    year = "1991",
    url = "https://www.sciencedirect.com/science/article/pii/030439759190075D"
}

@article{chomsky-1959-certain,
    title = "On certain formal properties of grammars",
    author = "Noam Chomsky",
    journal = "Information and Control",
    volume = "2",
    number = "2",
    pages = "137--167",
    year = "1959",
    url = "https://www.sciencedirect.com/science/article/pii/S0019995859903626"
}

@inproceedings{clark-2017-testing,
    title = "Testing Distributional Properties of Context-Free Grammars",
    author = "Clark, Alexander",
    booktitle = "Proceedings of The 13th International Conference on Grammatical Inference",
    pages = "42--53",
    year = "2017",
    volume = "57",
    series = "Proceedings of Machine Learning Research",
    url = "https://proceedings.mlr.press/v57/clark16.html"
}

@inproceedings{clark-fijalkow-2021-consistent,
    title = "Consistent unsupervised estimators for anchored {PCFG}s",
    author = "Clark, Alexander  and
      Fijalkow, Nathana{\"e}l",
    booktitle = "Proceedings of the Society for Computation in Linguistics 2021",
    year = "2021",
    url = "https://aclanthology.org/2021.scil-1.60/",
    pages = "471--473"
}

@book{cocke-1969-programming,
    author = "Cocke, John",
    title = "Programming Languages and Their Compilers: Preliminary Notes",
    year = "1969",
    publisher = "New York University",
    url = "https://dl.acm.org/doi/10.5555/1097042"
}

@inproceedings{deletang-etal-2023-neural,
    title = "Neural Networks and the {C}homsky Hierarchy",
    author = "Gr{\'e}goire Del{\'e}tang and Anian Ruoss and Jordi Grau-Moya and Tim Genewein and Li Kevin Wenliang and Elliot Catt and Chris Cundy and Marcus Hutter and Shane Legg and Joel Veness and Pedro A. Ortega",
    booktitle = "The Eleventh International Conference on Learning Representations",
    year = "2023",
    url = "https://openreview.net/forum?id=WbxHAzkeQcn"
}

@inproceedings{du-etal-2023-measure,
    title = "A Measure-Theoretic Characterization of Tight Language Models",
    author = "Du, Li  and
      Torroba Hennigen, Lucas  and
      Pimentel, Tiago  and
      Meister, Clara  and
      Eisner, Jason  and
      Cotterell, Ryan",
    editor = "Rogers, Anna  and
      Boyd-Graber, Jordan  and
      Okazaki, Naoaki",
    booktitle = "Proceedings of the 61st Annual Meeting of the {A}ssociation for {C}omputational {L}inguistics (Volume 1: Long Papers)",
    month = jul,
    year = "2023",
    address = "Toronto, Canada",
    publisher = "Association for Computational Linguistics",
    url = "https://aclanthology.org/2023.acl-long.543/",
    doi = "10.18653/v1/2023.acl-long.543",
    pages = "9744--9770"
}

@inproceedings{dusell-chiang-2020-learning,
    title = "Learning Context-free Languages with Nondeterministic Stack {RNN}s",
    author = "DuSell, Brian  and
      Chiang, David",
    editor = "Fern{\'a}ndez, Raquel  and
      Linzen, Tal",
    booktitle = "Proceedings of the 24th Conference on Computational Natural Language Learning",
    month = nov,
    year = "2020",
    address = "Online",
    publisher = "Association for Computational Linguistics",
    url = "https://aclanthology.org/2020.conll-1.41/",
    doi = "10.18653/v1/2020.conll-1.41",
    pages = "507--519"
}

@article{elman-1990-finding,
    title = "Finding structure in time",
    author = "Jeffrey L. Elman",
    journal = "Cognitive Science",
    volume = "14",
    number = "2",
    pages = "179--211",
    year = "1990",
    url = "https://www.sciencedirect.com/science/article/pii/036402139090002E"
}

@inproceedings{finlayson-etal-2022-makes,
    title = "What Makes Instruction Learning Hard? {A}n Investigation and a New Challenge in a Synthetic Environment",
    author = "Finlayson, Matthew  and
      Richardson, Kyle  and
      Sabharwal, Ashish  and
      Clark, Peter",
    booktitle = "Proceedings of the 2022 Conference on Empirical Methods in Natural Language Processing",
    year = "2022",
    url = "https://aclanthology.org/2022.emnlp-main.27/",
    pages = "414--426"
}

@article{gers-schmidhuber-2001-lstm,
    title = "{LSTM} recurrent networks learn simple context-free and context-sensitive languages",
    author = "Gers, Felix A. and Schmidhuber, J{\"u}rgen",
    journal = "IEEE Transactions on Neural Networks",
    year = "2001",
    volume = "12",
    number = "6",
    pages = "1333--1340",
    url = "https://ieeexplore.ieee.org/document/963769"
}

@article{greibach-1968-note,
    title = "A note on undecidable properties of formal languages",
    author = "Sheila Greibach",
    journal = "Mathematical Systems Theory",
    year = 1968,
    volume = "2",
    pages = "1--6",
    url = "https://link.springer.com/article/10.1007/BF01691341"
}

@inbook{kleene-1956-representation,
    title = "Representation of Events in Nerve Nets and Finite Automata",
    author = "Stephen C. Kleene",
    year = "1956",
    booktitle = "Automata Studies",
    series = "Annals of Mathematics Studies",
    number = "34",
    publisher = "Princeton University Press",
    address = "Princeton, New Jersey, USA",
    pages = "3--42",
    doi = "10.1515/9781400882618-002"
}

@inproceedings{gupta-etal-2025-randomly,
    title = "Randomly Sampled Language Reasoning Problems Reveal Limits of {LLM}s",
    author = "Kavi Gupta and Kate Sanders and Armando Solar-Lezama",
    booktitle = "ICLR 2025 Workshop: VerifAI: AI Verification in the Wild",
    year = "2025",
    month = apr,
    url = "https://openreview.net/forum?id=OC0kqmA1sH"
}

@inproceedings{hahn-rofin-2024-why,
    title = "Why are Sensitive Functions Hard for Transformers?",
    author = "Hahn, Michael  and
      Rofin, Mark",
    editor = "Ku, Lun-Wei  and
      Martins, Andre  and
      Srikumar, Vivek",
    booktitle = "Proceedings of the 62nd Annual Meeting of the Association for Computational Linguistics (Volume 1: Long Papers)",
    month = aug,
    year = "2024",
    address = "Bangkok, Thailand",
    publisher = "Association for Computational Linguistics",
    url = "https://aclanthology.org/2024.acl-long.800/",
    doi = "10.18653/v1/2024.acl-long.800",
    pages = "14973--15008"
}

@inproceedings{hopcroft-1971-algorithm,
    title = "An n log n algorithm for minimizing states in a finite automaton",
    author = "John Hopcroft",
    editor = "Zvi Kohavi and Azaria Paz",
    booktitle = "Theory of Machines and Computations",
    publisher = "Academic Press",
    pages = "189--196",
    year = "1971",
    month = aug,
    url = "https://www.sciencedirect.com/science/article/pii/B9780124177505500221",
    doi = "10.1016/B978-0-12-417750-5.50022-1"
}

@book{hopcroft-2006-introduction, 
    title = "Introduction to Automata Theory, Languages, and Computation",
    edition = "3rd",
    author = "Hopcroft, John E.  and
      Motwani, Rajeev  and
      Ullman, Jeffrey D.",
    year = "2006",
    month = jul,
    publisher = "Addison-Wesley Longman Publishing Co.",
    url = "https://dl.acm.org/doi/book/10.5555/1196416"
}

@inproceedings{huang-etal-2025-formal,
    title = "A Formal Framework for Understanding Length Generalization in Transformers",
    author = "Xinting Huang and Andy Yang and Satwik Bhattamishra and Yash Sarrof and Andreas Krebs and Hattie Zhou and Preetum Nakkiran and Michael Hahn",
    booktitle = "The Thirteenth International Conference on Learning Representations",
    year = "2025",
    month = apr,
    address = "Singapore",
    url = "https://openreview.net/forum?id=U49N5V51rU"
}

@inproceedings{jerad-etal-2025-unique,
    title = "Unique Hard Attention: {A} Tale of Two Sides",
    author = "Jerad, Selim  and
      Svete, Anej  and
      Li, Jiaoda  and
      Cotterell, Ryan",
    booktitle = "Proceedings of the 63rd Annual Meeting of the Association for Computational Linguistics (Volume 2: Short Papers)",
    year = "2025",
    url = "https://aclanthology.org/2025.acl-short.76/",
    pages = "977--996"
}

@techreport{kasami-1965-efficient,
    author = "Tadao Kasami",
    title = "An Efficient Recognition and Syntax-Analysis Algorithm for Context-Free Languages",
    year = "1965",
    institution = "Air Force Cambridge Research Laboratory"
}

@inproceedings{khalighinejad-etal-2023-approximating,
    title = "Approximating {CKY} with Transformers",
    author = "Khalighinejad, Ghazal  and
      Liu, Ollie  and
      Wiseman, Sam",
    booktitle = "Findings of the Association for Computational Linguistics: EMNLP 2023",
    year = "2023",
    url = "https://aclanthology.org/2023.findings-emnlp.934/",
    pages = "14016--14030"
}

@inproceedings{kover-etal-2026-understanding,
    title = "Understanding the Parameter Space Geometry of Transformers Encoding {B}oolean Functions",
    author = "Blanka K{\"o}v{\'e}r and Alexandra Butoi and Anej Svete and Michael Hahn and Ryan Cotterell",
    booktitle = "Forty-third International Conference on Machine Learning",
    year = "2026",
    url = "https://openreview.net/forum?id=rUZVcnQjYW"
}

@inproceedings{li-cotterell-2025-characterizing,
    title = "Characterizing the Expressivity of Fixed-Precision Transformer Language Models",
    author = "Jiaoda Li and Ryan Cotterell",
    booktitle = "The Thirty-ninth Annual Conference on Neural Information Processing Systems",
    year = "2025",
    url = "https://openreview.net/forum?id=29LwAgLFpj"
}

@inproceedings{merrill-2019-sequential,
    title = "Sequential Neural Networks as Automata",
    author = "Merrill, William",
    booktitle = "Proceedings of the Workshop on Deep Learning and Formal Languages: Building Bridges",
    year = "2019",
    publisher = "Association for Computational Linguistics",
    url = "https://aclanthology.org/W19-3901/",
    doi = "10.18653/v1/W19-3901",
    pages = "1--13"
}

@inproceedings{merrill-etal-2020-formal,
    title = "A Formal Hierarchy of {RNN} Architectures",
    author = "Merrill, William  and
      Weiss, Gail  and
      Goldberg, Yoav  and
      Schwartz, Roy  and
      Smith, Noah A.  and
      Yahav, Eran",
    editor = "Jurafsky, Dan  and
      Chai, Joyce  and
      Schluter, Natalie  and
      Tetreault, Joel",
    booktitle = "Proceedings of the 58th Annual Meeting of the Association for Computational Linguistics",
    year = "2020",
    publisher = "Association for Computational Linguistics",
    url = "https://aclanthology.org/2020.acl-main.43/",
    pages = "443--459"
}

@article{meurer-etal-2017-sympy,
    title = "{SymPy}: {S}ymbolic computing in {P}ython",
    author = "Meurer, Aaron and Smith, Christopher P. and Paprocki, Mateusz and {\v C}ert{\'i}k, Ond{\v r}ej and Kirpichev, Sergey B. and Rocklin, Matthew and Kumar, Amit and Ivanov, Sergiu and Moore, Jason K. and Singh, Sartaj and Rathnayake, Thilina and Vig, Sean and Granger, Brian E. and Muller, Richard P. and Bonazzi, Francesco and Gupta, Harsh and Vats, Shivam and Johansson, Fredrik and Pedregosa, Fabian and Curry, Matthew J. and Terrel, Andy R. and Rou{\v c}ka, {\v S}t{\v e}p{\'a}n and Saboo, Ashutosh and Fernando, Isuru and Kulal, Sumith and Cimrman, Robert and Scopatz, Anthony",
    year = "2017",
    volume = "3",
    journal = "PeerJ Computer Science",
    doi = "10.7717/peerj-cs.103"
}

@inproceedings{nederhof-satta-2003-probabilistic,
    title = "Probabilistic Parsing as Intersection",
    author = "Nederhof, Mark-Jan  and
      Satta, Giorgio",
    booktitle = "Proceedings of the Eighth International Workshop on Parsing Technologies",
    month = apr,
    year = "2003",
    address = "Nancy, France",
    url = "https://aclanthology.org/W03-3016/",
    pages = "137--148"
}

@inproceedings{nguyen-salazar-2019-transformers,
    title = "Transformers without Tears: Improving the Normalization of Self-Attention",
    author = "Nguyen, Toan Q.  and
      Salazar, Julian",
    booktitle = "Proceedings of the 16th International Conference on Spoken Language Translation",
    year = "2019",
    publisher = "Association for Computational Linguistics",
    url = "https://aclanthology.org/2019.iwslt-1.17"
}

@inproceedings{paszke-etal-2019-pytorch,
    title = "{P}y{T}orch: An Imperative Style, High-Performance Deep Learning Library",
    author = "Paszke, Adam and Gross, Sam and Massa, Francisco and Lerer, Adam and Bradbury, James and Chanan, Gregory and Killeen, Trevor and Lin, Zeming and Gimelshein, Natalia and Antiga, Luca and Desmaison, Alban and Kopf, Andreas and Yang, Edward and DeVito, Zachary and Raison, Martin and Tejani, Alykhan and Chilamkurthy, Sasank and Steiner, Benoit and Fang, Lu and Bai, Junjie and Chintala, Soumith",
    year = "2019",
    booktitle = "Advances in Neural Information Processing Systems",
    publisher = "Curran Associates, Inc.",
    volume = "32",
    url = "https://papers.nips.cc/paper_files/paper/2019/hash/bdbca288fee7f92f2bfa9f7012727740-Abstract.html"
}

@article{petty-etal-2026-relic,
    title = "{RELIC}: Evaluating Complex Reasoning via the Recognition of Languages In-Context",
    author = "Petty, Jackson  and
      Hu, Michael Y.  and
      Wang, Wentao  and
      Ravfogel, Shauli  and
      Merrill, William  and
      Linzen, Tal",
    journal = "Transactions of the Association for Computational Linguistics",
    volume = "14",
    year = "2026",
    address = "Cambridge, MA",
    publisher = "MIT Press",
    url = "https://aclanthology.org/2026.tacl-1.65/",
    doi = "10.1162/tacl.a.735",
    pages = "1431--1452"
}

@article{schutzenberger-1965-finite,
    title = "On finite monoids having only trivial subgroups",
    author = "M. P. Sch{\"u}tzenberger",
    journal = "Information and Control",
    volume = "8",
    number = "2",
    pages = "190--194",
    year = "1965",
    url = "https://www.sciencedirect.com/science/article/pii/S0019995865901087"
}

@article{seabold-perktold-2010-statsmodels,
    author = "Seabold, Skipper and Perktold, Josef",
    title = "Statsmodels: Econometric and Statistical Modeling with {P}ython",
    journal = "9th Python in Science Conference",
    year = "2010",
    doi = "10.25080/Majora-92bf1922-011"
}

@article{smith-johnson-2007-weighted,
    author = "Smith, Noah A. and Johnson, Mark",
    title = "Weighted and Probabilistic Context-Free Grammars Are Equally Expressive",
    journal = "Computational Linguistics",
    volume = "33",
    number = "4",
    pages = "477--491",
    year = "2007",
    month = "12",
    url = "https://direct.mit.edu/coli/article/33/4/477/1961/Weighted-and-Probabilistic-Context-Free-Grammars"
}

@inproceedings{snaebjarnarson-etal-2026-causally,
    title = "Causally Evaluating the Learnability of Formal Language Tasks",
    author = "Sn{\ae}bjarnarson, V{\'e}steinn and Svete, Anej and Valvoda, Josef and Boumasmoud, Reda and DuSell, Brian and Cotterell, Ryan",
    booktitle = "Forty-third International Conference on Machine Learning",
    year = "2026",
    month = jul,
    address = "Seoul, South Korea",
    url = "https://openreview.net/forum?id=sYUCXUeApn"
}

@article{strobl-etal-2024-formal,
    title = "What Formal Languages Can Transformers Express? {A} Survey",
    author = "Strobl, Lena  and
      Merrill, William  and
      Weiss, Gail  and
      Chiang, David  and
      Angluin, Dana",
    journal = "Transactions of the Association for Computational Linguistics",
    volume = "12",
    year = "2024",
    url = "https://aclanthology.org/2024.tacl-1.30/",
    pages = "543--561"
}

@inproceedings{svete-cotterell-2023-recurrent,
    title = "Recurrent Neural Language Models as Probabilistic Finite-state Automata",
    author = "Svete, Anej  and
      Cotterell, Ryan",
    booktitle = "Proceedings of the 2023 Conference on Empirical Methods in Natural Language Processing",
    year = "2023",
    publisher = "Association for Computational Linguistics",
    url = "https://aclanthology.org/2023.emnlp-main.502/",
    pages = "8069--8086"
}

@article{thompson-1968-programming,
    title = "Programming Techniques: Regular expression search algorithm",
    author = "Thompson, Ken",
    year = "1968",
    month = jun,
    publisher = "Association for Computing Machinery",
    address = "New York, New York, USA",
    volume = "11",
    number = "6",
    journal = "Commun. ACM",
    pages = "419--422",
    doi = "10.1145/363347.363387"
}

@inproceedings{valvoda-etal-2022-benchmarking,
    title = "Benchmarking Compositionality with Formal Languages",
    author = "Valvoda, Josef  and
      Saphra, Naomi  and
      Rawski, Jonathan  and
      Williams, Adina  and
      Cotterell, Ryan",
    booktitle = "Proceedings of the 29th International Conference on Computational Linguistics",
    year = "2022",
    url = "https://aclanthology.org/2022.coling-1.525/",
    pages = "6007--6018"
}

@article{van-der-poel-2024-mlregtest,
    author = "Sam van der Poel and Dakotah Lambert and Kalina Kostyszyn and Tiantian Gao and Rahul Verma and Derek Andersen and Joanne Chau and Emily Peterson and Cody St. Clair and Paul Fodor and Chihiro Shibata and Jeffrey Heinz",
    title = "{MLR}eg{T}est: A Benchmark for the Machine Learning of Regular Languages",
    journal = "Journal of Machine Learning Research",
    year = "2024",
    volume = "25",
    number = "283",
    pages = "1--45",
    url = "https://jmlr.org/papers/v25/23-0518.html"
}

@inproceedings{vaswani-etal-2017-attention,
    title = "Attention is All you Need",
    author = "Vaswani, Ashish and Shazeer, Noam and Parmar, Niki and Uszkoreit, Jakob and Jones, Llion and Gomez, Aidan N. and Kaiser, {\L}ukasz and Polosukhin, Illia",
    booktitle = "Advances in Neural Information Processing Systems",
    year = "2017",
    volume = "30",
    url = "https://papers.nips.cc/paper_files/paper/2017/hash/3f5ee243547dee91fbd053c1c4a845aa-Abstract.html"
}

@article{vose-1991-linear,
    author = "Vose, Michael D.",
    journal = "IEEE Transactions on Software Engineering",
    title = "A linear algorithm for generating random numbers with a given distribution",
    year = "1991",
    volume = "17",
    number = "9",
    pages = "972--975",
    doi = "10.1109/32.92917"
}

@article{walker-1977-efficient,
    title = "An Efficient Method for Generating Discrete Random Variables with General Distributions",
    author = "Walker, Alastair J.",
    year = "1977",
    month = sep,
    publisher = "Association for Computing Machinery",
    address = "New York, New York, USA",
    volume = "3",
    number = "3",
    journal = "ACM Transactions on Mathematical Software",
    pages = "253--256",
    doi = "10.1145/355744.355749"
}

@inproceedings{wang-etal-2019-learning,
    title = "Learning Deep Transformer Models for Machine Translation",
    author = "Wang, Qiang  and
      Li, Bei  and
      Xiao, Tong  and
      Zhu, Jingbo  and
      Li, Changliang  and
      Wong, Derek F.  and
      Chao, Lidia S.",
    booktitle = "Proceedings of the 57th Annual Meeting of the Association for Computational Linguistics",
    month = jul,
    year = "2019",
    publisher = "Association for Computational Linguistics",
    url = "https://aclanthology.org/P19-1176",
    doi = "10.18653/v1/P19-1176",
    pages = "1810--1822"
}

@inproceedings{yang-chiang-2024-counting,
    title = "Counting Like Transformers: Compiling Temporal Counting Logic Into Softmax Transformers",
    author = "Andy Yang and David Chiang",
    booktitle = "First Conference on Language Modeling",
    year = "2024",
    month = oct,
    address = "Philadelphia, Pennsylvania, USA",
    url = "https://openreview.net/forum?id=FmhPg4UJ9K"
}

@inproceedings{yang-etal-2024-masked,
    title = "Masked Hard-Attention Transformers Recognize Exactly the Star-Free Languages",
    author = "Andy Yang and David Chiang and Dana Angluin",
    booktitle = "The Thirty-eighth Annual Conference on Neural Information Processing Systems",
    year = "2024",
    url = "https://openreview.net/forum?id=FBMsBdH0yz"
}

@inproceedings{yang-etal-2026-algebraic,
    title = "Algebraic Decomposition Theory for Transformer Length Generalization",
    author = "Andy Yang and Blerta Veseli and Corentin Barloy and Micha{\"e}l Cadilhac and Andreas Krebs and Charles Paperman and Howard Straubing and Michael Hahn",
    booktitle = "Third Conference on Language Modeling",
    year = "2026",
    month = oct,
    address = "San Francisco, California, USA",
    url = "https://openreview.net/forum?id=fAvNUFbBfM"
}

@article{younger-1967-recognition,
    title = "Recognition and parsing of context-free languages in time $n^3$",
    author = "Daniel H. Younger",
    journal = "Information and Control",
    volume = "10",
    number = "2",
    pages = "189--208",
    year = "1967",
    url = "https://www.sciencedirect.com/science/article/pii/S001999586780007X"
}
\bibliographystyle{iclr2027_conference}

\appendix

\section{Details of language sampling algorithms}

Here, we provide more detail about the language sampling algorithms described in \cref{sec:sampling-podfa,sec:sampling-star-free,sec:sampling-regular,sec:sampling-context-free}. First, we provide pseudocode for some of the standard algorithms mentioned in \cref{sec:background}. We give the string membership testing algorithm for DFAs in \cref{alg:simulate-dfa}, the algorithm for trimming DFAs in \cref{alg:trim-dfa}, and the algorithm for trimming CFGs in CNF in \cref{alg:trim-cfg}. We give some standard graph algorithms in \cref{alg:vertexes,alg:has-cycle}. Our algorithm for estimating the density of a language (\cref{alg:has-max-density}) reduces the number of calls to the membership testing algorithm by exiting early if the running estimate becomes small enough or too large. In the following sections, let $\bernoulliDist{p}$ denote a Bernoulli distribution with success probability $p$.

\begin{algorithm}[h]
    \begin{algorithmic}[1]
        \Func{$\algorithmName{SimulateDFA}(\theDFA = \theDFATuple, \theString = \theSymbolI{1} \cdots \theSymbolI{\theLength})$}
            \State $\theState \gets \theStartState$
            \For{$\theSymbol = \theSymbolI{1}, \ldots, \theSymbolI{\theLength}$}
                \State $\theState \gets \theTransitionFunc(\theState, \theSymbol)$
                \If{$\theState = \nullTransition$}
                    \State \Return $\false$
                \EndIf
            \EndFor
            \State \Return $\theState \in \theAcceptStateSet$
        \EndFunc
    \end{algorithmic}
    \caption{Check whether a DFA $\theDFA$ accepts a string $\theString \in \kleene{\theAlphabet}$. Time complexity: $\bigO{\theLength}$.}
    \label{alg:simulate-dfa}
\end{algorithm}

\begin{algorithm}[h]
    \begin{algorithmic}[1]
        \newcommand{\newStateSet}{\macro{\theStateSet'}}
        \Func{$\algorithmName{TrimDFA}(\theDFA = \theDFATuple)$}
            \State $E \gets \text{an empty mapping from $\theStateSet$ to $\powerSet{\theStateSet}$}$
            \For{$\faTransition{\theStateFrom}{\theSymbol}{\theStateTo} \in \theTransitionFunc$}
                \State add $\theStateTo$ to $E[\theStateFrom]$
            \EndFor
            \State $\newStateSet \gets \algorithmName{Vertexes}(\{\theStartState\}, \theStateFrom \mapsto E[\theStateFrom])$
            \State $E \gets \text{an empty mapping from $\newStateSet$ to $\powerSet{\newStateSet}$}$
            \For{$\faTransition{\theStateFrom}{\theSymbol}{\theStateTo} \in \theTransitionFunc$}
                \If{$\theStateFrom, \theStateTo \in \newStateSet$}
                    \State add $\theStateFrom$ to $E[\theStateTo]$
                \EndIf
            \EndFor
            \State $\theAcceptStateSet' \gets \theAcceptStateSet \cap \newStateSet$
            \State $\newStateSet \gets \algorithmName{Vertexes}(\theAcceptStateSet', \theStateTo \mapsto E[\theStateTo])$
            \State $\theTransitionFunc' \gets \{ \faTransition{\theStateFrom}{\theSymbol}{\theStateTo} \in \theTransitionFunc \mid \theStateFrom, \theStateTo \in \newStateSet \}$
            \State add $\theStartState$ to $\newStateSet$
            \State \Return $(\newStateSet, \theAlphabet, \theTransitionFunc', \theStartState, \theAcceptStateSet')$
        \EndFunc
    \end{algorithmic}
    \caption{Trim useless states and transitions from a DFA $\theDFA$. See \cref{alg:vertexes} for $\algorithmName{Vertexes}$. Time complexity: $\bigO{\theNumStates + \theNumTransitions}$.}
    \label{alg:trim-dfa}
\end{algorithm}

\begin{algorithm}[h]
    \begin{algorithmic}[1]
        \Func{$\algorithmName{Vertexes}(R, f \colon V \rightarrow \powerSet{V})$}
            \State $A \gets \text{a stack containing the elements of } R$
            \State $D \gets R$
            \While{$A$ is not empty}
                \State pop $u$ from $A$
                \For{$v \in f(u)$}
                    \If{$v \notin D$}
                        \State add $v$ to $D$
                        \State push $v$ to $A$
                    \EndIf
                \EndFor
            \EndWhile
            \State \Return $D$
        \EndFunc
    \end{algorithmic}
    \caption{For a directed graph $G = (V, E)$, using depth-first search, enumerate the subset of vertexes that are reachable from any vertex in $R \subseteq V$. The graph $G$ is represented with a successor function $f$ and does not need to be fully instantiated in memory. Time complexity: $\bigO{|V| + |E|}$ if $f(u)$ runs in $\bigO{|f(u)|}$ time.}
    \label{alg:vertexes}
\end{algorithm}

\begin{algorithm}[h]
    \begin{algorithmic}[1]
        \newcommand{\newVariableSet}{\macro{\theVariableSet'}}
        \Func{$\algorithmName{TrimCFG}(\theCFG = \theCFGTuple)$}
            \State $\newVariableSet \gets \algorithmName{ProductiveVariables}(\theCFG)$ \label{line:partition-func-start}
            \State $\theEdges \gets \text{an empty mapping from $\newVariableSet$ to $\powerSet{\newVariableSet}$}$
            \For{$\cfgRule{\theLeftVariable}{\theCNFLeftVariable \theCNFRightVariable} \in \theRuleSet$}
                \If{$\theCNFLeftVariable, \theCNFRightVariable \in \newVariableSet$}
                    \State add $\theCNFLeftVariable$ and $\theCNFRightVariable$ to $\theEdges[\theLeftVariable]$
                \EndIf
            \EndFor \label{line:partition-func-end}
            \State $\newVariableSet \gets \algorithmName{Vertexes}(\{\theStartVariable\}, \theVariable \mapsto \theEdges[\theVariable])$
            \State $\theRuleSet' \gets \{ \cfgRule{\theStartVariable}{\emptyString} \in \theRuleSet \} \cup \{\cfgRule{\theLeftVariable}{\theCNFLeftVariable \theCNFRightVariable} \in \theRuleSet \mid \theLeftVariable, \theCNFLeftVariable, \theCNFRightVariable \in \newVariableSet \} \cup \{ \cfgRule{\theLeftVariable}{\theSymbol} \in \theRuleSet \mid \theLeftVariable \in \newVariableSet \}$
            \State \Return $(\newVariableSet, \theAlphabet, \theRuleSet', \theStartVariable)$
        \EndFunc
    \end{algorithmic}
    \caption{Trim useless variables and rules from a CFG $\theCFG$ in Chomsky normal form. Lines \ref{line:partition-func-start}--\ref{line:partition-func-end} are equivalent to running \citeposs{smith-johnson-2007-weighted} algorithm in the Boolean semiring. See \cref{alg:productive-variables} for $\algorithmName{ProductiveVariables}$ and \cref{alg:vertexes} for $\algorithmName{Vertexes}$. Time complexity: $\bigO{\theNumVariables^2 + \theNumVariables \theNumRules + \theNumRules}$.}
    \label{alg:trim-cfg}
\end{algorithm}

\begin{algorithm}[h]
    \begin{algorithmic}[1]
        \newcommand{\binaryRules}{\macro{\theRuleSet'_\mathrm{bin}}}
        \newcommand{\preterminalSet}{\macro{T_0}}
        \newcommand{\currVariableSet}{\macro{T}}
        \newcommand{\nextVariableSet}{\macro{T'}}
        \Func{$\algorithmName{ProductiveVariables}(\theCFG = \theCFGTuple)$}
            \State $\binaryRules \gets \{ \cfgRule{\theLeftVariable}{\theCNFLeftVariable \theCNFRightVariable} \in \theRuleSet \mid \theLeftVariable \neq \theStartVariable \}$
            \State $\preterminalSet \gets \{ \theLeftVariable \mid \theLeftVariable \neq \theStartVariable \}_{\cfgRule{\theLeftVariable}{\theSymbol} \in \theRuleSet}$
            \State $\currVariableSet \gets \preterminalSet$
            \Loop
                \State $\nextVariableSet \gets \preterminalSet$
                \For{$\cfgRule{\theLeftVariable}{\theCNFLeftVariable \theCNFRightVariable} \in \binaryRules$}
                    \If{$\theCNFLeftVariable \in \currVariableSet$ and $\theCNFRightVariable \in \currVariableSet$}
                        \State add $\theLeftVariable$ to $\nextVariableSet$
                    \EndIf
                \EndFor
                \If{$|\nextVariableSet| = |\currVariableSet|$}
                    \State \Return $\currVariableSet$
                \EndIf
                \State $\currVariableSet \gets \nextVariableSet$
            \EndLoop
        \EndFunc
    \end{algorithmic}
    \caption{Given a CFG $\theCFG$ in Chomsky normal form, determine the set of variables in $\theVariableSet \setminus \{\theStartVariable\}$ that generate at least one string. Time complexity: $\bigO{\theNumVariables^2 + \theNumVariables \theNumRules + \theNumRules}$.}
    \label{alg:productive-variables}
\end{algorithm}

\begin{algorithm}[h]
    \begin{algorithmic}[1]
        \Func{$\algorithmName{HasCycle}(r, f \colon V \rightarrow \powerSet{V})$}
            \State $S \gets \{r\}$
            \State $F \gets \emptyset$
            \State $A \gets \text{ a stack consisting of } \{(r, f(r), 0)\}$
            \While{$A$ is not empty}
                \State $(u, f_u, i) \gets \text{the top of } A$
                \If{$i < |f_u|$}
                    \State $v \gets (f_u)_i$ \Comment{Get the $i$\textsuperscript{th} element of $f_u$, indexed from 0.}
                    \State replace the top of $A$ with $(u, f_u, i+1)$
                    \If{$v \notin F$}
                        \If{$v \in S$}
                            \State \Return $\true$
                        \Else
                            \State add $v$ to $S$
                            \State push $(v, f(v), 0)$ to $A$
                        \EndIf
                    \EndIf
                \Else
                    \State pop $A$
                    \State add $u$ to $F$
                \EndIf
            \EndWhile
            \State \Return $\false$
        \EndFunc
    \end{algorithmic}
    \caption{For a directed graph $G = (V, E)$, using depth-first search, determine whether $G$ contains a cycle reachable from $r \in V$. The graph $G$ is represented with a successor function $f$ and does not need to be fully instantiated in memory. Time complexity: $\bigO{|V| + |E|}$ if $f(u)$ runs in $\bigO{|f(u)|}$ time.}
    \label{alg:has-cycle}
\end{algorithm}

\begin{algorithm}[h]
    \newcommand{\membershipTester}{\macro{f}}
    \begin{algorithmic}[1]
        \Func{$\algorithmName{HasMaxDensity}(\membershipTester \colon \kleene{\theAlphabet} \rightarrow \booleanSet, \theMaxDensity, \theNumDensitySamples, \theMinLength, \theMaxLength, \theAlphabet)$}
            \State $c \gets 0$
            \For{$i = 0, \ldots, \theNumDensitySamples\!-\!1$}
                \If{$\frac{c}{\theNumDensitySamples} > \theMaxDensity$}
                    \State \Return $\false$ \Comment{Even if all remaining samples are negative, the density will be too high.}
                \ElsIf{$\frac{c + \theNumDensitySamples - i}{\theNumDensitySamples} \leq \theMaxDensity$}
                    \State \Return $\true$ \Comment{Even if all remaining samples are positive, the density will be low enough.}
                \EndIf
                \State sample $\theLength \sampleFrom \uniformDist{\{\theMinLength, \ldots, \theMaxLength\}}$
                \State sample $\theString \sampleFrom \uniformDist{\theAlphabet^{\theLength}}$
                \State $c \gets c + \indicator{\membershipTester(\theString)}$
            \EndFor
            \State \Return $\frac{c}{\theNumDensitySamples} \leq \theMaxDensity$
        \EndFunc
    \end{algorithmic}
    \caption{Estimate the density of a language and check whether it is less than or equal to $\theMaxDensity$. The language is represented by a membership testing algorithm $\membershipTester$.}
    \label{alg:has-max-density}
\end{algorithm}

\clearpage

\subsection{Details of sampling \rTrivial{} languages}
\label{sec:sampling-podfa-details}

We give pseudocode for our \rTrivial{} language sampling algorithm (\cref{sec:sampling-podfa}) in \cref{alg:sample-pofa}.

\begin{algorithm}[h]
    \begin{algorithmic}[1]
        \Func{$\algorithmName{SamplePODFA}(\theMeanNumStates, \theMeanNumSymbols, \theIncludeTransitionProb, \theIncludeAcceptStateProb, \theMaxDensity, \theNumDensitySamples, \theMinLength, \theMaxLength)$}
            \Loop
                \State sample $\theNumStates \sampleFrom \negativeBinomialDist{\theMeanNumStates - 1}{0.5} + 1$
                \State sample $\theNumSymbols \sampleFrom \negativeBinomialDist{\theMeanNumSymbols - 1}{0.5} + 1$
                \State $\theStateSet \gets \{ \theStartState, \ldots, \theStateFrom_{\theNumStates - 1} \}$
                \State $\theAlphabet \gets \{ \theSymbol_0, \ldots, \theSymbol_{\theNumSymbols - 1} \}$
                \State $\theTransitionFunc \gets \text{an empty transition function}$
                \State $\theAcceptStateSet \gets \emptyset$
                \For{$\theStateFrom_{\theStateIndex} = \theStartState, \ldots, \theStateFrom_{\theNumStates-1}$}
                    \For{$\theSymbol \in \theAlphabet$}
                        \If{$\theProposition \sampleFrom \bernoulliDist{\theIncludeTransitionProb}$}
                            \State sample $\theStateTo \sampleFrom \uniformDist{\{\theStateFrom_{\theStateIndex}, \ldots, \theStateFrom_{\theNumStates-1}\}}$
                            \State add $\faTransition{\theStateFrom_{\theStateIndex}}{\theSymbol}{\theStateTo}$ to $\theTransitionFunc$
                        \EndIf
                    \EndFor
                    \If{$\theProposition \sampleFrom \bernoulliDist{\theIncludeAcceptStateProb}$}
                        \State add $\theStateFrom_{\theStateIndex}$ to $\theAcceptStateSet$
                    \EndIf
                \EndFor
                \State $\theDFA = (\theStateSet, \theAlphabet, \theTransitionFunc, \theStartState, \theAcceptStateSet) \gets \algorithmName{TrimDFA}((\theStateSet, \theAlphabet, \theTransitionFunc, \theStartState, \theAcceptStateSet))$
                \If{$\lnot(|\theStateSet| = 1 \text{ and } \theStartState \notin \theAcceptStateSet)$ \text{ and} \Comment{$\theDFA$ does not recognize $\emptyset$} \\
                    \qquad \qquad $\lnot(|\theAcceptStateSet| = |\theStateSet| \text{ and } \theTransitionFunc \text{ is complete and } \exists \faTransition{\theStateFrom}{\theSymbol}{\theStateTo} \in \theTransitionFunc~[\theStateFrom = \theStateTo]) \text{and}$ \Comment{$\theDFA$ does not recognize $\kleene{\theAlphabet}$} \\
                    \qquad \qquad $\exists \faTransition{\theStateFrom}{\theSymbol}{\theStateTo} \in \theTransitionFunc~[\theStateFrom = \theStateTo] \text{ and}$ \Comment{$\theDFA$ recognizes an infinite language} \\
                    \qquad \qquad $\algorithmName{HasMaxDensity}(\theString \mapsto \algorithmName{SimulateDFA}(\theDFA, \theString), \theMaxDensity, \theNumDensitySamples, \theMinLength, \theMaxLength, \theAlphabet)$}
                    \State \Return $\algorithmName{MinimizeDFA}(\theDFA)$
                \EndIf
            \EndLoop
        \EndFunc
    \end{algorithmic}
    \caption{Randomly sample a PODFA, where $\theMeanNumStates > 1$ is the mean number of states, $\theMeanNumSymbols > 1$ is the mean alphabet size, 
    $\theIncludeTransitionProb \in [0, 1]$ is the probability of adding a transition for a given $(\theStateFrom, \theSymbol) \in \theStateSet \times \theAlphabet$, and $\theIncludeAcceptStateProb \in [0, 1]$ is the probability of making a state an accept state. The output is a minimal PODFA. $\algorithmName{MinimizeDFA}$ is Hopcroft's DFA minimization algorithm.}
    \label{alg:sample-pofa}
\end{algorithm}

\clearpage

\subsection{Details of sampling star-free languages}
\label{sec:sampling-star-free-details}

Here, we provide more detail about our star-free language sampling algorithm (\cref{sec:sampling-star-free}). First, we detail how we use the weights $\expressionTypeWeight{\theExpressionType}$ to sample regular expression types. We cause the probability of expression types that contain sub-expressions to decay with recursion depth $\theExpressionDepth$, where the initial depth is $\theExpressionDepth = 0$. Let $\expressionArity{\theExpressionType}$ be the number of sub-expressions in expression type $\theExpressionType$, and let $\theExpressionSharpness > 0$ be a sharpness parameter that controls the rate of decay. Then the probability of sampling $\theExpressionType$ is
\begin{equation}
    p(\theExpressionType) \propto \frac{\expressionTypeWeight{\theExpressionType} + \theExpressionSharpness \theExpressionDepth}{\expressionArity{\theExpressionType} + 1}.
\end{equation}
For expressions of type (4)--(6), we sample the sub-expressions recursively with depth $\theExpressionDepth+1$.

Next, we provide more detail about converting the simplified regular expression to the equivalent minimal DFA. Constructing the minimal DFA for types (1)--(3) is straightforward. For an expression $R_1 \concatOp R_2$, where $R_1$ and $R_2$ have minimal DFAs $\theDFA_1$ and $\theDFA_2$ for $R_1$ and $R_2$, we construct a nondeterministic finite automaton (NFA) that recognizes the language of $R_1 \concatOp R_2$ using Thompson's construction \citep{thompson-1968-programming} and convert it to the minimal DFA using Brzozowski's algorithm \citep{brzozowski-1962-canonical}. Although this can result in an exponential blowup of states, we find that this is not an issue in practice. For an expression $R_1 \cup R_2$ with minimal DFAs $\theDFA_1$ and $\theDFA_2$ for $R_1$ and $R_2$, we construct a DFA that recognizes the language of $R_1 \cup R_2$ using the product construction \citep{hopcroft-2006-introduction} and minimize it using Hopcroft's algorithm. For an expression $\complementOf{R}$ with minimal DFA $\theDFA$ for $R$, we make $\theDFA$ complete (i.e., we add a trap state if necessary to ensure that $\theTransitionFunc$ never outputs $\nullTransition$), flip its accept and non-accept states, and trim any states that cannot lead to an accept state. Note that in order to keep the complement DFA minimal, we need to treat the DFA encoding $\emptyset$, which consists of a single non-accept state, as a special case.

Checking whether the minimal DFA is partially-ordered is enough to identify \rTrivial{} languages and only \rTrivial{} languages. Proof: If the minimal DFA is partially-ordered, clearly its language is \rTrivial{}. If the minimal DFA contains a cycle of size 2 or more, since minimization can never increase the size of a cycle, all equivalent DFAs also contain cycles of size 2 or more and are not partially-ordered. Therefore, the language cannot be \rTrivial{}.

We provide pseudocode in \cref{alg:sample-sfre,alg:sample-star-free-dfa,alg:is-podfa}.

\begin{algorithm}[h]
    \begin{algorithmic}[1]
        \Func{$\algorithmName{SampleSFDFA}(\theMeanNumSymbols, \theExpressionWeightVector, \theExpressionSharpness, \theMaxDensity, \theNumDensitySamples, \theMinLength, \theMaxLength)$}
            \Loop
                \State sample $\theNumSymbols \sampleFrom \negativeBinomialDist{\theMeanNumSymbols - 1}{0.5} + 1$
                \State $\theAlphabet \gets \{\theSymbol_0, \ldots, \theSymbol_{\theNumSymbols-1} \}$
                \State $\theDFA \gets \algorithmName{SFREToMinDFA}(\algorithmName{SimplifySFRE}(\algorithmName{SampleSFRE}(0, \theAlphabet, \theExpressionWeightVector, \theExpressionSharpness)), \theAlphabet)$
                \If{$\lnot\algorithmName{IsPODFA}(\theDFA)$ and \\
                    \qquad \qquad $\algorithmName{HasMaxDensity}(\theString \mapsto \algorithmName{SimulateDFA}(\theDFA, \theString), \theMaxDensity, \theNumDensitySamples, \theMinLength, \theMaxLength, \theAlphabet)$}
                    \State \Return $\theDFA$
                \EndIf
            \EndLoop
        \EndFunc
    \end{algorithmic}
    \caption{Randomly sample a DFA encoding a star-free language, where $\theMeanNumSymbols > 1$ is the mean alphabet size. See \cref{alg:sample-sfre} for descriptions of $\theExpressionWeightVector$ and $\theExpressionSharpness$. The output is a minimal DFA. As described in \cref{sec:sampling-star-free}, $\algorithmName{SimplifySFRE}$ simplifies a regular expression using identities, and $\algorithmName{SFREToMinDFA}$ converts a star-free regular expression to the equivalent minimal DFA.}
    \label{alg:sample-star-free-dfa}
\end{algorithm}

\begin{algorithm}[h]
    \begin{algorithmic}[1]
        \Func{$\algorithmName{SampleSFRE}(\theExpressionDepth, \theAlphabet, \theExpressionWeightVector = (\theEmptySetWeight, \theEmptyStringWeight, \theSymbolWeight, \theConcatenationWeight, \theUnionWeight, \theComplementWeight), \theExpressionSharpness)$}
            \State $\expressionArity{\emptyset} \gets 0, \expressionArity{\emptyString} \gets 0, \expressionArity{\theSymbol} \gets 0, \expressionArity{\concatOp} \gets 2, \expressionArity{\cup} \gets 2, \expressionArity{\complementOf{\cdot}} \gets 1$
            \State let $p(\theExpressionType) \propto \frac{\expressionTypeWeight{\theExpressionType} + \theExpressionSharpness \theExpressionDepth}{\expressionArity{\theExpressionType} + 1} \quad \forall \theExpressionType \in \{ \emptyset, \emptyString, \theSymbol, \concatOp, \cup, \complementOf{\cdot} \}$
            \Switch{$\theExpressionType \sampleFrom p$}
            \Case{$\emptyset$}
                \State \Return $\emptyset$
            \EndCase
            \Case{$\emptyString$}
                \State \Return $\emptyString$
            \EndCase
            \Case{$\theSymbol$}
                \State \Return $\theSymbol \sim \uniformDist{\theAlphabet}$
            \EndCase
            \Case{$\concatOp$}
                \State \Return $\algorithmName{SampleSFRE}(\theExpressionDepth+1, \theAlphabet, \theExpressionWeightVector, \theExpressionSharpness) \concatOp \algorithmName{SampleSFRE}(\theExpressionDepth+1, \theAlphabet, \theExpressionWeightVector, \theExpressionSharpness)$
            \EndCase
            \Case{$\cup$}
                \State \Return $\algorithmName{SampleSFRE}(\theExpressionDepth+1, \theAlphabet, \theExpressionWeightVector, \theExpressionSharpness) \cup \algorithmName{SampleSFRE}(\theExpressionDepth+1, \theAlphabet, \theExpressionWeightVector, \theExpressionSharpness)$
            \EndCase
            \Case{$\complementOf{\cdot}$}
                \State \Return $\complementOf{{\algorithmName{SampleSFRE}(\theExpressionDepth+1, \theAlphabet, \theExpressionWeightVector, \theExpressionSharpness)}}$
            \EndCase
            \EndSwitch
        \EndFunc
    \end{algorithmic}
    \caption{Randomly sample a star-free regular expression, where $\theExpressionDepth \geq 0$ is the current recursion depth, $\theAlphabet$ is an alphabet, $\theExpressionWeightVector \in \nonNegativeSet^6$ is a vector that controls the probability of sampling each expression type, and $\theExpressionSharpness \geq 0$ controls how much the probability of recursive expression types decays with depth.}
    \label{alg:sample-sfre}
\end{algorithm}

\begin{algorithm}[h]
    \begin{algorithmic}[1]
        \Func{$\algorithmName{IsPODFA}(\theDFA = \theDFATuple)$}
            \State $\theEdges \gets \text{an empty mapping from $\theStateSet$ to $\powerSet{\theStateSet}$}$
            \For{$\faTransition{\theStateFrom}{\theSymbol}{\theStateTo} \in \theTransitionFunc$}
                \If{$\theStateFrom \neq \theStateTo$}
                    \State add $\theStateTo$ to $\theEdges[\theStateFrom]$
                \EndIf
            \EndFor
            \State \Return $\lnot\algorithmName{HasCycle}(\theStartState, \theStateFrom \mapsto \theEdges[\theStateFrom])$
        \EndFunc
    \end{algorithmic}
    \caption{Check whether a DFA is partially-ordered. See \cref{alg:has-cycle} for $\algorithmName{HasCycle}$.}
    \label{alg:is-podfa}
\end{algorithm}

\clearpage

\subsection{Details of sampling regular languages}
\label{sec:sampling-regular-details}

Here, we provide more detail about our regular language sampling algorithm (\cref{sec:sampling-regular}). We check whether the language of a DFA is star-free as follows. We first minimize the DFA using Hopcroft's algorithm and make it complete. For any string $\theString \in \kleene{\theAlphabet}$ and state $\theStateFrom \in \theStateSet$ for a complete DFA $\theDFA = \theDFATuple$, let $\theTransitionFunc(\theStateFrom, \theString)$ denote the state that the DFA enters after starting in state $\theStateFrom$ and scanning $\theString$. For a DFA with states $\theStateSet$, a \newterm{transformation} is a function $\theTransformation \colon \theStateSet \rightarrow \theStateSet$. For a minimal DFA $\theDFA$ with states $\theStateSet$ and transition function $\theTransitionFunc$, the \newterm{syntactic monoid} of its language is the set $\{ \theTransformation \mid \exists \theString \in \kleene{\theAlphabet}: \forall \theStateFrom \in \theStateSet:\theTransformation(\theStateFrom) = \theTransitionFunc(\theStateFrom, \theString) \}$. This set is always finite, albeit its size may be as large as $\theNumStates^{\theNumStates}$. Representing transformations as tuples in $\theStateSet^{\theNumStates}$, we compute the syntactic monoid by starting with the identity transformation and iteratively composing transformations with $\theTransitionFunc(\cdot, \theSymbol)$ for all $\theSymbol \in \theAlphabet$ using depth-first search. The DFA's language is star-free iff the syntactic monoid is aperiodic \citep{schutzenberger-1965-finite}; that is, for every $\theTransformation$ in the syntactic monoid, there is an $i$ such that $\theTransformation^{i} = \theTransformation^{i+1}$, where $\theTransformation^i$ denotes iterated composition. If there are $\theSyntacticMonoidSize$ transformations in the syntactic monoid, then we only need to check $\theTransformation^{i} = \theTransformation^{i+1}$ for some $i \geq \theSyntacticMonoidSize$, as it must converge after $\theSyntacticMonoidSize$ steps, if ever. We compute $\theTransformation^{i}$ using exponentiation by squaring; the rest of the check is straightforward. We provide pseudocode in \cref{alg:sample-dfa,alg:is-star-free}.

\begin{algorithm}[h]
    \begin{algorithmic}[1]
        \Func{$\algorithmName{SampleDFA}(\theMeanNumStates, \theMeanNumSymbols, \theIncludeTransitionProb, \theIncludeAcceptStateProb, \theMaxDensity, \theNumDensitySamples, \theMinLength, \theMaxLength)$}
            \Loop
                \State sample $\theNumStates \sampleFrom \negativeBinomialDist{\theMeanNumStates - 1}{0.5} + 1$
                \State sample $\theNumSymbols \sampleFrom \negativeBinomialDist{\theMeanNumSymbols - 1}{0.5} + 1$
                \State $\theStateSet \gets \{ \theStartState, \ldots, \theStateFrom_{\theNumStates - 1} \}$
                \State $\theAlphabet \gets \{ \theSymbol_0, \ldots, \theSymbol_{\theNumSymbols-1} \}$
                \State $\theTransitionFunc \gets \text{an empty transition function}$
                \For{$\theStateFrom \in \theStateSet$}
                    \For{$\theSymbol \in \theAlphabet$}
                        \If{$\theProposition \sampleFrom \bernoulliDist{\theIncludeTransitionProb}$}
                            \State sample $\theStateTo \sampleFrom \uniformDist{\theStateSet}$
                            \State add $\faTransition{\theStateFrom}{\theSymbol}{\theStateTo}$ to $\theTransitionFunc$
                        \EndIf
                    \EndFor
                    \If{$\theProposition \sampleFrom \bernoulliDist{\theIncludeAcceptStateProb}$}
                        \State add $\theStateFrom$ to $\theAcceptStateSet$
                    \EndIf
                \EndFor
                \State $\theDFA = (\theStateSet, \theAlphabet, \theTransitionFunc, \theStartState, \theAcceptStateSet) \gets \algorithmName{MinimizeDFA}((\theStateSet, \theAlphabet, \theTransitionFunc, \theStartState, \theAcceptStateSet))$
                \If{$\lnot\algorithmName{IsStarFreeDFA}(\theDFA)$ and \\
                    \qquad \qquad $\algorithmName{HasMaxDensity}(\theString \mapsto \algorithmName{SimulateDFA}(\theDFA, \theString), \theMaxDensity, \theNumDensitySamples, \theMinLength, \theMaxLength, \theAlphabet)$}
                    \State \Return $\theDFA$
                \EndIf
            \EndLoop
        \EndFunc
    \end{algorithmic}
    \caption{Randomly sample a DFA, where $\theMeanNumStates > 1$ is the mean number of states, $\theMeanNumSymbols > 1$ is the mean alphabet size, $\theIncludeTransitionProb \in [0, 1]$ is the probability of adding a transition for a given $(\theStateFrom, \theSymbol) \in \theStateSet \times \theAlphabet$, and $\theIncludeAcceptStateProb \in [0, 1]$ is the probability of making a state an accept state. The output is a minimal DFA. $\algorithmName{MinimizeDFA}$ is Hopcroft's DFA minimization algorithm. See \cref{alg:is-star-free} for $\algorithmName{IsStarFreeDFA}$.}
    \label{alg:sample-dfa}
\end{algorithm}

\begin{algorithm}[h]
    \newcommand{\theSyntacticMonoid}{\macro{M}}
    \newcommand{\theOtherTransformation}{\macro{g}}
    \newcommand{\theNumIters}{\macro{k}}
    \begin{algorithmic}[1]
        \Func{$\algorithmName{IsStarFreeDFA}(\theDFA = \theDFATuple)$}
            \State $\theDFA = \theDFATuple \gets \algorithmName{MakeDFAComplete}(\theDFA)$
            \State $T \gets \{ \theState \mapsto \theTransitionFunc(\theState, \theSymbol) \}_{\theSymbol \in \theAlphabet}$
            \State $\theSyntacticMonoid \gets \algorithmName{Vertexes}(\{\theState \mapsto \theState\}, \theTransformation \mapsto \{ \theTransformation \circ \theOtherTransformation \}_{\theOtherTransformation \in T} )$ \Comment{Compute the syntactic monoid.}
            \State $\theNumIters \gets \lceil \log_2 |\theSyntacticMonoid| \rceil$
            \For{$\theTransformation \in \theSyntacticMonoid$} \Comment{Check whether all transformations in $\theSyntacticMonoid$ are aperiodic.}
                \State $\theOtherTransformation \gets \theTransformation$
                \For{$\theNumIters$ times} \Comment{Exponentiation by squaring.}
                    \State $\theOtherTransformation \gets \theOtherTransformation \circ \theOtherTransformation$
                \EndFor
                \If{$\theOtherTransformation \neq \theOtherTransformation \circ \theTransformation$}
                    \State \Return $\false$ \Comment{$\theTransformation$ is periodic.}
                \EndIf
            \EndFor
            \State \Return $\true$
        \EndFunc
    \end{algorithmic}
    \caption{Check whether a minimal DFA $\theDFA$ recognizes a star-free language. The algorithm $\algorithmName{MakeDFAComplete}$ ensures that $\theTransitionFunc$ is complete by adding a sink state if necessary.}
    \label{alg:is-star-free}
\end{algorithm}

\clearpage

\subsection{Details of sampling context-free languages}
\label{sec:sampling-context-free-details}

Here, we provide more detail about our context-free language sampling algorithm (\cref{sec:sampling-context-free}). We trim the CFG before we add self-embedding chains of rules. Because adding self-embedding chains does not introduce any new variables, the resulting CFG is also trim. Trimness is required for the correctness of subsequent steps, including checking whether the CFG is finite. To check whether a CFG is finite, we look for cycles of recursive rules \citep[cf.][]{clark-2017-testing}. We provide pseudocode in \cref{alg:sample-cfg}.

\begin{algorithm}[h]
    \newcommand{\theBinaryRuleProb}{\macro{p_\mathrm{b}}}
    \newcommand{\theTerminalRuleProb}{\macro{p_\mathrm{t}}}
    \newcommand{\isDefinitelyInfinite}{\macro{\theProposition_\mathrm{inf}}}
    \begin{algorithmic}[1]
        \Func{$\algorithmName{SampleCFG}(\theMeanNumVariables, \theMeanNumSymbols, \theEmptyRuleProb, \theMeanNumBinaryRules, \theMeanNumTerminalRules, \theMeanNumSelfEmbeddingChains, \theMeanSelfEmbeddingChainLength, \theMaxDensity, \theNumDensitySamples, \theMinLength, \theMaxLength)$}
            \Loop
                \State sample $\theNumVariables \sampleFrom \negativeBinomialDist{\theMeanNumVariables - 1}{0.5} + 1$
                \State sample $\theNumSymbols \sampleFrom \negativeBinomialDist{\theMeanNumSymbols - 1}{0.5} + 1$
                \State $\theVariableSet = \{ \theVariable_0, \ldots, \theVariable_{\theNumVariables-1} \}$
                \State $\theAlphabet \gets \{ \theSymbol_0, \ldots, \theSymbol_{\theNumSymbols-1} \}$
                \State $\theRuleSet \gets \emptyset$
                \State $\theStartVariable \gets \theVariable_0$
                \If{$\theNumVariables > 1$}
                    \State $\theBinaryRuleProb \gets \min(0.9, \frac{\theMeanNumBinaryRules}{ (\theNumVariables-1)^2})$ \Comment{Probability of adding a binary rule.}
                \Else
                    \State $\theBinaryRuleProb \gets 0.9$
                \EndIf
                \State $\theTerminalRuleProb \gets \min(0.9, \frac{\theMeanNumTerminalRules}{\theNumSymbols})$ \Comment{Probability of adding a terminal rule.}
                \If{$\theProposition \sampleFrom \bernoulliDist{\theEmptyRuleProb}$}
                    \State add $\cfgRule{\theStartVariable}{\emptyString}$ to $\theRuleSet$
                \EndIf
                \For{$\theLeftVariable \in \theVariableSet$}
                    \For{$\theCNFLeftVariable, \theCNFRightVariable \in \theVariableSet \setminus \{\theStartVariable\}$}
                        \If{$\theProposition \sampleFrom \bernoulliDist{\theBinaryRuleProb}$}
                            \State add $\cfgRule{\theLeftVariable}{\theCNFLeftVariable \theCNFRightVariable}$ to $\theRuleSet$
                        \EndIf
                    \EndFor
                    \For{$\theSymbol \in \theAlphabet$}
                        \If{$\theProposition \sampleFrom \bernoulliDist{\theTerminalRuleProb}$}
                            \State add $\cfgRule{\theLeftVariable}{\theSymbol}$ to $\theRuleSet$
                        \EndIf
                    \EndFor
                \EndFor
                \State $\theCFG = (\theVariableSet, \theAlphabet, \theRuleSet, \theStartVariable) \gets \algorithmName{TrimCFG}((\theVariableSet, \theAlphabet, \theRuleSet, \theStartVariable))$
                \State $\isDefinitelyInfinite \gets \false$
                \If{$\theNumVariables > 1$}
                    \State sample $\theNumSelfEmbeddingChains \sampleFrom \negativeBinomialDist{\theMeanNumSelfEmbeddingChains}{0.5}$
                    \State $\isDefinitelyInfinite \gets (\theNumSelfEmbeddingChains > 0)$
                    \For{$\theNumSelfEmbeddingChains$ times}
                        \State $\theCFG \gets \algorithmName{AddSelfEmbeddingChain}(\theCFG, \theMeanSelfEmbeddingChainLength)$
                    \EndFor
                \EndIf
                \If{$(\isDefinitelyInfinite \text{ or } \algorithmName{CFGIsInfinite}(\theCFG))$ and \\
                    \qquad \qquad $\algorithmName{HasMaxDensity}(\theString \mapsto \algorithmName{CKY}(\theCFG, \theString), \theMaxDensity, \theNumDensitySamples, \theMinLength, \theMaxLength, \theAlphabet)$}
                    \State \Return $\theCFG$
                \EndIf
            \EndLoop
        \EndFunc
    \end{algorithmic}
    \caption{Randomly sample a trim CFG in CNF, where $\theMeanNumVariables > 1$ is the mean number of variables, $\theMeanNumSymbols > 1$ is the mean number of terminals, $\theEmptyRuleProb \in [0, 1]$ is the probability of adding the rule $\cfgRule{\theStartVariable}{\emptyString}$, $\theMeanNumBinaryRules > 0$ is the mean number of binary rules per left-side variable, $\theMeanNumTerminalRules > 0$ is the mean number of terminal rules per left-side variable, $\theMeanNumSelfEmbeddingChains > 0$ is the mean number of self-embedding chains, and $\theMeanSelfEmbeddingChainLength > 2$ is the mean self-embedding chain length. See \cref{alg:trim-cfg} for $\algorithmName{TrimCFG}$, \cref{alg:add-self-embedding-chain} for $\algorithmName{AddSelfEmbeddingChain}$, and \cref{alg:cfg-is-infinite} for $\algorithmName{CFGIsInfinite}$. $\algorithmName{CKY}$ is the algorithm for testing whether a CFG in CNF generates a string \citep{cocke-1969-programming,younger-1967-recognition,kasami-1965-efficient}.}
    \label{alg:sample-cfg}
\end{algorithm}

\begin{algorithm}[h]
    \begin{algorithmic}[1]
        \newcommand{\theChainRootVariable}{\theVariable_0}
        \newcommand{\theCurrChainVariable}{\theVariable}
        \newcommand{\theNextChainVariable}{\theOtherVariable}
        \newcommand{\theSideVariable}{\theOtherOtherVariable}
        \newcommand{\theNonStartVariables}{\macro{\theVariableSet'}}
        \newcommand{\theNewRuleSet}{\macro{\theRuleSet'}}
        \Func{$\algorithmName{AddSelfEmbeddingChain}(\theCFG = \theCFGTuple, \theMeanSelfEmbeddingChainLength)$}
            \State sample $\theSelfEmbeddingChainLength \sampleFrom \negativeBinomialDist{\theMeanSelfEmbeddingChainLength - 2}{0.5} + 2$
            \State sample $\theLeftDerivNumber \sampleFrom \uniformDist{\{1, \ldots, \theSelfEmbeddingChainLength-1\}}$ \Comment{Number of rules that generate symbols to the left.}
            \State sample $(\theProposition_1, \ldots, \theProposition_{\theSelfEmbeddingChainLength}) \sampleFrom \uniformDist{\permutationsOf{\true^{\theLeftDerivNumber} \false^{\theSelfEmbeddingChainLength - \theLeftDerivNumber}}}$ \Comment{Randomly shuffle $\theLeftDerivNumber$ $\true$'s and $(\theSelfEmbeddingChainLength - \theLeftDerivNumber)$ $\false$'s.}
            \State $\theNonStartVariables \gets \theVariableSet \setminus \{\theStartVariable\}$
            \State sample $\theChainRootVariable \sampleFrom \uniformDist{\theNonStartVariables}$
            \State $\theCurrChainVariable \gets \theChainRootVariable$
            \State $\theNewRuleSet \gets \theRuleSet$
            \For{$i = 1, \ldots, \theSelfEmbeddingChainLength$}
                \If{$i < \theSelfEmbeddingChainLength$}
                    \State sample $\theNextChainVariable \sampleFrom \uniformDist{\theNonStartVariables}$
                \Else
                    \State $\theNextChainVariable \gets \theChainRootVariable$
                \EndIf
                \State sample $\theSideVariable \sampleFrom \uniformDist{\theNonStartVariables}$
                \If{$\theProposition_i$}
                    \State add $\cfgRule{\theCurrChainVariable}{\theSideVariable \theNextChainVariable}$ to $\theNewRuleSet$ \Comment{Generate something to the left.}
                \Else
                    \State add $\cfgRule{\theCurrChainVariable}{\theNextChainVariable \theSideVariable}$ to $\theNewRuleSet$ \Comment{Generate something to the right.}
                \EndIf
                \State $\theCurrChainVariable \gets \theNextChainVariable$
            \EndFor
            \State \Return $(\theVariableSet, \theAlphabet, \theNewRuleSet, \theStartVariable)$
        \EndFunc
    \end{algorithmic}
    \caption{Add a random chain of self-embedding rules to a CFG in CNF, where $\theMeanSelfEmbeddingChainLength > 2$ is the mean length of the chain of rules.}
    \label{alg:add-self-embedding-chain}
\end{algorithm}

\begin{algorithm}[h]
    \begin{algorithmic}[1]
        \Func{$\algorithmName{CFGIsInfinite}(\theCFG = \theCFGTuple)$}
            \State $\theEdges \gets \text{an empty mapping from $\theVariableSet$ to $\powerSet{\theVariableSet}$}$
            \For{$\cfgRule{\theLeftVariable}{\theCNFLeftVariable \theCNFRightVariable} \in \theRuleSet$}
                \State add $\theCNFLeftVariable$ and $\theCNFRightVariable$ to $\theEdges[\theLeftVariable]$
            \EndFor
            \State \Return $\algorithmName{HasCycle}(\theStartVariable, \theVariable \mapsto \theEdges[\theVariable])$
        \EndFunc
    \end{algorithmic}
    \caption{Check whether a trim CFG in CNF generates an infinite language.}
    \label{alg:cfg-is-infinite}
\end{algorithm}

\clearpage

\section{Details of calibrating the language distributions}
\label{sec:calibration-details}

Here, we provide more detail about how we calibrate our distributions over languages (\cref{sec:calibration}). We randomly sample parameters for each of our four language sampling algorithms as follows. For all language classes, we fix $\theMeanNumSymbols = 5$. For \rTrivial{} and regular languages, we sample $\theMeanNumStates \sampleFrom \uniformDist{[5, 15]}$, $\theIncludeTransitionProb \sampleFrom \uniformDist{[0.2, 0.8]}$, and $\theIncludeAcceptStateProb \sampleFrom \uniformDist{[0.2, 0.8]}$. For star-free languages, we sample $\theEmptySetWeight, \theEmptyStringWeight, \theSymbolWeight \sampleFrom \uniformDist{[1, 10]}$; $\theConcatenationWeight, \theUnionWeight, \theComplementWeight \sampleFrom \uniformDist{[50, 1000]}$; and $\theExpressionSharpness \sampleFrom \uniformDist{[1, 1000]}$. For context-free languages, we sample $\theMeanNumVariables \sampleFrom \uniformDist{[5, 15]}$, $\theEmptyRuleProb \sampleFrom \uniformDist{[0.2, 0.8]}$, $\theMeanNumBinaryRules \sampleFrom \uniformDist{[3, 7]}$, $\theMeanNumTerminalRules \sampleFrom \uniformDist{[0.5, 1.5]}$, $\theMeanNumSelfEmbeddingChains \sampleFrom \uniformDist{[0.5, 2]}$, and $\theMeanSelfEmbeddingChainLength \sampleFrom \uniformDist{[2, 5]}$. We give our algorithm for selecting parameters with the smallest span of values in \cref{alg:select-parameters}.

\begin{algorithm}
    \newcommand{\theInput}{\macro{X}}
    \newcommand{\theHeap}{\macro{H}}
    \newcommand{\theMaxKey}{\macro{k_\mathrm{max}}}
    \newcommand{\theStartKey}{\macro{k_\mathrm{start}}}
    \newcommand{\theEndKey}{\macro{k_\mathrm{end}}}
    \newcommand{\theIndexes}{\macro{\vecVar{j}}}
    \newcommand{\theBestIndexes}{\macro{\vecVar{j}_\mathrm{best}}}
    \newcommand{\theMinKey}{\macro{k_\mathrm{min}}}
    \newcommand{\theNextKey}{\macro{k_\mathrm{next}}}
    \begin{algorithmic}[1]
        \Func{$\algorithmName{SmallestRange}(\theInput)$}
            \State $\theHeap \gets \text{an empty min-heap}$
            \State $\theMaxKey \gets -\infty$
            \State $(\theStartKey, \theEndKey) \gets (-\infty, \infty)$
            \State $\theIndexes \gets (0)_{i=1}^{|\theInput|}$
            \State $\theBestIndexes \gets \theIndexes$
            \For{$i = 1, \ldots, |\theInput|$}
                \State $(k, v) \gets \theInput[i][0]$
                \State push value $(i, 0, v)$ to $\theHeap$ with key $k$
                \State $\theMaxKey \gets \max(\theMaxKey, k)$
            \EndFor
            \While{$|\theHeap| = |\theInput|$}
                \State pop key $\theMinKey$ and value $(i, j, v)$ from $\theHeap$
                \If{$\theMaxKey - \theMinKey < \theEndKey - \theStartKey$}
                    \State $(\theStartKey, \theEndKey) \gets (\theMinKey, \theMaxKey)$
                    \State $\theBestIndexes \gets \theIndexes$
                \EndIf
                \If{$j + 1 < |\theInput[i]|$}
                    \State $(k, v) \gets \theInput[i][j+1]$
                    \State push value $(i, j+1, v)$ to $\theHeap$ with key $k$
                    \State $\theIndexes[i] \gets j+1$
                    \State $\theMaxKey \gets \max(\theMaxKey, k)$
                \EndIf
            \EndWhile
            \State \Return $(\theInput[i][\theBestIndexes[i]])_{i=1}^{|\theInput|}$
        \EndFunc
    \end{algorithmic}
    \caption{Given $|\theInput|$ lists of keys and values, select one key-value pair from each list such that the difference between the maximum and minimum keys is minimal. Break ties by preferring lesser keys. $\theInput$ is a non-empty list of non-empty lists of key-value pairs, each sorted by key in non-decreasing order, where each $\theInput[i][j] = (k_{ij}, v_{ij})$ has a key $k_{ij} \in \realSet$, e.g., a baseline accuracy score, and a value $v_{ij}$ that can be any object, e.g., a parameter setting.}
    \label{alg:select-parameters}
\end{algorithm}

\clearpage

\section{Details of sampling strings from DFAs}
\label{sec:sampling-strings-from-dfas}

Here, we describe our method for length-constrained string sampling from DFAs in more detail. We follow the same steps as \citet{butoi-etal-2025-training}, except we use a more efficient algorithm to precompute the length-conditional distributions (\cref{alg:preprocess-dfa}). Our algorithms for sampling from the length-conditional distribution work for arbitrary weighted DFAs with non-negative weights, even when the sum of all path weights diverges to $\infty$ (see \cref{def:wdfa-length-probability}).

\subsection{Definitions}

For a DFA $\theDFA = \theDFATuple$, let $\dfaPathSetState{\theDFA}{\theState}$ be the set of all paths that start in state $\theState \in \theStateSet$ and end in an accept state, and let $\dfaPathSetStateString{\theDFA}{\theState}{\theString}$ be the set of all paths in $\dfaPathSetState{\theDFA}{\theState}$ that scan the string $\theString \in \kleene{\theAlphabet}$. Note that since $\theDFA$ is deterministic, $|\dfaPathSetStateString{\theDFA}{\theState}{\theString}| \leq 1$. For any length $\theLength$, let $\dfaPathSetStateLength{\theDFA}{\theState}{\theLength}$ be the set of all paths in $\dfaPathSetState{\theDFA}{\theState}$ that scan a string of length $\theLength$.

We now define a weighted version of DFA that induces probability distributions over paths and strings.
\begin{definition}
    A \defn{weighted DFA (WDFA)} is a tuple $\theWDFA = \theWDFATuple$, where $\theDFATuple$ is a DFA, $\theTransitionWeightFunc \colon \theTransitionFunc \rightarrow \nonNegativeSet$ is a \defn{transition weight function}, and $\theAcceptWeightFunc \colon \theAcceptStateSet \rightarrow \nonNegativeSet$ is an \defn{accept weight function}. If $\faTransition{\theStateFrom}{\theSymbol}{\theStateTo} \in \theTransitionFunc$ and $\theWeight = \theTransitionWeightFunc(\faTransition{\theStateFrom}{\theSymbol}{\theStateTo})$, we denote the transition as $\wfaTransition{\theStateFrom}{\theSymbol}{\theWeight}{\theStateTo}$.
\end{definition}
The \newterm{weight} $\theTransitionWeightFunc(\thePath)$ of a path $\thePath$ is the product of its transition weights and the accept weight of its last state if the last state is an accept state, or $0$ if the last state is not an accept state. The weight of a set of paths $\thePathSet$ is $\theTransitionWeightFunc(\thePathSet) \defeq \sum_{\thePath \in \thePathSet} \theTransitionWeightFunc(\thePath)$. A WDFA defines probability distributions over paths and strings as follows.
\begin{definition}
    \label{def:wdfa-probability}
    Let $\theWDFA = \theWDFATuple$ be a WDFA. If $\theState \in \theStateSet$ and $0 < \theTransitionWeightFunc(\dfaPathSetState{\theWDFA}{\theState}) < \infty$, then the probability distribution over paths at state $\theState$ is
    \[\wdfaPathDistState{\theWDFA}{\theState}(\thePath) \defeq \indicator{\thePath \in \dfaPathSetState{\theWDFA}{\theState}} \, \theTransitionWeightFunc(\thePath) / \theTransitionWeightFunc(\dfaPathSetState{\theWDFA}{\theState});\]
    and the probability distribution over strings at state $\theState$ is
    \[\wdfaDistState{\theWDFA}{\theState}(\theString) \defeq \theTransitionWeightFunc(\dfaPathSetStateString{\theWDFA}{\theState}{\theString}) / \theTransitionWeightFunc(\dfaPathSetState{\theWDFA}{\theState}).\]
    If $0 < \theTransitionWeightFunc(\dfaPathSetState{\theWDFA}{\theStartState}) < \infty$, then the probability distribution of $\theWDFA$ over strings is $\wdfaDist{\theWDFA} \defeq \wdfaDistState{\theWDFA}{\theStartState}$.
\end{definition}
Given lengths $\theMinLength$ and $\theMaxLength$, for any WDFA $\theWDFA$ with $0 < \theTransitionWeightFunc(\dfaPathSetState{\theWDFA}{\theStartState}) < \infty$, let
\[\theValidLengthSet{\theWDFA} \defeq \{ \theLength \in \{ \theMinLength, \ldots, \theMaxLength \} \mid \exists \theString \in \theAlphabet^{\theLength} \colon \wdfaDist{\theWDFA}(\theString) > 0 \}.\]

When considering strings conditioned on a certain length $\theLength$, we can define probability distributions even in cases where $\theTransitionWeightFunc(\dfaPathSetState{\theWDFA}{\theState})$ diverges to $\infty$, since $\dfaPathSetStateLength{\theWDFA}{\theState}{\theLength}$ is always finite.
\begin{definition}
    \label{def:wdfa-length-probability}
    Let $\theWDFA = \theWDFATuple$ be a WDFA. If $\theState \in \theStateSet$ and $\theTransitionWeightFunc(\dfaPathSetStateLength{\theWDFA}{\theState}{\theLength}) > 0$, then the probability distribution over paths at state $\theState$ conditioned on length $\theLength$ is
    \[\wdfaPathDistStateLength{\theWDFA}{\theState}{\theLength}(\thePath) \defeq \indicator{\thePath \in \dfaPathSetStateLength{\theWDFA}{\theState}{\theLength}} \, \theTransitionWeightFunc(\thePath) / \theTransitionWeightFunc(\dfaPathSetStateLength{\theWDFA}{\theState}{\theLength});\]
    and the probability distribution over strings at state $\theState$ conditioned on length $\theLength$ is \[\wdfaDistStateLength{\theWDFA}{\theState}{\theLength}(\theString) \defeq \indicator{\stringLength{\theString} = \theLength} \, \theTransitionWeightFunc(\dfaPathSetStateString{\theWDFA}{\theState}{\theString}) / \theTransitionWeightFunc(\dfaPathSetStateLength{\theWDFA}{\theState}{\theLength}).\]
    If $\theTransitionWeightFunc(\dfaPathSetStateLength{\theWDFA}{\theStartState}{\theLength}) > 0$, then the probability distribution of $\theWDFA$ over strings conditioned on length $\theLength$ is $\wdfaDistLength{\theWDFA}{\theLength} \defeq \wdfaDistStateLength{\theWDFA}{\theStartState}{\theLength}$.
\end{definition}
It can be shown that if $0 < \theTransitionWeightFunc(\dfaPathSetState{\theWDFA}{\theState}) < \infty$, then \cref{def:wdfa-length-probability} describes the same distributions as \cref{def:wdfa-probability} but conditioned on paths that scan $\theLength$ symbols or strings of length $\theLength$.

\begin{definition}
    A \defn{probabilistic DFA (PDFA)} is a WDFA $\thePDFA = \thePDFATuple$ where, for every $\theStateFrom \in \theStateSet$, $\left(\sum_{\wfaTransition{\theStateFrom}{\theSymbol}{\theProbability}{\theStateTo} \in \theTransitionFunc} \theProbability \right) + \theAcceptWeightFunc(\theStateFrom) = 1$.
\end{definition}
If a PDFA $\thePDFA$ has $\theTransitionWeightFunc(\dfaPathSetState{\thePDFA}{\theStartState}) = 1$, it is called \newterm{tight}. PDFAs are tight iff all states that are reachable from $\theStartState$ can lead to an accept state \citep{du-etal-2023-measure}. Trim PDFAs are therefore always tight. Our algorithms work even for non-tight PDFAs, as they sample from $\wdfaDistLength{\thePDFA}{\theLength}$, which does not depend on tightness.

\subsection{Algorithms}

Given a DFA $\theDFA = \theDFATuple$ and a length range $\theLengthRange$, we run the following preprocessing steps once for each regular language (including \rTrivial{} and star-free languages).
\begin{enumerate}
    \item Convert $\theDFA$ to a PDFA $\theUniformDFA$ by assigning uniform probabilities at each state to outgoing transitions and, if the state is an accept state, acceptance (\cref{alg:lift-dfa-weights}). Time complexity: \timeComplexityLiftDFAWeights{}.
    \item Use dynamic programming to compute a table $\theDFATransitionLogProbTable$ where, for each state $\theStateFrom \in \theStateSet$, length $\theLength \in \{1, \ldots, \theMaxLength\}$, and transition $\faTransition{\theStateFrom}{\theSymbol}{\theStateTo} \in \theTransitionFunc$, $\theDFATransitionLogProbTable[\theStateFrom, \theLength][\theSymbol]$ is the logarithm of the total weight of all paths that start with the transition $\faTransition{\theStateFrom}{\theSymbol}{\theStateTo}$ and scan a string of length $\theLength$ (\cref{alg:preprocess-dfa}). Also compute the set of valid lengths $\theValidLengthSet{\theUniformDFA}$. Convert $\theDFATransitionLogProbTable$ to a table $\theDFATransitionCumSumTable$ that stores cumulative sums of probabilities for each $\theDFATransitionLogProbTable[\theStateFrom, \theLength]$ for faster sampling later. Time complexity: \timeComplexityPreprocessDFA{}. \label{item:precompute-pdfa-probabilities}
\end{enumerate}
The total runtime of these preprocessing steps is $\bigO{(\theNumStates + \theNumTransitions) \theMaxLength + \theNumStates + \theNumTransitions}$.

Afterwards, we can sample a positive string as many times as desired as follows.
\begin{enumerate}
    \item Sample a length $\theLength \sampleFrom \uniformDist{\theValidLengthSet{\theUniformDFA}}$. Time complexity: $\bigO{1}$.
    \item Use $\theDFATransitionCumSumTable$ to sample a string from $\wdfaDistLength{\theUniformDFA}{\theLength}(\theString) = \Prob_{\theStringRandomVar \sampleFrom \theUniformDFADist}[\theStringRandomVar = \theString \mid \stringLength{\theStringRandomVar} = \theLength]$ (\cref{alg:sample-from-dfa}). Time complexity: \timeComplexitySampleFromDFA{}.
\end{enumerate}
These steps amount to sampling strings from the distribution
\begin{equation}
    p(\theString) = \indicator{ \, \stringLength{\theString} \in \theValidLengthSet{\theUniformDFA}} \, \frac{1}{|\theValidLengthSet{\theUniformDFA}|} \, \Prob_{\theStringRandomVar \sampleFrom \theUniformDFADist}[ \, \theStringRandomVar = \theString \mid \stringLength{\theStringRandomVar} = \stringLength{\theString} \, ].
\end{equation}

\subsection{Discussion}

\Cref{alg:preprocess-dfa} is based on the following recurrence relations. For every $\theStateFrom \in \theStateSet$, $\theLength \in \{1, \ldots, \theMaxLength\}$, and $\faTransition{\theStateFrom}{\theSymbol}{\theStateTo} \in \theTransitionFunc$, let $\theDFATransitionProbTable[\theStateFrom, \theLength][\theSymbol]$ be the total weight of all paths that start with the transition $\faTransition{\theStateFrom}{\theSymbol}{\theStateTo}$ and scan $\theLength$ symbols. For every $\theStateFrom \in \theStateSet$ and $\theLength \in \{0, \ldots, \theMaxLength\}$, let $\theDFATotalProbTable[\theStateFrom, \theLength]$ be the total weight of all paths that start in $\theStateFrom$ and scan $\theLength$ symbols. Then
\begin{align}
    \theDFATransitionProbTable[\theStateFrom, \theLength][\theSymbol] &= \theProbability \times \theDFATotalProbTable[\theStateTo, \theLength-1] \qquad (\wfaTransition{\theStateFrom}{\theSymbol}{\theProbability}{\theStateTo} \in \theTransitionFunc) \\
    \theDFATotalProbTable[\theStateFrom, \theLength] &= \begin{cases}
        \theAcceptWeightFunc(\theStateFrom) & \theLength = 0, \theStateFrom \in \theAcceptStateSet \\
        0 & \theLength = 0, \theStateFrom \notin \theAcceptStateSet \\
        \sum_{\theSymbol} \theDFATransitionProbTable[\theStateFrom, \theLength][\theSymbol] & \theLength \geq 1.
    \end{cases}
\end{align}
We compute these weights in log space in increasing order of $\theLength$ in the tables $\theDFATransitionLogProbTable$, $\theDFATotalLogProbTable$ (for $\theDFATotalProbTable[\theLength]$), and $\thePrevDFATotalLogProbTable$ (for $\theDFATotalProbTable[\theLength-1]$). In \cref{alg:sample-from-dfa}, we sample new transitions based on the fact that
\begin{equation}
    \softmax(\theDFATransitionLogProbTable[\theStateFrom, \theLength])_{\theSymbol} = \Prob_{\thePathRandomVar \sampleFrom \wdfaPathDistStateLength{\theWDFA}{\theStateFrom}{\theLength}}[\text{$\thePathRandomVar$ scans $\theSymbol$ as its first symbol}].
\end{equation}

Note that one could easily modify our sampling algorithm to precompute $\Prob_{\theStringRandomVar \sampleFrom \wdfaDist{\theWDFA}}[\stringLength{\theStringRandomVar} = \theLength]$ for each $\theLength \in \{\theMinLength, \ldots, \theMaxLength\}$, which would allow one to sample from
\begin{equation}
    p(\theString) = \Prob_{\theStringRandomVar \sampleFrom \wdfaDist{\theWDFA}}[\theStringRandomVar = \theString \mid \theMinLength \leq \stringLength{\theStringRandomVar} \leq \theMaxLength].
\end{equation}

\begin{algorithm}[h]
    \newcommand{\theGroupedTransitions}{\macro{E}}
    \newcommand{\theNumActions}{\macro{k}}
    \newcommand{\theNewTransitionWeightFunc}{\macro{\theTransitionWeightFunc'}}
    \begin{algorithmic}[1]
        \Func{$\algorithmName{LiftDFAWeights}(\theDFA = \theDFATuple)$}
            \State $\theTransitionWeightFunc \gets \text{a transition weight function from $\theTransitionFunc$ to $\nonNegativeSet$}$
            \State $\theAcceptWeightFunc \gets \text{an accept weight function from $\theAcceptStateSet$ to $\nonNegativeSet$}$
            \State $\theGroupedTransitions \gets \text{an empty mapping from $\theStateSet$ to lists over $\theAlphabet \times \theStateSet$}$
            \For{$\faTransition{\theStateFrom}{\theSymbol}{\theStateTo} \in \theTransitionFunc$}
                \State append $(\theSymbol, \theStateTo)$ to $\theGroupedTransitions[\theStateFrom]$
            \EndFor
            \For{$\theStateFrom \mapsto \theGroupedTransitions_{\theStateFrom} \in \theGroupedTransitions$}
                \State $\theNumActions \gets |\theGroupedTransitions_{\theStateFrom}| + \indicator{\theStateFrom \in \theAcceptStateSet}$
                \State $\theProbability \gets \frac{1}{\theNumActions}$
                \For{$(\theSymbol, \theStateTo) \in \theGroupedTransitions_{\theStateFrom}$}
                    \State $\theTransitionWeightFunc(\faTransition{\theStateFrom}{\theSymbol}{\theStateTo}) \gets \theProbability$
                    \If{$\theStateFrom \in \theAcceptStateSet$}
                        \State $\theAcceptWeightFunc(\theStateFrom) \gets \theProbability$
                    \EndIf
                \EndFor
            \EndFor
            \State \Return $\theWDFATuple$
        \EndFunc
    \end{algorithmic}
    \caption{Convert a DFA $\theDFA$ to a PDFA $\theUniformDFA$ with uniform probabilities. Time complexity: \timeComplexityLiftDFAWeights{}.}
    \label{alg:lift-dfa-weights}
\end{algorithm}

\begin{algorithm}[h]
    \begin{algorithmic}[1]
        \newcommand{\theGroupedTransitions}{\macro{E}}
        \newcommand{\theDistVec}{\macro{\vecVar{p}}}
        \Func{$\algorithmName{PreprocessDFA}(\theWDFA = \theWDFATuple, \theMinLength, \theMaxLength)$}
            \State $\thePrevDFATotalLogProbTable \gets \text{a table from $\theStateSet$ to $\realSet \cup \{-\infty\}$}$
            \For{$\theState \in \theStateSet$}
                \If{$\theState \in \theAcceptStateSet$}
                    \State $\thePrevDFATotalLogProbTable[\theState] \gets \log \theAcceptWeightFunc(\theState)$
                \Else
                    \State $\thePrevDFATotalLogProbTable[\theState] \gets -\infty$
                \EndIf
            \EndFor
            \State $\theGroupedTransitions \gets \text{an empty mapping from $\theStateSet$ to lists over $\theAlphabet \times \theStateSet$}$
            \For{$\faTransition{\theStateFrom}{\theSymbol}{\theStateTo} \in \theTransitionFunc$}
                \State append $(\theSymbol, \theStateTo)$ to $\theGroupedTransitions[\theStateFrom]$
            \EndFor
            \State $\theValidLengthSet{\theWDFA} \gets \emptyset$
            \If{$\theMinLength = 0$ and $\thePrevDFATotalLogProbTable[\theStartState] > -\infty$}
                \State add $0$ to $\theValidLengthSet{\theWDFA}$
            \EndIf
            \State $\theDFATransitionCumSumTable \gets \text{an empty table from $\theStateSet \times \{1, \ldots, \theMaxLength\}$ to cumulative sums over $\theAlphabet \times \theStateSet$}$
            \For{$\theLength = 1, \ldots, \theMaxLength$}
                \State $\theDFATotalLogProbTable \gets \text{a table from $\theStateSet$ to $\realSet \cup \{-\infty\}$ initialized to all $-\infty$}$
                \For{$\theStateFrom \mapsto \theGroupedTransitions_{\theStateFrom} \in \theGroupedTransitions$}
                    \State $\theDistVec \gets \text{a log probability distribution over $\theGroupedTransitions_{\theStateFrom}$}$
                    \For{$(\theSymbol, \theStateTo) \in \theGroupedTransitions_{\theStateFrom}$}
                        \State $\theDistVec[\theSymbol, \theStateTo] = \log(\theTransitionWeightFunc(\faTransition{\theStateFrom}{\theSymbol}{\theStateTo})) + \thePrevDFATotalLogProbTable[\theStateTo]$
                    \EndFor
                    \If{$\theLength < \theMaxLength$ or $\theStateFrom = \theStartState$}
                        \State $\theDFATotalLogProbTable[\theStateFrom] \gets \logsumexp \thePrevDFATotalLogProbTable[\theStateFrom]$
                    \EndIf
                    \State $\theDFATransitionCumSumTable[\theStateFrom, \theLength] \gets \cumsum \softmax \theDistVec$
                \EndFor
                \State $\thePrevDFATotalLogProbTable \gets \theDFATotalLogProbTable$
                \If{$\theMinLength \leq \theLength$ and $\thePrevDFATotalLogProbTable[\theStartState] > -\infty$}
                    \State add $\theLength$ to $\theValidLengthSet{\theWDFA}$
                \EndIf
            \EndFor
            \State \Return $(\theValidLengthSet{\theWDFA}, \theDFATransitionCumSumTable)$
        \EndFunc
    \end{algorithmic}
    \caption{Given a WDFA $\theWDFA$, precompute the valid length set $\theValidLengthSet{\theWDFA}$ and the table $\theDFATransitionCumSumTable$, which is required by $\algorithmName{SampleFromDFA}$ (\cref{alg:sample-from-dfa}). Time complexity: \timeComplexityPreprocessDFA{}.}
    \label{alg:preprocess-dfa}
\end{algorithm}

\begin{algorithm}[h]
    \begin{algorithmic}[1]
        \Func{$\algorithmName{SampleFromDFA}(\theDFATransitionCumSumTable, \theStartState, \theLength)$}
            \State $\theString \gets \emptyString$
            \State $\theStateFrom \gets \theStartState$
            \For{$\theOtherLength = \theLength, \ldots, 1$}
                \State sample $(\theSymbol, \theStateTo) \sampleFrom \theDFATransitionCumSumTable[\theStateFrom, \theOtherLength]$ \Comment{Run binary search over the cumulative sum of probabilities.}
                \State append $\theSymbol$ to $\theString$
                \State $\theStateFrom \gets \theStateTo$
            \EndFor
            \Return $\theString$
        \EndFunc
    \end{algorithmic}
    \caption{Randomly sample a string of length $\theLength \in \theValidLengthSet{\theWDFA}$ from a WDFA $\theWDFA = \theWDFATuple$. More precisely, sample a string from the distribution $\wdfaDistLength{\theWDFA}{\theLength}$ (\cref{def:wdfa-length-probability}). The WDFA $\theWDFA$ is represented as the table $\theDFATransitionCumSumTable$, which is an output of $\algorithmName{PreprocessDFA}$ (\cref{alg:preprocess-dfa}), and the start state $\theStartState$. Time complexity: \timeComplexitySampleFromDFA{}. This can be reduced to $\bigO{\theLength}$ using the alias method.}
    \label{alg:sample-from-dfa}
\end{algorithm}

\clearpage

\section{Details of sampling strings from CFGs in CNF}
\label{sec:sampling-strings-from-cfgs}

Here, we describe our algorithm for length-constrained string sampling from CFGs in CNF in more detail. Our algorithms for sampling from the length-conditional distribution work for arbitrary weighted CFGs in CNF with non-negative weights, even when the sum of all path weights diverges to $\infty$ (see \cref{def:wcfg-length-probability}).

\subsection{Definitions}

For a CFG $\theCFG = \theCFGTuple$, let $\cfgDerivationSetVariable{\theCFG}{\theVariable}$ be the set of all derivations that start with variable $\theVariable \in \theVariableSet$ and end in a string of terminals, and let $\cfgDerivationSetVariableString{\theCFG}{\theVariable}{\theString}$ be the set of all derivations in $\cfgDerivationSetVariable{\theCFG}{\theVariable}$ that generate the string $\theString \in \kleene{\theAlphabet}$. For any length $\theLength$, let $\cfgDerivationSetVariableLength{\theCFG}{\theVariable}{\theLength}$ be the set of all derivations in $\cfgDerivationSetVariable{\theCFG}{\theVariable}$ that generate a string of length $\theLength$.

We now define a weighted version of CFG that induces probability distributions over derivations and strings.
\begin{definition}
    A \defn{weighted CFG (WCFG)} is a tuple $\theWCFG = \theWCFGTuple$, where $\theCFGTuple$ is a CFG and $\theRuleWeightFunction \colon \theRuleSet \rightarrow \nonNegativeSet$ is a \defn{rule weight function}. If $\cfgRule{\theLeftVariable}{\theRightSide} \in \theRuleSet$ and $\theRuleWeightFunction(\cfgRule{\theLeftVariable}{\theRightSide}) = \theWeight$, we denote the rule as $\wcfgRule{\theLeftVariable}{\theWeight}{\theRightSide}$.
\end{definition}
The \newterm{weight} $\theRuleWeightFunction(\theDerivation)$ of a derivation $\theDerivation$ is the product of the weights of the rules it contains. The weight of a set of derivations $\theDerivationSet$ is $\theRuleWeightFunction(\theDerivationSet) = \sum_{\theDerivation \in \theDerivationSet} \theRuleWeightFunction(\theDerivation)$. A WCFG defines probability distributions over derivations and strings as follows.
\begin{definition}
    \label{def:wcfg-probability}
    Let $\theWCFG = \theWCFGTuple$ be a WCFG. If $\theVariable \in \theVariableSet$ and $0 < \theRuleWeightFunction(\cfgDerivationSetVariable{\theWCFG}{\theVariable}) < \infty$, then the probability distribution over derivations from $\theVariable$ is
    \[\wcfgDerivationDistVariable{\theWCFG}{\theVariable}(\theDerivation) \defeq \indicator{\theDerivation \in \cfgDerivationSetVariable{\theWCFG}{\theVariable}} \, \theRuleWeightFunction(\theDerivation) / \theRuleWeightFunction(\cfgDerivationSetVariable{\theWCFG}{\theVariable});\]
    and the probability distribution over strings from variable $\theVariable$ is
    \[\wcfgDistVariable{\theWCFG}{\theVariable}(\theString) \defeq \theRuleWeightFunction(\cfgDerivationSetVariableString{\theWCFG}{\theVariable}{\theString}) / \theRuleWeightFunction(\cfgDerivationSetVariable{\theWCFG}{\theVariable}).\]
    If $0 < \theRuleWeightFunction(\cfgDerivationSetVariable{\theWCFG}{\theStartVariable}) < \infty$, then the probability distribution of $\theWCFG$ over strings is $\wcfgDist{\theWCFG} \defeq \wcfgDistVariable{\theWCFG}{\theStartVariable}$.
\end{definition}
Given lengths $\theMinLength$ and $\theMaxLength$, for any WCFG $\theWCFG$ with $0 < \theRuleWeightFunction(\cfgDerivationSetVariable{\theWCFG}{\theStartVariable}) < \infty$, let
\[\theValidLengthSet{\theWCFG} \defeq \{ \theLength \in \{ \theMinLength, \ldots, \theMaxLength \} \mid \exists \theString \in \theAlphabet^{\theLength} \colon \wcfgDist{\theWCFG}(\theString) > 0 \}.\]

When considering WCFGs in CNF and strings conditioned on a certain length $\theLength$, we can define probability distributions even in cases where $\theRuleWeightFunction(\cfgDerivationSetVariable{\theWCFG}{\theVariable})$ diverges to $\infty$, since $\cfgDerivationSetVariableLength{\theWCFG}{\theVariable}{\theLength}$ is always finite for CFGs in CNF.
\begin{definition}
    \label{def:wcfg-length-probability}
    Let $\theWCFG = \theWCFGTuple$ be a WCFG in CNF. If $\theVariable \in \theVariableSet$ and $\theRuleWeightFunction(\cfgDerivationSetVariableLength{\theWCFG}{\theVariable}{\theLength}) > 0$, then the probability distribution over derivations from variable $\theVariable$ conditioned on length $\theLength$ is
    \[\wcfgDerivationDistVariableLength{\theWCFG}{\theVariable}{\theLength}(\theDerivation) \defeq \indicator{\theDerivation \in \cfgDerivationSetVariableLength{\theWCFG}{\theVariable}{\theLength}} \, \theRuleWeightFunction(\theDerivation) / \theRuleWeightFunction(\cfgDerivationSetVariableLength{\theWCFG}{\theVariable}{\theLength});\]
    and the probability distribution over strings from variable $\theVariable$ conditioned on length $\theLength$ is \[\wcfgDistVariableLength{\theWCFG}{\theVariable}{\theLength}(\theString) \defeq \indicator{\stringLength{\theString} = \theLength} \, \theRuleWeightFunction(\cfgDerivationSetVariableString{\theWCFG}{\theVariable}{\theString}) / \theRuleWeightFunction(\cfgDerivationSetVariableLength{\theWCFG}{\theVariable}{\theLength}).\]
    If $\theRuleWeightFunction(\cfgDerivationSetVariableLength{\theWCFG}{\theStartVariable}{\theLength}) > 0$, then the probability distribution of $\theWCFG$ over strings conditioned on length $\theLength$ is $\wcfgDistLength{\theWCFG}{\theLength} \defeq \wcfgDistVariableLength{\theWCFG}{\theStartVariable}{\theLength}$.
\end{definition}
It can be shown that if $0 < \theRuleWeightFunction(\cfgDerivationSetVariable{\theWCFG}{\theVariable}) < \infty$, then \cref{def:wcfg-length-probability} describes the same distributions as \cref{def:wcfg-probability} but conditioned on derivations that end in $\theLength$ terminals or strings of length $\theLength$.

\begin{definition}
    A \defn{probabilistic CFG (PCFG)} is a WCFG $\thePCFG = \thePCFGTuple$ where, for every $\theLeftVariable \in \theVariableSet$, $\sum_{\wcfgRule{\theLeftVariable}{\theProbability}{\theRightSide} \in \theRuleSet} \theProbability = 1$.
\end{definition}
PCFGs and WCFGs are equivalent in terms of the class of probability distributions they can express \citep{chi-1999-statistical,abney-etal-1999-relating,smith-johnson-2007-weighted}. A PCFG $\thePCFG = \thePCFGTuple$ always has $\theRuleWeightFunction(\cfgDerivationSetVariable{\thePCFG}{\theStartVariable}) \leq 1$. If $\thePCFG$ has $\theRuleWeightFunction(\cfgDerivationSetVariable{\thePCFG}{\theStartVariable}) = 1$, it is called \newterm{tight}. Even trim PCFGs in CNF can leak probability mass to derivations of infinite length \citep{booth-thompson-1973-applying,chi-geman-1998-estimation} and therefore be non-tight. The PCFGs we use are not necessarily tight, but this does not affect the correctness of our algorithms. Our algorithms work even for non-tight PCFGs in CNF, as they sample from $\wcfgDistLength{\thePCFG}{\theLength}$, which does not depend on tightness.

\subsection{Algorithms}

Given a trim CFG $\theCFG = \theCFGTuple$ in CNF and a length range $\theLengthRange$, we run the following preprocessing steps once for each context-free language.
\begin{enumerate}
    \item Convert $\theCFG$ to a PCFG $\theUniformCFG$ by assigning uniform probabilities to rules with the same left side variable (\cref{alg:lift-cfg-weights}). Time complexity: \timeComplexityLiftCFGWeights{}.
    \item Use dynamic programming to compute tables $\theTerminalLogProbTable$ and $\theBinaryLogProbTable$. For each $\wcfgRule{\theLeftVariable}{\theProbability}{\theSymbol} \in \theRuleSet$, $\theTerminalLogProbTable[\theLeftVariable][\theSymbol] = \log \theProbability$. For each $\cfgRule{\theLeftVariable}{\theCNFLeftVariable \theCNFRightVariable} \in \theRuleSet$, $\theLength \in \{2, \ldots, \theMaxLength\}$, and $\theOtherLength \in \{1, \ldots, \theLength-1\}$, $\theBinaryLogProbTable[\theLeftVariable, \theLength][\theCNFLeftVariable, \theCNFRightVariable, \theOtherLength]$ is the logarithm of the total weight of derivations that start with $\cfgRule{\theLeftVariable}{\theCNFLeftVariable \theCNFRightVariable}$ and generate $\theLength$ terminals, where the $\theCNFLeftVariable$ generates $\theOtherLength$ terminals. Also compute the set of valid lengths $\theValidLengthSet{\theUniformCFG}$. Convert $\theTerminalLogProbTable$ and $\theBinaryLogProbTable$ to tables $\theTerminalCumSumTable$ and $\theBinaryCumSumTable$ that store cumulative sums of probabilities for faster sampling later. Time complexity: \timeComplexityPreprocessCFG{}.
\end{enumerate}
The total runtime of these preprocessing steps is $\bigO{\theNumBinaryRules \theMaxLength^2 + \theNumVariables \theMaxLength + \theNumRules}$.

Afterwards, we can sample a positive string as many times as desired as follows.
\begin{enumerate}
    \item Sample a length $\theLength \sampleFrom \uniformDist{\theValidLengthSet{\theUniformCFG}}$. Time complexity: $\bigO{1}$.
    \item Use $\theTerminalCumSumTable$ and $\theBinaryCumSumTable$ to sample a string from $\wcfgDistLength{\theUniformCFG}{\theLength}(\theString) = \Prob_{\theStringRandomVar \sampleFrom \theUniformCFGDist}[\theStringRandomVar = \theString \mid \stringLength{\theStringRandomVar} = \theLength]$ (\cref{alg:sample-from-cfg}). Time complexity: \timeComplexitySampleFromCFG{}.
\end{enumerate}
These steps amount to sampling strings from the distribution
\begin{equation}
    p(\theString) = \indicator{ \, \stringLength{\theString} \in \theValidLengthSet{\theUniformCFG}} \, \frac{1}{|\theValidLengthSet{\theUniformCFG}|} \, \Prob_{\theStringRandomVar \sampleFrom \theUniformCFGDist}[ \, \theStringRandomVar = \theString \mid \stringLength{\theStringRandomVar} = \stringLength{\theString} \, ].
\end{equation}

\subsection{Discussion}

Our algorithms are a special case of \citeposs{dusell-chiang-2020-learning} algorithms, specialized for CNF. To sample from $\wcfgDistLength{\theWCFG}{\theLength}$, we devise a way to sample from $\wcfgDistVariableLength{\theWCFG}{\theVariable}{\theOtherLength}$ for any $\theVariable \in \theVariableSet$ and $\theOtherLength \in \{0, \ldots, \theMaxLength\}$, and then we simply sample from $\wcfgDistVariableLength{\theWCFG}{\theStartVariable}{\theLength} = \wcfgDistLength{\theWCFG}{\theLength}$ (\cref{alg:sample-from-cfg}). To sample from $\wcfgDistVariableLength{\theWCFG}{\theLeftVariable}{\theLength}$, we handle three cases, assuming $\theLength \in \theValidLengthSet{\theWCFG}$.
\begin{enumerate}
    \item If $\theLength = 0$, we return $\emptyString$. This only happens when $\cfgRule{\theStartVariable}{\emptyString} \in \theRuleSet$ and $\theLeftVariable = \theStartVariable$.
    \item If $\theLength = 1$, we sample a terminal rule $\cfgRule{\theLeftVariable}{\theSymbol}$ and return $\theSymbol$.
    \item If $\theLength \geq 2$, we sample a binary rule $\cfgRule{\theLeftVariable}{\theCNFLeftVariable \theCNFRightVariable}$ and a split point $\theOtherLength$, which will be the desired length of the string generated by the $\theCNFLeftVariable$. We recursively sample strings from $\wcfgDistVariableLength{\theWCFG}{\theCNFLeftVariable}{\theOtherLength}$ and $\wcfgDistVariableLength{\theWCFG}{\theCNFRightVariable}{\theLength - \theOtherLength}$.
\end{enumerate}

The preprocessing step (\cref{alg:preprocess-cfg}) is based on the following recurrence relations. For every $\wcfgRule{\theLeftVariable}{\theProbability}{\theSymbol} \in \theRuleSet$, let $\theTerminalProbTable[\theLeftVariable][\theSymbol] = \theProbability$ (in other words, it is the total weight of all derivations that start with the rule $\cfgRule{\theLeftVariable}{\theSymbol}$ and generate $1$ terminal). For every $\cfgRule{\theLeftVariable}{\theCNFLeftVariable \theCNFRightVariable} \in \theRuleSet$, $\theLength \in \{2, \ldots, \theMaxLength\}$, and $\theOtherLength \in \{1, \ldots, \theLength-1\}$, let $\theBinaryProbTable[\theLeftVariable, \theLength][\theCNFLeftVariable, \theCNFRightVariable, \theOtherLength]$ be the total weight of all derivations that start with the rule $\cfgRule{\theLeftVariable}{\theCNFLeftVariable \theCNFRightVariable}$ and generate $\theLength$ terminals, where the $\theCNFLeftVariable$ generates $\theOtherLength$ terminals. For every $\theVariable \in \theVariableSet$ and $\theLength \in \{0, \ldots, \theMaxLength\}$, let $\theCFGTotalProbTable[\theVariable, \theLength]$ be the total weight of all derivations that start with variable $\theVariable$ and generate $\theLength$ terminals. Then
\begin{align}
    \theBinaryProbTable[\theLeftVariable, \theLength][\theCNFLeftVariable, \theCNFRightVariable, \theOtherLength] &= \theProbability \times \theCFGTotalProbTable[\theCNFLeftVariable, \theOtherLength] \times \theCFGTotalProbTable[\theCNFRightVariable, \theLength - \theOtherLength] \quad (\wcfgRule{\theLeftVariable}{\theProbability}{\theCNFLeftVariable \theCNFRightVariable} \in \theRuleSet) \\
    \theCFGTotalProbTable[\theLeftVariable, \theLength] &= \begin{cases}
        \sum_{\theSymbol} \theTerminalProbTable[\theLeftVariable][\theSymbol] & \theLength = 1 \\
        \sum_{\theCNFLeftVariable, \theCNFRightVariable, \theOtherLength} \theBinaryProbTable[\theLeftVariable, \theLength][\theCNFLeftVariable, \theCNFRightVariable, \theOtherLength] & \theLength \geq 2.
    \end{cases}
\end{align}
We compute these weights in log space in increasing order of $\theLength$ in the tables $\theTerminalLogProbTable$, $\theBinaryLogProbTable$, and $\theCFGTotalLogProbTable$. In \cref{alg:sample-from-cfg}, we sample new rules based on the fact that
\begin{equation}
    \softmax(\theTerminalProbTable[\theLeftVariable])_{\theSymbol} = \Prob_{\theDerivationRandomVar \sampleFrom \wcfgDerivationDistVariableLength{\theWCFG}{\theLeftVariable}{1}}[\text{$\theDerivationRandomVar$ starts with $\cfgRule{\theLeftVariable}{\theSymbol}$}]
\end{equation}
\begin{equation}
    \softmax(\theBinaryProbTable[\theLeftVariable, \theLength])_{\theCNFLeftVariable, \theCNFRightVariable, \theOtherLength} = \Prob_{\theDerivationRandomVar \sampleFrom \wcfgDerivationDistVariableLength{\theWCFG}{\theLeftVariable}{\theLength}}[ \text{$\theDerivationRandomVar$ starts with $\cfgRule{\theLeftVariable}{\theCNFLeftVariable \theCNFRightVariable}$, and the $\theCNFLeftVariable$ generates $\theOtherLength$ terminals}].
\end{equation}

Note that one could easily modify our sampling algorithm to precompute $\Prob_{\theStringRandomVar \sampleFrom \wcfgDist{\theWCFG}}[\stringLength{\theStringRandomVar} = \theLength]$ for each $\theLength \in \{\theMinLength, \ldots, \theMaxLength\}$, which would allow one to sample from
\begin{equation}
    p(\theString) = \Prob_{\theStringRandomVar \sampleFrom \wcfgDist{\theWCFG}}[\theStringRandomVar = \theString \mid \theMinLength \leq \stringLength{\theStringRandomVar} \leq \theMaxLength].
\end{equation}

\subsection{An alternative algorithm}

It is possible to implement an alternative version of \cref{alg:preprocess-cfg} by combining the binning semiring of \citet{snaebjarnarson-etal-2026-causally} with the fixed point iteration algorithm of \citet{smith-johnson-2007-weighted} for converting a WCFG to an equivalent PCFG. This is analogous to the way \citet{butoi-etal-2025-training} used the binning semiring with the weight pushing algorithm for weighted finite automata. The resulting algorithm has a time complexity of $\bigO{\theNumBinaryRules \theNumFixedPointIters \theMaxLength^2 + (\theNumVariables \theNumFixedPointIters + \theNumTerminalRules) \theMaxLength + \theNumRules}$, where $\theNumFixedPointIters$ is the number of fixed point iterations. Although this algorithm has worse serial time complexity, it can largely parallelize computation across lengths. We implemented both versions in PyTorch and found that this alternative version is sometimes faster than \cref{alg:preprocess-cfg} on GPUs.

\begin{algorithm}[h]
    \newcommand{\theGroupedRules}{\macro{E}}
    \begin{algorithmic}[1]
        \Func{$\algorithmName{LiftCFGWeights}(\theCFG = \theCFGTuple)$}
            \State $\theRuleWeightFunction \gets \text{a rule weight function from $\theRuleSet$ to $\nonNegativeSet$}$
            \State $\theGroupedRules \gets \text{an empty mapping from $\theVariableSet$ to lists over $\kleene{(\theVariableSet \cup \theAlphabet)}$}$
            \For{$\cfgRule{\theLeftVariable}{\theRightSide} \in \theRuleSet$}
                \State append $\theRightSide$ to $\theGroupedRules[\theLeftVariable]$
            \EndFor
            \For{$\theLeftVariable \mapsto \theGroupedRules_{\theLeftVariable} \in \theGroupedRules$}
                \State $\theProbability \gets \frac{1}{|\theGroupedRules_{\theLeftVariable}|}$
                \For{$\theRightSide \in \theGroupedRules_{\theLeftVariable}$}
                    \State $\theRuleWeightFunction(\cfgRule{\theLeftVariable}{\theRightSide}) \gets \theProbability$
                \EndFor
            \EndFor
            \State \Return $\theWCFGTuple$
        \EndFunc
    \end{algorithmic}
    \caption{Convert a CFG $\theCFG$ in CNF to a PCFG $\theUniformCFG$ with uniform probabilities. Time complexity: \timeComplexityLiftCFGWeights{}.}
    \label{alg:lift-cfg-weights}
\end{algorithm}

\begin{algorithm}[h]
    \newcommand{\theGroupedTerminalRules}{\macro{E}}
    \newcommand{\theGroupedBinaryRules}{\macro{E}}
    \newcommand{\theDistVec}{\macro{\vecVar{p}}}
    \newcommand{\theTotalTable}{\theCFGTotalLogProbTable}
    \begin{algorithmic}[1]
        \Func{$\algorithmName{PreprocessCFG}(\theUniformLogCFG = \theWCFGTuple, \theMinLength, \theMaxLength)$}
            \State $\theTotalTable \gets \text{an empty table from $\theVariableSet \times \{1, \ldots, \theMaxLength\}$ to $\realSet \cup \{-\infty\}$ initialized to all $-\infty$}$
            \State $\theTerminalCumSumTable \gets \text{an empty table from $\theVariableSet$ to cumulative sums over $\theAlphabet$}$
            \State $\theGroupedTerminalRules \gets \text{an empty mapping from $\theVariableSet$ to lists over $\theAlphabet$}$
            \For{$\cfgRule{\theLeftVariable}{\theSymbol} \in \theRuleSet$}
                \State add $\theSymbol$ to $\theGroupedTerminalRules[\theLeftVariable]$
            \EndFor
            \For{$\theLeftVariable \mapsto \theGroupedTerminalRules_{\theLeftVariable} \in \theGroupedTerminalRules$}
                \State $\theDistVec \gets \text{a log probability distribution over $\theGroupedTerminalRules_{\theLeftVariable}$}$
                \For{$\theSymbol \in \theGroupedTerminalRules_{\theLeftVariable}$}
                    \State $\theDistVec[\theSymbol] \gets \log \theRuleWeightFunction(\cfgRule{\theLeftVariable}{\theSymbol})$
                \EndFor
                \State $\theTotalTable[\theLeftVariable, 1] \gets \logsumexp \theDistVec$
                \State $\theTerminalCumSumTable[\theLeftVariable] \gets \cumsum \softmax \theDistVec$
            \EndFor
            \State $\theBinaryCumSumTable \gets \text{an empty table from $\theVariableSet$ to cumulative sums over $\theVariableSet \times \theVariableSet \times \{1, \ldots, \theMaxLength-1\}$}$
            \State $\theGroupedBinaryRules \gets \text{an empty mapping from $\theVariableSet$ to lists over $\theVariableSet^2$}$
            \For{$\cfgRule{\theLeftVariable}{\theCNFLeftVariable \theCNFRightVariable} \in \theRuleSet$}
                \State append $\theCNFLeftVariable \theCNFRightVariable$ to $\theGroupedBinaryRules[\theLeftVariable]$
            \EndFor
            \For{$\theLength = 2, \ldots, \theMaxLength$}
                \For{$\theLeftVariable \mapsto \theGroupedBinaryRules_{\theLeftVariable} \in \theGroupedBinaryRules$}
                    \State $\theDistVec \gets \text{a log probability distribution over $\theGroupedBinaryRules_{\theLeftVariable} \times \{1, \ldots, \theLength-1\}$}$
                    \For{$\theCNFLeftVariable \theCNFRightVariable \in \theGroupedBinaryRules_{\theLeftVariable}$} \label{line:cannot-parallelize-start}
                        \For{$\theOtherLength = 1, \ldots, \theLength-1$}
                            \State $\theDistVec[\theCNFLeftVariable, \theCNFRightVariable, \theOtherLength] \gets \log(\theRuleWeightFunction(\cfgRule{\theLeftVariable}{\theCNFLeftVariable \theCNFRightVariable})) + \theTotalTable[\theCNFLeftVariable, \theOtherLength] + \theTotalTable[\theCNFRightVariable, \theLength - \theOtherLength]$
                        \EndFor
                    \EndFor \label{line:cannot-parallelize-end}
                    \If{$\theLength < \theMaxLength$ or $\theLeftVariable = \theStartVariable$}
                        \State $\theTotalTable[\theLeftVariable, \theLength] \gets \logsumexp \theDistVec$
                    \EndIf
                    \State $\theBinaryCumSumTable[\theLeftVariable, \theLength] \gets \cumsum \softmax \theDistVec$
                \EndFor
            \EndFor
            \State $\theValidLengthSet{\theWCFG} \gets \emptyset$
            \If{$\theMinLength = 0$ and $\cfgRule{\theStartVariable}{\emptyString} \in \theRuleSet$}
                \State add $0$ to $\theValidLengthSet{\theWCFG}$
            \EndIf
            \For{$\theLength = \max(1, \theMinLength), \ldots, \theMaxLength$}
                \If{$\theTotalTable[\theStartVariable, \theLength] > -\infty$}
                    \State add $\theLength$ to $\theValidLengthSet{\theWCFG}$
                \EndIf
            \EndFor
            \State \Return $(\theValidLengthSet{\theWCFG}, \theTerminalCumSumTable, \theBinaryCumSumTable)$
        \EndFunc
    \end{algorithmic}
    \caption{Given a WCFG $\theWCFG$, precompute the valid length set $\theValidLengthSet{\theWCFG}$ and the tables $\theTerminalCumSumTable$ and $\theBinaryCumSumTable$, which are required by $\algorithmName{SampleFromCFG}$ (\cref{alg:sample-from-cfg}). Time complexity: \timeComplexityPreprocessCFG{}. This can be reduced to $\bigO{\theNumBinaryRules \theMaxLength^2 + \theNumRules}$ by making the initialization of $\theTotalTable$ to $-\infty$ implicit, although lines \ref{line:cannot-parallelize-start}--\ref{line:cannot-parallelize-end} can no longer be parallelized in PyTorch.}
    \label{alg:preprocess-cfg}
\end{algorithm}

\begin{algorithm}[h]
    \begin{algorithmic}[1]
        \Func{$\algorithmName{SampleFromCFG}(\theTerminalCumSumTable, \theBinaryCumSumTable, \theStartVariable, \theLength)$}
            \If{$\theLength = 0$}
                \State \Return $\emptyString$ \Comment{A special case for the rule $\cfgRule{\theStartVariable}{\emptyString}$.}
            \Else
                \State \Return $\algorithmName{SampleFromVariable}(\theTerminalCumSumTable, \theBinaryCumSumTable, \theStartVariable, \theLength)$
            \EndIf
        \EndFunc
        \Func{$\algorithmName{SampleFromVariable}(\theTerminalCumSumTable, \theBinaryCumSumTable, \theLeftVariable, \theLength)$}
            \If{$\theLength = 1$} \Comment{Only terminal rules can generate strings of length $1$.}
                \State \Return $\theSymbol \sampleFrom \theTerminalCumSumTable[\theLeftVariable]$ \Comment{Run binary search over the cumulative sum of probabilities.}
            \Else \Comment{Sample a binary rule and recursively sample strings from its variables.}
                \State sample $(\theCNFLeftVariable, \theCNFRightVariable, \theOtherLength) \sampleFrom \theBinaryCumSumTable[\theLeftVariable, \theLength]$ \Comment{Run binary search over the cumulative sum of probabilities.}
                \State $\theString_{\theCNFLeftVariable} \gets \algorithmName{SampleFromVariable}(\theTerminalCumSumTable, \theBinaryCumSumTable, \theCNFLeftVariable, \theOtherLength)$
                \State $\theString_{\theCNFRightVariable} \gets \algorithmName{SampleFromVariable}(\theTerminalCumSumTable, \theBinaryCumSumTable, \theCNFRightVariable, \theLength - \theOtherLength)$
                \State \Return $\theString_{\theCNFLeftVariable} \concatOp \theString_{\theCNFRightVariable}$ \Comment{Use linked lists or trees to ensure that concatenation is $\bigO{1}$ time.}
            \EndIf
        \EndFunc
    \end{algorithmic}
    \caption{Randomly sample a string of length $\theLength \in \theValidLengthSet{\theWCFG}$ from a WCFG $\theWCFG = \theWCFGTuple$ in CNF. More precisely, sample a string from the distribution $\wcfgDistLength{\theWDFA}{\theLength}$ (\cref{def:wcfg-length-probability}). The WCFG $\theWCFG$ is represented as the tables $\theTerminalCumSumTable$ and $\theBinaryCumSumTable$, which are outputs of $\algorithmName{PreprocessCFG}$ (\cref{alg:preprocess-cfg}). Time complexity: \timeComplexitySampleFromCFG{}. This can be reduced to $\bigO{\theLength}$ using the alias method.}
    \label{alg:sample-from-cfg}
\end{algorithm}

\clearpage

\section{Experiments with more training data}
\label{sec:more-training-data}

We test whether increasing the size of the training set results in better performance. We generate training sets of 100k samples for 5 of the languages from each language class. \Cref{tab:more-training-data} shows the average accuracies and the proportions of languages learned perfectly when training with 10k vs.\ 100k samples. Adding more training data does not consistently improve accuracy, and it even decreases it in certain cases, although it helps the LSTM learn all regular languages perfectly.

\begin{table}[h]
    \caption{Test accuracy for multiple training data sizes on a subset of languages. For each language, we train \numTrials{} models with random hyperparameters and report results for the model with the best test accuracy. We show the best scores in each column in \textbf{bold}.}
    \label{tab:more-training-data}
    \centering
    \begin{subtable}[t]{\textwidth}
        \centering
        \small
        \caption{Mean accuracy across languages.}
        \scalebox{0.88}{\begin{tabular}{@{}lS[table-format=1.2]@{}lS[table-format=1.2]@{}lS[table-format=1.2]@{}lS[table-format=1.2]@{}lS[table-format=1.2]@{}lS[table-format=1.2]@{}lS[table-format=1.2]@{}lS[table-format=1.2]@{}l@{}}
\toprule
& \multicolumn{4}{c}{\podfaLabel{}} & \multicolumn{4}{c}{\starFreeLabel{}} & \multicolumn{4}{c}{\regularLabel{}} & \multicolumn{4}{c}{\contextFreeLabel{}} \\
\cmidrule(lr){2-5} \cmidrule(lr){6-9} \cmidrule(lr){10-13} \cmidrule(lr){14-17}
Architecture & \multicolumn{2}{c}{10k} & \multicolumn{2}{c}{100k} & \multicolumn{2}{c}{10k} & \multicolumn{2}{c}{100k} & \multicolumn{2}{c}{10k} & \multicolumn{2}{c}{100k} & \multicolumn{2}{c}{10k} & \multicolumn{2}{c}{100k} \\
\midrule
\transformerLabel{} & \meanAndVar{1.00}{.00} & \meanAndVar{1.00}{.00} & \meanAndVar{0.90}{.12} & \meanAndVar{0.90}{.13} & \meanAndVar{0.73}{.04} & \meanAndVar{0.75}{.04} & \meanAndVar{1.00}{.00} & \meanAndVar{1.00}{.00} \\
\transformerNopeLabel{} & \meanAndVar{1.00}{.00} & \meanAndVar{1.00}{.00} & \meanAndVar{0.93}{.09} & \meanAndVar{0.92}{.10} & \meanAndVar{0.75}{.03} & \meanAndVar{0.75}{.05} & \meanAndVar{1.00}{.00} & \meanAndVar{1.00}{.00} \\
\rnnLabel{} & \meanAndVar{1.00}{.00} & \meanAndVar{1.00}{.00} & \meanAndVarBold{1.00}{.00} & \meanAndVarBold{1.00}{.00} & \meanAndVar{0.79}{.14} & \meanAndVar{0.82}{.14} & \meanAndVarBold{1.00}{.00} & \meanAndVar{1.00}{.00} \\
\lstmLabel{} & \meanAndVarBold{1.00}{.00} & \meanAndVarBold{1.00}{.00} & \meanAndVarBold{1.00}{.00} & \meanAndVarBold{1.00}{.00} & \meanAndVarBold{1.00}{.00} & \meanAndVarBold{1.00}{.00} & \meanAndVarBold{1.00}{.00} & \meanAndVarBold{1.00}{.00} \\
\bottomrule
\end{tabular}
}
        \end{subtable}
    \par\vspace*{0.5em}
    \begin{subtable}[t]{\textwidth}
        \centering
        \caption{Proportions of languages learned perfectly.}
        \begin{tabular}{@{}lS[table-format=1.1]S[table-format=1.1]S[table-format=1.1]S[table-format=1.1]S[table-format=1.1]S[table-format=1.1]S[table-format=1.1]S[table-format=1.1]@{}}
\toprule
& \multicolumn{2}{c}{\podfaLabel{}} & \multicolumn{2}{c}{\starFreeLabel{}} & \multicolumn{2}{c}{\regularLabel{}} & \multicolumn{2}{c}{\contextFreeLabel{}} \\
\cmidrule(lr){2-3} \cmidrule(lr){4-5} \cmidrule(lr){6-7} \cmidrule(lr){8-9}
Architecture & {10k} & {100k} & {10k} & {100k} & {10k} & {100k} & {10k} & {100k} \\
\midrule
\transformerLabel{} & 0.2 & 0.0 & 0.6 & 0.6 & 0.0 & 0.0 & 0.2 & 0.0 \\
\transformerNopeLabel{} & 0.4 & 0.8 & 0.6 & 0.6 & 0.0 & 0.0 & 0.6 & 0.2 \\
\rnnLabel{} & 0.8 & 0.6 & \bfseries 1.0 & \bfseries 1.0 & 0.2 & 0.2 & 0.6 & 0.6 \\
\lstmLabel{} & \bfseries 1.0 & \bfseries 1.0 & \bfseries 1.0 & \bfseries 1.0 & \bfseries 0.8 & \bfseries 1.0 & \bfseries 0.8 & \bfseries 0.8 \\
\bottomrule
\end{tabular}

        \end{subtable}
\end{table}

\section{Details of the linear mixed effects model}
\label{sec:linear-model-details}

Here, we provide more detail about the linear mixed effects model used in \cref{sec:results}. For each architecture
$a \in \{\text{Simple RNN}, \text{LSTM}, \text{Transformer (SinPE)}, \text{Transformer (NoPE)}\}$, language class $c \in \{\text{\podfaLabel{}}, \text{Star-Free}, \text{Regular}, \text{Context-Free}\}$, and language number $i \in \{1, \ldots, \numLanguagesPerClass\}$, we model the test accuracy as
\begin{equation}
    \label{eq:linear-model}
    y_{aci} = \beta_0 + \beta_a + \beta_c + \beta_{a \times c} + \beta_\mathrm{s} s_{ci} + \beta_{\mathrm{s} \times a} s_{ci} + \beta_\mathrm{b} b_{ci} + u_{ci} + \epsilon_{aci},
\end{equation}
where $\beta_0$ is the intercept; $\beta_a, \beta_c, \beta_{a \times c}$ are coefficients for architecture, class, and their interaction; $a$ and $c$ are encoded using treatment coding with simple RNN and \rTrivial{} as the reference categories, so that $\beta_{\text{Simple RNN}} = \beta_{\text{\rTrivial{}}} = \beta_{\text{Simple RNN} \times c} = \beta_{a \times \text{\rTrivial{}}} = 0$; $\beta_\mathrm{s}, \beta_{\mathrm{s} \times a}$ are coefficients for the estimated sensitivity $s_{ci}$ and its interaction with architecture; $\beta_\mathrm{b}$ is the coefficient for baseline accuracy $b_{ci}$; $u_{ci}$ is the random effect for each language; and $\epsilon_{aci}$ is the residual error. See \cref{tab:linear-model} for full results.

\begin{table}[t]
    \caption{Results of the linear mixed effects model defined in \cref{eq:linear-model}.}
    \label{tab:linear-model}
    \centering
    \begin{tabular}{lS[table-format=-1.3]S[table-format=-1.3]S[table-format=-1.3]}
\toprule
 & {Value} & {Std.\ Error} & {$p$-value} \\
\midrule
$\beta_0$ & 0.820 & 0.045 & 0.000 \\
$\beta_{\text{Star-Free}}$ & -0.023 & 0.016 & 0.148 \\
$\beta_{\text{Regular}}$ & -0.125 & 0.014 & 0.000 \\
$\beta_{\text{Context-Free}}$ & -0.005 & 0.013 & 0.707 \\
$\beta_{\text{LSTM}}$ & 0.000 & 0.010 & 0.971 \\
$\beta_{\text{Transformer (SinPE)}}$ & 0.006 & 0.010 & 0.556 \\
$\beta_{\text{Transformer (NoPE)}}$ & 0.007 & 0.010 & 0.528 \\
$\beta_{\text{Star-Free} \times \text{LSTM}}$ & -0.002 & 0.017 & 0.897 \\
$\beta_{\text{Regular} \times \text{LSTM}}$ & 0.122 & 0.015 & 0.000 \\
$\beta_{\text{Context-Free} \times \text{LSTM}}$ & -0.000 & 0.015 & 0.977 \\
$\beta_{\text{Star-Free} \times \text{Transformer (SinPE)}}$ & -0.041 & 0.017 & 0.015 \\
$\beta_{\text{Regular} \times \text{Transformer (SinPE)}}$ & -0.067 & 0.015 & 0.000 \\
$\beta_{\text{Context-Free} \times \text{Transformer (SinPE)}}$ & -0.001 & 0.015 & 0.924 \\
$\beta_{\text{Star-Free} \times \text{Transformer (NoPE)}}$ & -0.020 & 0.017 & 0.229 \\
$\beta_{\text{Regular} \times \text{Transformer (NoPE)}}$ & -0.059 & 0.015 & 0.000 \\
$\beta_{\text{Context-Free} \times \text{Transformer (NoPE)}}$ & -0.002 & 0.015 & 0.913 \\
$\beta_{\text{s}}$ & 0.158 & 0.931 & 0.865 \\
$\beta_{\text{s} \times \text{LSTM}}$ & 0.310 & 1.027 & 0.763 \\
$\beta_{\text{s} \times \text{Transformer (SinPE)}}$ & -5.161 & 1.027 & 0.000 \\
$\beta_{\text{s} \times \text{Transformer (NoPE)}}$ & -4.987 & 1.027 & 0.000 \\
$\beta_{\text{b}}$ & 0.216 & 0.054 & 0.000 \\
\bottomrule
\end{tabular}

\end{table}

\end{document}